\documentclass{article} 
\usepackage{arxiv,times}

\usepackage{amsmath,amsfonts,bm}

\def\eqref#1{equation~\ref{#1}}

\def\1{\bm{1}}

\DeclareMathAlphabet{\mathsfit}{\encodingdefault}{\sfdefault}{m}{sl}
\SetMathAlphabet{\mathsfit}{bold}{\encodingdefault}{\sfdefault}{bx}{n}

\usepackage{times}
\usepackage{latexsym}
\usepackage[T1]{fontenc}
\usepackage[utf8]{inputenc}
\usepackage{microtype}
\usepackage{inconsolata}

\usepackage{hyperref}
\usepackage{url}
\usepackage{graphicx}
\usepackage{amssymb}
\usepackage{pifont}
\usepackage{booktabs}
\usepackage{amsmath}
\usepackage[normalem]{ulem}
\usepackage{multirow}
\usepackage{subcaption}
\usepackage{xcolor}
\usepackage{longtable}
\newcommand{\rev}[1]{{\color{black}#1}}

\title{Same Image, Different Ranking: Task Formulation Matters in MLLM Evaluation}

\author{
\textbf{Aviya Maimon}$^{1,2}$ \quad
\textbf{Issar Tzachor}$^{2}$ \quad
\textbf{Amir David Nisan Cohen}$^{2}$ \quad
\textbf{Rami Ben-Ari}$^{2}$ \quad
\textbf{Reut Tsarfaty}$^{1}$ \\
\\
$^{1}$Bar-Ilan University \quad
$^{2}$OriginAI \quad
\\
\texttt{\{aviyamn, iyttor, amirdnc, benari.rami, reut.tsarfaty\}@gmail.com}
}

\iclrfinalcopy
\begin{document}

\maketitle

\begin{abstract}
Multimodal Large Language Models (MLLMs) are typically evaluated using benchmark scores that are often interpreted as stable measures of model capability.
In this work we demonstrate inconsistencies in the VLM/MLLM performance measures in popular benchmarks. 
Instead, rankings tend to align with benchmark identity. That is, tasks within a single benchmark, even those targeting different capabilities, yield similar model rankings.
Crucially, we identify \emph{task formulation}, the textual definition of the task input and output format, as a source of such discrepancies. To study this, we construct controlled variants of benchmarks, 
holding the visual content and semantic goal fixed for each item, while varying the task formulation (binary, multiple-choice, or open-ended). 
We demonstrate that this change can substantially alter model success on the same example, the resulting overall model rankings\rev{, and on items verified to be semantically equivalent across formulations. Model rankings are therefore conditional on task formulation: a single-format ranking reflects performance under that formulation, not a formulation-independent measure of capability}.
A natural response is to evaluate tasks under multiple formulations, but this substantially increases evaluation costs. To mitigate this, we propose a {\em formulation-aware subset selection} based on {Item Response Theory} (IRT). 
This approach efficiently approximates multi-formulation evaluation using compact subsets, which we confirm recover the performance trends as the full matrix\rev{, and better preserve worst-case agreement across formulations than standard IRT or random selection}.
We conclude that reliable MLLM evaluation must account for variation across task formulations\rev{, with leaderboards reporting formulation-conditional rankings}, and offer an effective and efficient protocol to do so.

\end{abstract}

\begin{figure*}[h!]
    \centering
    \begin{minipage}{0.3\textwidth}
        \centering
        \includegraphics[width=\textwidth]{figures/apple_example.png}
        
        \vspace{2pt}
        {\small\textbf{Input Image}}
    \end{minipage}
    \hfil
    \begin{minipage}{0.60\textwidth}
        \small
        \renewcommand{\arraystretch}{1.3}
        \begin{tabular}{|p{\textwidth}|}
        \hline
        
        \textbf{Task Formulation: Binary} \\
        \textbf{Q:} Is there only one real apple in this picture? \\
        \textbf{Model Prediction:} \textcolor{green!60!black}{Yes \checkmark} \\ \hline
        
        \textbf{Task Formulation: Multiple-Choice (MCQ)} \\
        \textbf{Q:} How many real apples are in this picture? \\
        (A) Four (B) Two \textbf{(C) One} (D) Info missing (E) None \\
        \textbf{Model Prediction:} \textcolor{green!60!black}{(C) \checkmark} \\ \hline
        
        \textbf{Task Formulation: Open-Ended} \\
        \textbf{Q:} How many real apples are in the picture? \\
        \textbf{Model Prediction:} \textcolor{red}{``There are \textbf{two} real apples in the picture.'' \ding{55}} \\ \hline
        
        \end{tabular}
    \end{minipage}

    \captionsetup{font=small}
    \caption{\textbf{Evaluation Instability in MLLMs.} 
    The same semantic task can yield different outcomes across formulations.
    The image and underlying semantic target are fixed while the textual task formulation varies. Models may answer the resulting formulations differently, illustrating that evaluation outcomes depend not only on the visual content and capability being tested, but also on how the task is formulated.
    }
    
    \label{fig:teaser}
\end{figure*}

\section{Introduction}\label{sec:introduction}
Benchmark scores are the default mechanism for evaluating progress in multimodal large language models (MLLMs). Suites such as MME, MMBench, and MM-Vet (\cite{mme,mmbench,mmvet}) are routinely used to compare models, implicitly assuming that tasks intended to measure a specific \emph{capability} (e.g., OCR, spatial reasoning) serve as stable, interchangeable 
units of evaluation. Under this assumption, leaderboard rankings are interpreted as reliable evidence of relative model quality for that underlying capability (\cite{vlmevalkit, huggingface_lmsys_leaderboard}).

In this work, we demonstrate that this assumption is frequently violated in multimodal evaluation, revealing inconsistencies in model rankings. 
To make this precise, we distinguish between a \emph{benchmark}, which defines an evaluation suite; a \emph{task}, which specifies an individual evaluation problem; its intended \emph{capability}, which describes the ability it is designed to measure; and its \emph{task formulation}, namely the textual input and output structure used to pose and evaluate it.

Through an extensive analysis of a model-by-task performance matrix spanning more than 250 MLLMs and multiple multimodal benchmarks, we find that model rankings are more strongly associated with benchmark identity than with the capability being evaluated (Section~\ref{sec:global_structure}). Factor Analysis (FA)~\cite{fabrigar_factor_analysis} confirms this structural divergence: tasks from the same benchmark tend to share model-ordering structure, whereas tasks targeting the same capability across different benchmarks do to a much lesser degree. 
Thus, capability labels alone do not define a transferable unit for comparing models: the model ordering induced by one benchmark need not transfer to another benchmark targeting the same capability.
This benchmark-driven structure stands in stark contrast to recent findings in uni-modal LLM evaluation, where tasks targeting the same capability tend to share a latent organization across datasets~\cite{maimon2026benchmarksskillslowrankfactors} and LLM benchmark performance can be explained by a small set of latent capabilities. This divergence raises a natural question: what aspects of MLLM benchmark design contribute to this instability? 

We identify \emph{task formulation} as one primary source of the observed instability. While the visual input and semantic goal of a task may remain identical, different formulations, such as binary, multiple-choice, and open-ended questions, require substantially different prediction behaviors. To isolate this effect, we constructed controlled formulation variants of examples from MME, MMBench, and OCRBench~\cite{mme, mmbench, ocrbench}, allowing only the textual formulation to vary while keeping the image and semantic goal fixed (Section~\ref{sec:format}).

Across all three benchmarks, changing the task formulation alone substantially alters model rankings. Agreement between rankings induced by different formulations, measured using Kendall's $\tau$, is often low and can approach zero. The effect is also visible at the instance level: the same model can succeed under one formulation and fail under another for the same image and semantic goal. Together, these results demonstrate that model rankings are conditional on task formulation rather than invariant measures of capability\rev{: a ranking obtained under one formulation reflects performance under that formulation, and should not be read as a formulation-independent ranking of the capability}.

Since benchmark leaderboards are routinely used to compare MLLMs, instability in model rankings undermines their role as reliable evidence for relative model performance on a desired capability.
A natural response is to evaluate models across multiple formulations rather than relying on a single fixed formulation. However, evaluating every example under multiple formulations substantially increases computational and API costs. We therefore propose a \emph{formulation-aware IRT-based subset-selection} method (Section~\ref{sec:subset_selection})~\cite{lord1980applications} that identifies informative examples while accounting for formulation-dependent variability. We show that compact subsets\rev{, comprising $2.3$-$10\%$ of the items per benchmark ($k=100$),} can recover the ranking structure of substantially larger multi-formulation evaluations, while explicit formulation coverage improves robustness across evaluation conditions.

Our core contributions are threefold:
(1)~
We demonstrate, across multiple multimodal suites, that model rankings align more strongly with benchmark identity than with the underlying capabilities the benchmarks intend to measure.  
(2)~
We isolate task formulation as a critical source of this instability, showing that varying the task formulation while holding visual and semantic content fixed substantially alters relative model rankings.  
(3)~
We introduce a formulation-aware IRT subset selection method, demonstrating that compact subsets can accurately recover the full ranking structure of massive multi-formulation evaluations.  

We release the formulation-augmented versions of MME, MMBench, and OCRBench, together with our evaluation and subset-selection code.

\section{Evaluation Setup and Benchmark-Dependent Model Rankings}

A central challenge in multimodal evaluation is determining whether individual benchmark tasks provide a consistent basis for comparing models. To investigate this, we reconstruct a unified model-by-task performance matrix from standardized predictions across multiple benchmarks.

\subsection{Evaluation Setup}

\paragraph{Model-by-task performance matrix.}

For each model $m \in \mathcal{M}$ and task $t \in \mathcal{T}$, we compute a normalized performance score $p_{m,t} \in [0,1]$ using the task's standard evaluation procedure, forming the model-by-task performance matrix:
$\Pi \in [0,1]^{|\mathcal{M}| \times |\mathcal{T}|},$
where each entry $\Pi_{m,t}$ denotes the performance of model $m$ on task $t$.
This representation allows us to compare the model-ordering structure induced by different tasks and, in particular, to test whether tasks targeting the same capability produce similar rankings across benchmarks.

\paragraph{Prediction data and scoring.}

We reconstruct task-level performance directly from raw prediction files using the \textsc{VLMEvalKit} framework~\cite{vlmevalkit}, ensuring consistent parsing and scoring procedures across the evaluation suite. 
For categorical, binary, and multiple-choice tasks, predictions are evaluated against the task's reference answers using the corresponding benchmark-defined metric, such as accuracy or F1. Scores are normalized to $[0,1]$ and averaged across examples. 
For free-form generative tasks, correctness is scored on a 0-9 scale using \textsc{DeepSeek-Reasoner}~\cite{deepseek_r1} as a judge, then normalized to $[0,1]$ and averaged across examples. While LLM-based evaluation can introduce noise~\cite{llm_judge_bias}, our findings remain consistent when restricting analysis to classification tasks.

\paragraph{Benchmark suite.}

We evaluate over 250 MLLMs across a diverse suite of benchmarks, including MME~\cite{mme}, MMBench~\cite{mmbench}, MM-Vet~\cite{mmvet}, OCRBench~\cite{ocrbench}, HallusionBench~\cite{hallusionbench}, AI2D~\cite{ai2d}, and MathVista~\cite{mathvista}. 
Because these benchmarks contain tasks targeting overlapping capabilities (e.g., OCR, spatial reasoning), we can directly compare model rankings across datasets. For the controlled formulation experiments in Section~\ref{sec:format}, we utilize a fixed subset of 16 modern MLLMs.

\rev{\paragraph{Capability labels.}}
\rev{We distinguish a \emph{task} from a \emph{capability}. A task is a category of items as defined and reported by its benchmark (e.g., MME OCR or OCRBench Text Recognition)~\cite{mme,mmbench,ocrbench}. These per-category scores are what practitioners see when comparing models~\cite{vlmevalkit}. A capability is the skill that a task is designed to measure (e.g., OCR / text recognition), and tasks from different benchmarks can target the same capability. To assign capabilities, one author and an LLM (Claude Opus 4.6~\cite{claude}) independently mapped all $87$ tasks to a shared set of $14$ capability labels (Cohen's $\kappa=0.92$; Appendix~\ref{app:capability_pairs}). Two tasks share a capability if they have the same label.}

\paragraph{Why benchmark identity matters.}
The benchmarks we use differ not only in the capabilities they target, but also in image distributions, annotation procedures, task formulations, and evaluation protocols. Consequently, two tasks intended to measure a similar capability may differ substantially in how questions are phrased, how responses are structured, and how answers are evaluated. 

\subsection{Benchmark-Dependent Model Rankings}\label{sec:global_structure}

Recent work demonstrates that LLM benchmark performance can be explained by a small number of latent capability factors, where tasks targeting the same capability induce similar model rankings regardless of the dataset~\cite{maimon2026benchmarksskillslowrankfactors}. We ask whether this capability-centered organization holds for MLLMs, or if variations in image distributions, task formulations, and evaluation protocols cause model-ordering to align more strongly with benchmark identity.
We see that \textbf{Benchmark Identity Explains Substantial Variation Beyond Capability Labels}.

\paragraph{Factor Analysis.}
To answer this question, we analyze the global structure of model performance using Principal Axis Factoring (PAF)~\cite{fabrigar_factor_analysis,bartholomew_latent}, following the same methodology used in~\cite{maimon2026benchmarksskillslowrankfactors}. PAF identifies latent factors that explain shared variance among tasks, allowing us to test whether tasks induce similar model-ordering behavior (see Appendix~\ref{app:paf_details} for details).

\begin{figure*}[t]
\centering
\includegraphics[width=1.1\linewidth]{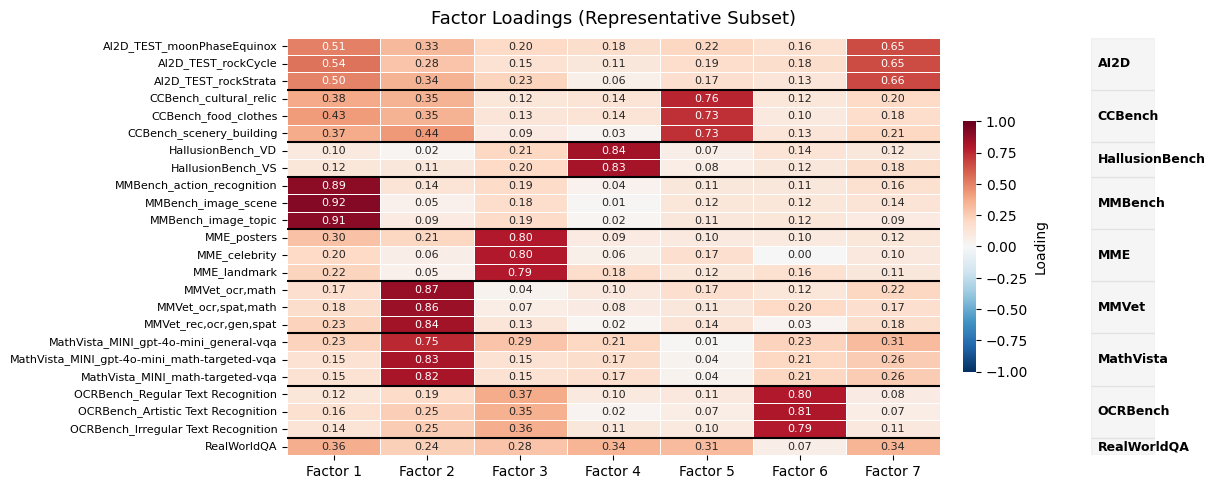}
\caption{
PAF loadings for a representative subset of tasks. Rows represent individual tasks—grouped by their source benchmark on the far right—and columns represent the extracted latent factors. Most benchmarks are associated with a dominant latent factor, indicating that model-ordering behavior is primarily organized by benchmark rather than by shared capability labels. Full matrix in Appendix~\ref{app:paf_full}
}
\label{fig:paf}
\end{figure*}

If model rankings primarily reflect shared capabilities, tasks intended to evaluate the same capability should load on similar latent factors regardless of the benchmark from which they originate.
Instead, Figure~\ref{fig:paf} (representative subset) shows a different pattern. 
Beyond a dominant general factor reflecting overall model strength (Appendix~\ref{app:stability}), most benchmarks are associated with a distinct latent factor\footnote{Figure~\ref{fig:paf} shows loadings after rotation where the shared variance reflected in the first unrotated eigenvalue is distributed across the rotated factors.}.
Tasks from the same benchmark generally load strongly onto the same specific factor, 
while tasks targeting similar capabilities across different benchmarks do not.
Thus, similarities in model-ordering behavior are more strongly associated with benchmark membership than with the intended capability.

\paragraph{Consistency Ranking.}
To quantify this observation, we compared ranking consistency within each benchmark against a null distribution of randomly sampled tasks. 

Tasks from the same benchmark exhibit substantially greater ranking consistency than expected under the null distribution (Fig.~\ref{fig:benchmark_consistency}), 
confirming strong benchmark-dependent structure in model rankings.

These results establish strong benchmark-dependent structure, but do not identify which benchmark properties are responsible for it. Benchmarks differ in image distributions, annotation procedures, response formats, and evaluation protocols, any of which could contribute to the observed structure. We therefore next test whether tasks intended to measure the same capability nevertheless produce different model rankings across benchmarks (further elaboration in~\ref{app:consistency_results}).

\subsection{Cross-Benchmark Disagreement}

To isolate this benchmark-dependent variation, we compare task pairs across different benchmarks intended to evaluate the identical capability (e.g., OCR, localization) but differing in formulation or evaluation procedure. 
We measure ranking agreement using Pearson, Spearman, and Kendall's $\tau$~\cite{kendall_tau} correlations over the model-performance vectors.
\rev{We consider every cross-benchmark pair of tasks that share a capability label and are evaluated on at least $30$ common models ($158$ pairs; Appendix~\ref{app:capability_pairs}). Their median Kendall's $\tau$ is $0.43$ (IQR $0.32$-$0.50$, as low as $0.07$ on scene recognition), well below pairs of tasks with the same capability label within a benchmark ($0.64$), and no higher than pairs of \emph{unrelated} tasks from the same benchmark ($0.44$).}

As shown in Table~\ref{tab:cross_benchmark}, agreement is \rev{limited}. Even closely related tasks yield low Kendall’s $\tau$ (e.g., 0.12), and no task pair reaches consistent alignment. 
\begin{table}[t]
\centering
\caption{Cross-benchmark agreement for task pairs targeting the same capability \rev{(1 one-to-one pair per capability; all $158$ pairs in Appendix~\ref{app:capability_pairs})}. Low Kendall’s $\tau$ indicates that capability labels (e.g., OCR) do not guarantee consistent model rankings across benchmarks}
\resizebox{0.8\columnwidth}{!}{
\begin{tabular}{lccc}
\toprule
Task Pair & Pearson & Spearman & Kendall $\tau$ \\
\midrule
\textit{MME} OCR vs. \textit{OCRBench} Text Recognition & 0.34 & 0.18 & 0.12 \\
\rev{\textit{MME} Scene vs. \textit{MMBench} Image Scene} & \rev{0.39} & \rev{0.19} & \rev{0.12} \\
\textit{MME} Celebrity vs. \textit{MMBench} Celebrity & 0.50 & 0.49 & 0.34 \\
\rev{\textit{MME} Numerical vs. \textit{MathVista} Math VQA} & \rev{0.68} & \rev{0.67} & \rev{0.49} \\
\textit{MME} Position vs. \textit{MMBench} Localization & 0.67 & 0.66 & 0.50 \\
\rev{\textit{MMBench} Struct.\ Image-Text vs. \textit{OCRBench} Doc VQA} & \rev{0.78} & \rev{0.78} & \rev{0.58} \\
\bottomrule
\end{tabular}
}
\label{tab:cross_benchmark}
\end{table}
These results show that \textbf{task labels/names/definitions alone don't define a transferable unit of evaluation}: tasks labeled as targeting similar capabilities can induce substantially different model rankings across benchmarks (Further benchmark-level analysis in Appendix~\ref{app:benchmark_ranking}, ~\ref{app:task_pairs}).

\paragraph{Summary.}

Both latent-factor and direct ranking analyses show model orderings are \rev{more} consistent within individual benchmarks than across tasks targeting the same capability. 
Therefore, capability labels do not guarantee transferable model rankings across benchmarks. 
Next (\ref{sec:format}), we isolate task formulation as one source of this instability.

\section{Task Formulation as a Source of Evaluation Instability}\label{sec:format}

Section~\ref{sec:global_structure} showed that model rankings often vary across benchmarks, even when tasks target similar capabilities. 
We now ask whether \emph{task formulation} (textual input \& output structure through which a task is presented) can itself alter model rankings, while holding the visual input and semantic goal fixed.
To test this, we construct controlled formulation variants and measure their effects on aggregate performance, model rankings, and instance-level correctness.

\subsection{Setup: Controlled Formulation Variation}

We study formulation effects using three widely used VLM benchmarks: MME~\citep{mme}, MMBench~\citep{mmbench}, and OCRBench~\citep{ocrbench}.

For each benchmark, we construct Binary, Multiple-Choice (MCQ), and Open-ended formulations while preserving the original image and semantic goal \rev{(Appendix~\ref{app:augmentation_details})}. This enables controlled comparison across formulations while minimizing changes to task content.
We use 3 distinct LLMs for augmentation and randomly sample among their outputs to minimize generator specific phrasing artifacts.
\rev{To verify that the formulations of each item are equivalent, two VLMs from different model families checked every item for four criteria (same target fact, a single answer determinable from the image, no added subtask, consistent reference answers). An item is kept as verified only if both models accept it, which holds for $89.2\%$, $80.3\%$, and $88.8\%$ of the items. A manual check of $1{,}500$ items agrees with this decision on $88.2\%$ of them (Appendix~\ref{app:audit}).} To rule out evaluation artifacts, all formats are scored by the LLM judge and cross-checked against exact match \rev{($99.2\%$ agreement on Binary and $98.9\%$ on MCQ), for open-ended responses, a second judge from a different model family agrees with the first on $93.8\%$ of a sample ($\kappa=0.87$)}. On 500 human-annotated items, the judge agrees with human labels in 92\% of cases (Cohen's $\kappa{=}0.83$\rev{; $97\%$, $97\%$, and $89\%$ on Binary, MCQ, and Open-ended}).
Full details are in Appendix~\ref{app:augmentation_details}.
We evaluate 16 modern MLLMs spanning both proprietary and open-source systems \rev{(Appendix~\ref{app:models})}.

\subsection{Aggregate Effects Across Benchmarks}

We first ask whether changing the task formulation while holding the visual input and semantic target fixed is sufficient to alter model rankings.

\begin{figure*}[t]
\centering
\includegraphics[width=0.32\linewidth]{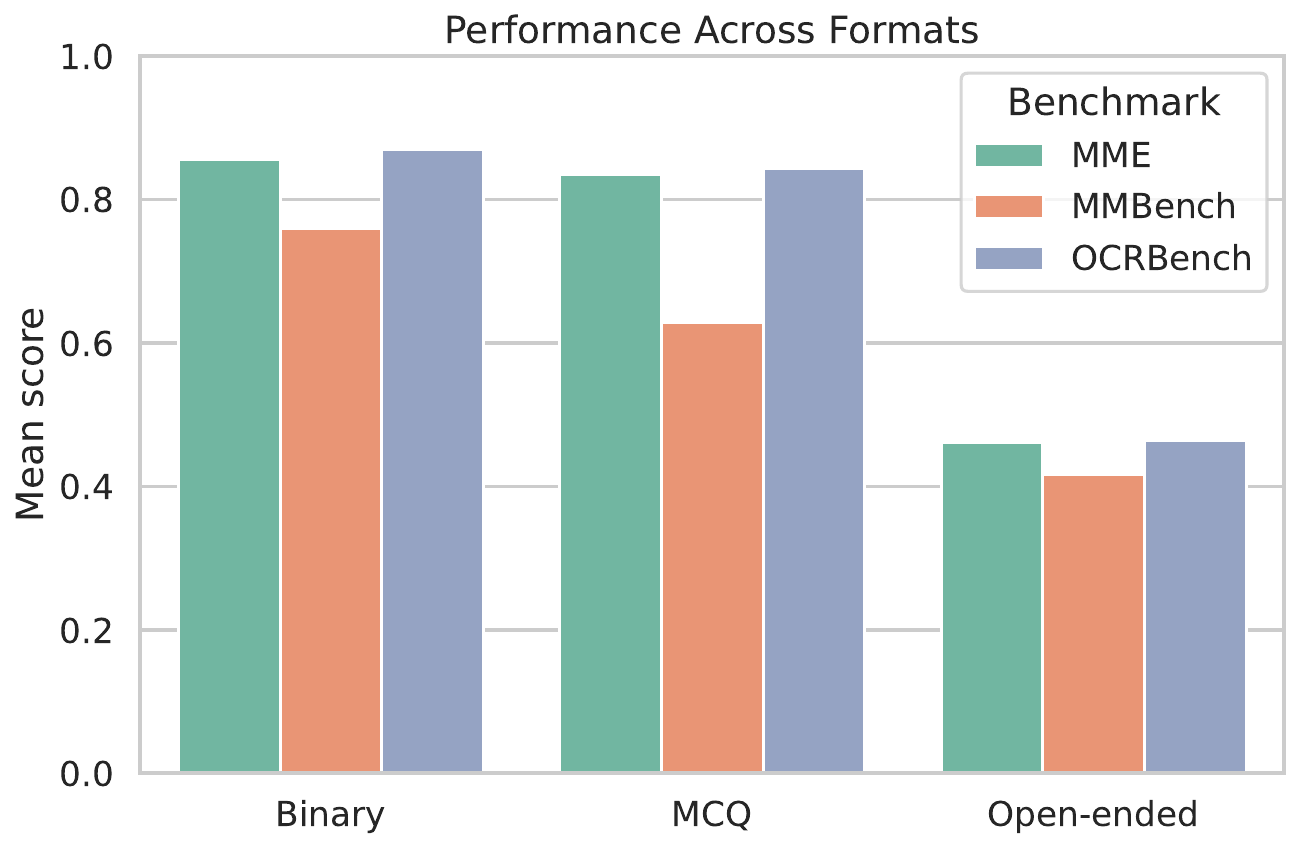}
\includegraphics[width=0.32\linewidth]{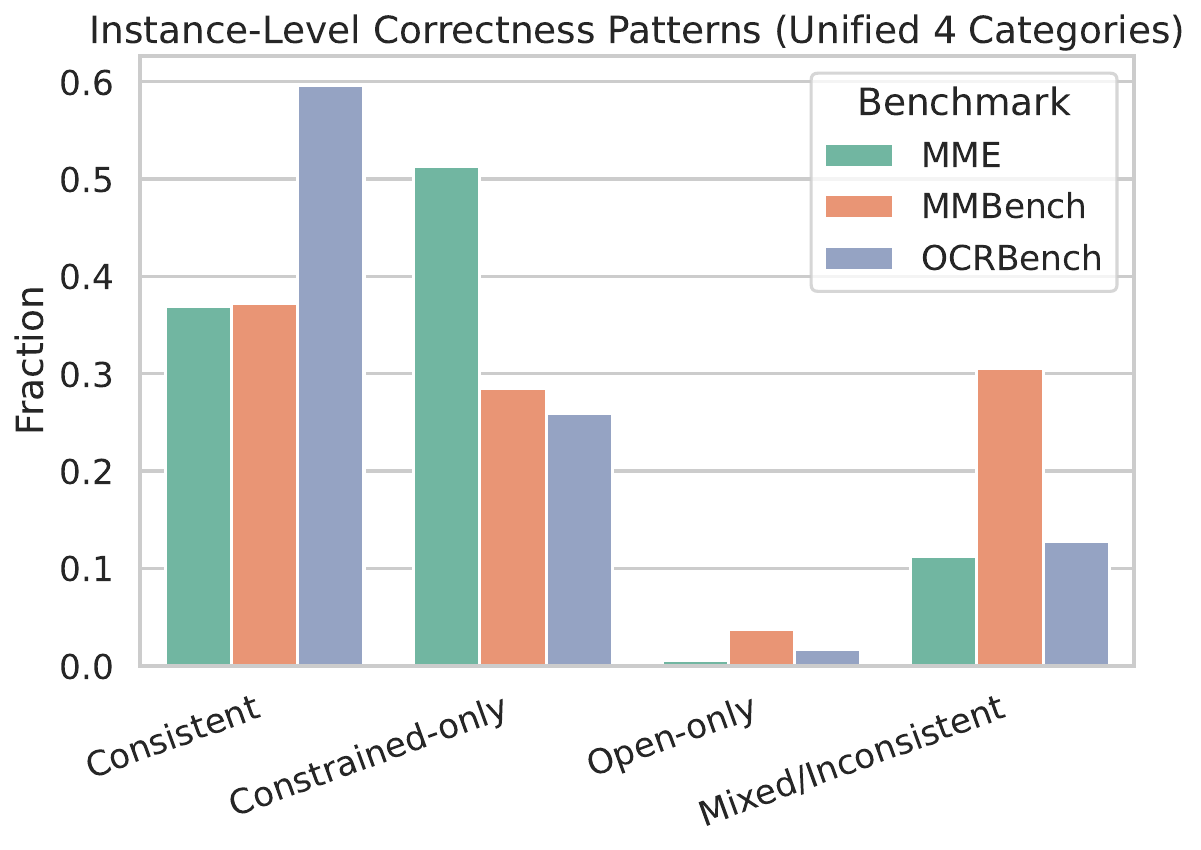}
\includegraphics[width=0.32\linewidth]{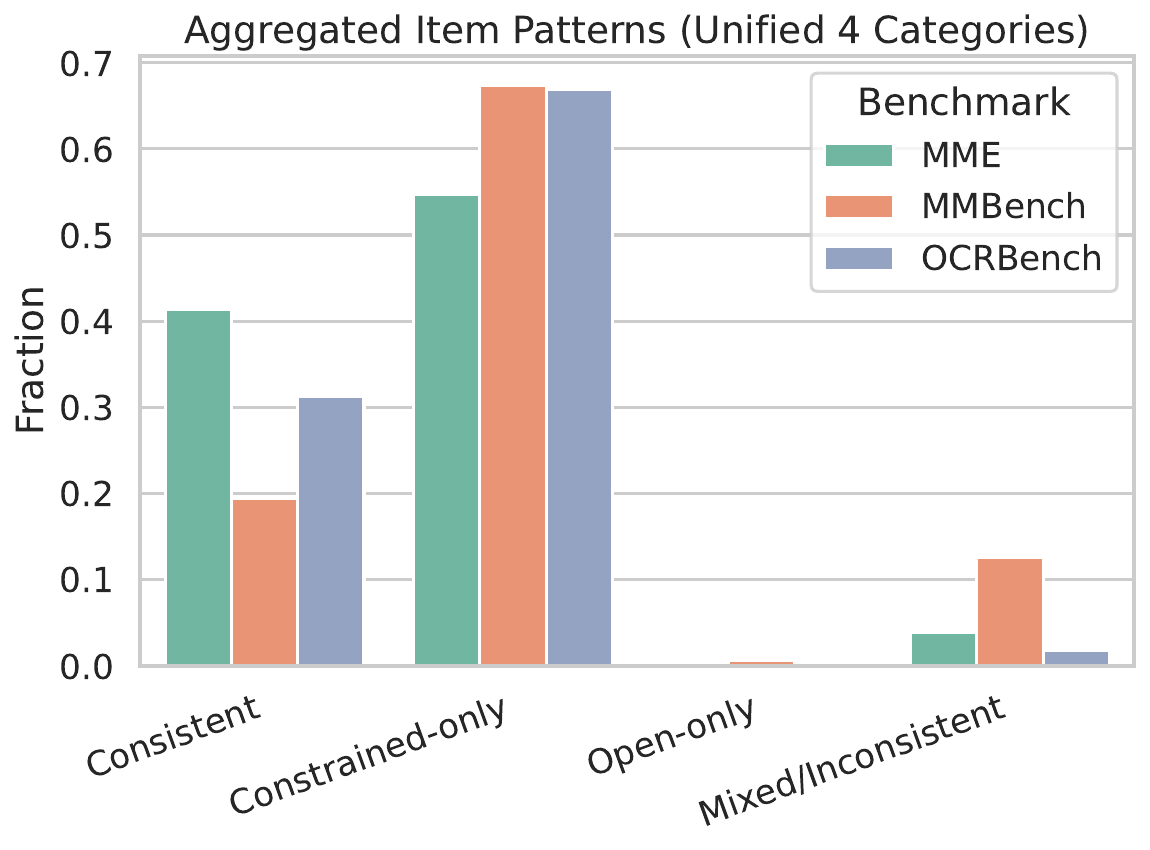}
\caption{
\textbf{(a)} Mean performance across formulations.
\textbf{(b)} Instance-level correctness patterns.
\textbf{(c)} Item-level correctness patterns.
}
\label{fig:format_effects}
\end{figure*}

Figure~\ref{fig:format_effects}(a) reports average performance across formulations and benchmarks. Across all three benchmarks, constrained formulations (Binary and MCQ) consistently yield higher success rates than Open-ended evaluation despite preserving the underlying visual content and semantic goal.

Table~\ref{tab:formulation_ranking} shows that rank agreement remains low across all benchmarks, well below within-format agreement between disjoint item samples (last row).
Several formulation pairs exhibit near-zero or even negative correlations, indicating that models that perform well under one formulation may rank substantially lower under another (more in Appendix~\ref{app:within_format}).
\rev{In practical terms, switching formulation reverses the order of $29$-$62\%$ of model pairs, and no two formulations agree on the top-ranked model or on the top-3 models in any of the three benchmarks (Appendix~\ref{app:reversals}). 
This holds on the verified-equivalent items (Table~\ref{tab:formulation_ranking}), under EM scoring (99.2\% agreement on Binary and 98.9\% on MCQ) and a second judge (from a different model family that agrees with the first on 93.8\% of a sample ($\kappa = 0.87$)). Also, after removing categories where most models are near saturation (Appendix~\ref{app:robustness}).}

These correlations are comparable to, and often lower than, the cross-benchmark correlations in Section~\ref{sec:global_structure}: changing the task formulation, with images and semantic goals fixed, alters rankings as much as switching to an entirely different benchmark. 
The effect is striking: with images and semantic goals fixed, ranking instability cannot be explained solely by visual content or capability coverage.

\begin{table}[t]
\centering
\small
\setlength{\tabcolsep}{5pt}
\caption{Kendall $\tau$ across formulations (95\% bootstrap CIs\rev{, disjoint samples of $200$ items}). \textit{Within-format}: agreement between disjoint item samples of the same formulation. $^{*}$: significantly below within-format (Appendix~\ref{app:within_format}). \rev{Bottom: items verified as equivalent across formulations by both evaluators (Appendix~\ref{app:audit}).}}
\label{tab:formulation_ranking}
\begin{tabular}{lccc}
\toprule
Formulation Pair & MME & MMBench & OCRBench \\
\midrule
\multicolumn{4}{l}{{\textit{All items}}} \\
Binary vs.\ MCQ  & {$0.39 \pm 0.21^{*}$} & {$0.18 \pm 0.24^{*}$} & {$-0.05 \pm 0.18^{*}$} \\
Binary vs.\ Open & {$-0.12 \pm 0.17^{*}$} & {$-0.17 \pm 0.18^{*}$} & {$-0.03 \pm 0.21^{*}$} \\
MCQ vs.\ Open    & {$0.30 \pm 0.22^{*}$} & {$0.22 \pm 0.25^{*}$} & {$0.39 \pm 0.23^{*}$} \\
\textit{Within-format} & {$0.72 \pm 0.09$} & {$0.73 \pm 0.10$} & {$0.73 \pm 0.10$} \\
\midrule
\multicolumn{4}{l}{\rev{\textit{Verified-equivalent items ($1{,}059$ / $3{,}475$ / $888$)}}} \\
\rev{Binary vs.\ MCQ}  & \rev{$0.40 \pm 0.20^{*}$} & \rev{$0.19 \pm 0.24^{*}$} & \rev{$-0.08 \pm 0.19^{*}$} \\
\rev{Binary vs.\ Open} & \rev{$-0.13 \pm 0.16^{*}$} & \rev{$-0.20 \pm 0.17^{*}$} & \rev{$-0.02 \pm 0.21^{*}$} \\
\rev{MCQ vs.\ Open}    & \rev{$0.29 \pm 0.21^{*}$} & \rev{$0.18 \pm 0.27^{*}$} & \rev{$0.40 \pm 0.21^{*}$} \\
\rev{\textit{Within-format}} & \rev{$0.73 \pm 0.09$} & \rev{$0.73 \pm 0.10$} & \rev{$0.72 \pm 0.10$} \\
\bottomrule
\end{tabular}
\end{table}

\paragraph{Structural Effects of Formulation}

Beyond aggregate rankings, we investigate whether formulation influences the structure of model behavior.

We report formulation-conditioned correlation analyses for all three benchmarks. Across benchmarks, tasks sharing the same formulation exhibit stronger behavioral similarity than tasks sharing semantic content but differing in formulation: the mean Kendall’s $\tau$ between pairs of tasks is 0.20, 0.40, and 0.35 within a formulation, compared with 0.07, 0.01, and 0.05 across formulations, on MME, MMBench, and OCRBench. Also, the same task evaluated in two formulations agrees less ($\tau \approx$ 0.09) than different tasks evaluated in the same formulation (Appendix~\ref{app:mme_structure}).

These results provide structural evidence that formulation influences the correlation structure of model rankings, complementing the benchmark-dependent effects observed in Section~\ref{sec:global_structure}.
\rev{
Moreover, formulation does not act only as a uniform change in difficulty. If it did, a formulation would make items harder or easier for all models alike, shifting accuracies without changing the order of models. We test this with two response models fitted on 80\% of the responses and evaluated on the rest: one in which each MLLM has a single ability and formulation changes only item difficulty, and one in which each MLLM has a separate ability per formulation (both are item response models, described in Section 4 and Appendix~\ref{app:interaction}). The second model reduces held-out log-loss by 2.7–4.6\% on every fold of all three benchmarks, whereas shuffling the formulation labels gives no gain. Formulation therefore interacts with the model, not only with the item.
}

\subsection{Instance-Level Mechanism}

To understand how ranking instability emerges, we analyze correctness at the level of individual examples.
For model $m$ and item $i$, we record correctness under each formulation:
$
c_{m,i}^{\mathrm{bin}},
\quad
c_{m,i}^{\mathrm{mcq}},
\quad
c_{m,i}^{\mathrm{open}}
\in \{0,1\}.
$

Figure~\ref{fig:format_effects}(b) reports instance-level correctness patterns, while Figure~\ref{fig:format_effects}(c) aggregates these patterns at the item level.
Across all benchmarks, correctness is frequently preserved within constrained formulations but changes substantially when moving to Open-ended evaluation. The dominant formulation-sensitive pattern corresponds to success under Binary and MCQ but failure under Open-ended evaluation. 
This observation should not be interpreted as evidence that constrained formulations provide a more faithful estimate of model capability or that open-ended evaluation is inherently preferable or inferior. 
Rather, it demonstrates that changing the task formulation systematically changes which examples are solved correctly, and consequently alters the relative ordering of models.
Detailed analyses in Appendix~\ref{app:instance_analysis} show that this asymmetry persists across models, task categories, and benchmark families.

Constrained formulations reduce the effective answer space, whereas Open-ended formulations
require free-form generation. These differences systematically change which examples individual
models solve correctly, leading to different aggregate model rankings.
Importantly, our results do not imply that any single formulation provides the `correct' ranking. Instead, they show that model comparisons depend on the chosen evaluation formulation.

\paragraph{Interpretation.} Across MME, MMBench, and OCRBench, changing the task formulation shifts model predictions and rankings at the aggregate, model, task, and instance levels, so task formulation is a systematic source of evaluation variability, not a benchmark-specific artifact. A single formulation therefore gives only a partial picture of model performance, motivating efficient evaluation across formulations.

\section{Efficient  Evaluation via Formulation-Aware Subset Selection}\label{sec:subset_selection}
Sections~\ref{sec:global_structure} and~\ref{sec:format} show that model rankings depend on task formulation. A direct implication is that reliable VLM evaluation should compare models across multiple formulations rather than relying on a single fixed setup\rev{, at least when the formulation a model will face is not known in advance}. However, evaluating every item under multiple formulations substantially increases evaluation cost.
Our goal is not to replace multi-formulation evaluation but to make it feasible, by identifying compact subsets that preserve the ranking obtained from the full formulation-augmented evaluation. 
We introduce an IRT-based \emph{formulation-aware subset selection} framework (Section~\ref{subsec:subsec_frame}), measure ranking and score fidelity across subset sizes (\ref{subsec:subset_compression}), compare joint, formulation-specific, and union subsets (\ref{subsec:tradeoff}), and evaluate the benefit of formulation-aware selection and its generalization across formulations (\ref{subsec:benefit}, \ref{subsec:generalization}).

\subsection{Subset Selection Framework}\label{subsec:subsec_frame}

We aim to select a compact subset of items that preserves relative model rankings. Since discriminative items better distinguish models, we use Item Response Theory (IRT)~\citep{lord1980applications,baker_irt}, where each item is characterized by difficulty and discrimination parameters (2PL).
To account for formulation effects, we allow item difficulty to vary across formulations. For formulation $f \in \mathcal{F}$, the probability that model $m$ correctly answers item $i$ is
$P\big(c_{m,i}^{(f)} = 1\big) = \sigma\big(a_i(\theta_m - b_{i,f})\big),$
where $\theta_m$ is a latent model parameter used only to score item informativeness, $a_i$ is item discrimination, and $b_{i,f}$ is the difficulty of item $i$ under formulation $f$. Absorbing formulation variance into $b_{i,f}$ relaxes standard IRT's unidimensionality assumption.
\rev{Since $\theta_m$ is shared across formulations, the model captures formulation-dependent difficulty but cannot represent rank reversals between formulations. We therefore use IRT only to score the informativeness of items: rankings are always computed from the observed responses on the selected subset, reversals are measured directly by $\tau_{\min}$, and the formulation-specific and union subsets (Section~\ref{subsec:tradeoff}) estimate a separate ability per formulation.}

Subsets of size $k$ maximize mean Fisher information across formulations, $\frac{1}{|\mathcal{F}|}\sum_{f} I_{i,f}(\hat{\theta})$) (details in Appendix~\ref{app:irt}). 
We evaluate subsets using three complementary criteria:
    (1)~\textbf{Ranking fidelity:} agreement between model rankings on the full dataset and on the subset, measured by Kendall's $\tau$;
    (2)~\textbf{Score fidelity:} error in absolute performance estimates, measured by MAE; and 
    (3)~\textbf{Robustness:} worst-case ranking agreement across formulations, $\tau_{\min} = \min_{f\in\mathcal{F}} \tau_f$.
The framework operates directly on the model-by-item performance matrix and is benchmark- and model-agnostic.

\subsection{Subset Size and Compression}\label{subsec:subset_compression}

\begin{figure*}[t]
\centering
\includegraphics[width=\linewidth]{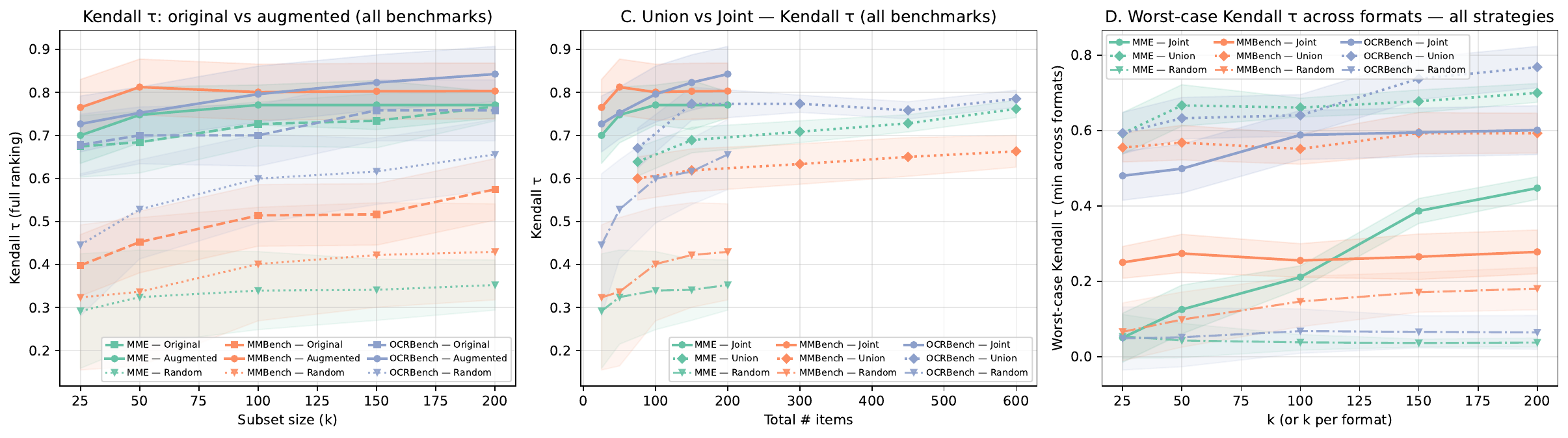}
\caption{
Subset selection performance across MME, MMBench, and OCRBench.
\textbf{Left:} Ranking fidelity vs. subset size for original and augmented benchmarks \rev{random subsets are shown as mean $\pm$ 1 std over 100 draws}.
\textbf{Middle:} Overall ranking fidelity for joint and union subsets.
\textbf{Right:} Worst-case formulation ranking fidelity for joint vs. union subsets.
  }
\label{fig:subset_kendall_all}
\end{figure*}

Figure~\ref{fig:subset_kendall_all} (left) shows that ranking fidelity improves rapidly with subset size on all three benchmarks, for both original and formulation-augmented data. With \rev{$k=100$ items ($8.4\%$, $2.3\%$, and $10.0\%$ of the MME, MMBench, and OCRBench pools), joint IRT selection reaches $\tau = 0.77$, $0.80$, and $0.80$ with the full ranking, compared with $0.34$, $0.40$, and $0.60$ for random subsets of the same size (Appendix~\ref{app:baselines})}.
Subsets also transfer to unseen models: in 5-fold cross-validation holding out three models from IRT estimation, held-out models deviate from their full-data rank by \rev{a median of $1.0$ position} (vs.\ 5.3 expected under random placement\rev{; the largest deviation, $10$ positions, is for Claude 4 Sonnet on MME, the only model of its family in our pool}).
\rev{Selection requires a one-time multi-formulation evaluation of a set of reference models; fitting the IRT model then takes $1$-$5$ seconds on a laptop CPU, and new models are evaluated only on the subset (Appendix~\ref{app:calibration}).}

This result shows that multi-formulation evaluation doesn't require evaluating all available examples: despite the added variability, the global ranking structure remains highly compressible.

In contrast, score fidelity improves more gradually: MAE decreases steadily but more slowly than ranking error (Appendix~\ref{app:subset_size_full}), indicating that absolute scores are more sample-intensive to estimate than relative ordering. The gap is largest on formulation-augmented benchmarks, where scores aggregate over formulations and are therefore more sensitive to subset composition.

\subsection{Efficiency vs.\ Robustness Trade-off}\label{subsec:tradeoff}

We compare three subset construction strategies:
    (i) \textbf{Joint subsets:} a single subset selected across all formulations (joint selection doesn't assume a shared model ability; it seeks shared ranking information across formulations).
    (ii) \textbf{Formulation-specific subsets:} separate subsets optimized for each formulation.
    (iii) \textbf{Union subsets:} the union of formulation-specific subsets.

Figure~\ref{fig:subset_kendall_all} (middle) compares joint and union subsets. Joint subsets achieve strong overall ranking fidelity using substantially fewer samples. This indicates that average ranking structure can be captured efficiently by a compact shared subset.

However, in Figure~\ref{fig:subset_kendall_all} (right), under worst-case evaluation, joint subsets show lower fidelity across formulations, whereas union subsets maintain higher minimum agreement across all three benchmarks. This highlights a trade-off: joint subsets are more compact and preserve average rankings by integrating signals across formulations, while union subsets require more samples but better preserve formulation-specific performance.

\subsection{Benefit of Formulation-Aware Selection}\label{subsec:benefit}

We next compare formulation-aware IRT to standard IRT, which ignores formulation-dependent item behavior. Appendix~\ref{app:irt} shows that formulation-aware IRT consistently improves worst-case ranking fidelity across MME, MMBench, and OCRBench (e.g., $\tau_{\min}$ on MMBench rises from \rev{$-0.36$} to $0.26$. Fig.~\ref{fig:standart_vs_conditioned_irt}).
The improvement is particularly important on benchmarks with strong formulation sensitivity, where standard IRT may select items that preserve average rankings but fail under specific formulations. By allowing item difficulty to vary across formulations, formulation-aware IRT selects items that better preserve evaluation robustness.
These results show that modeling formulation-dependent variability is useful not only for diagnosing evaluation instability, but also for constructing more reliable evaluation subsets.
\rev{Appendix~\ref{app:baselines} compares all strategies at the same number of model calls, including random and stratified random selection and anchor points as in tinyBenchmarks (\cite{polo2024tinybenchmarks}). At $100$ calls, standard IRT reaches $\tau_{\min}=0.21$, $-0.36$, and $0.31$ on MME, MMBench, and OCRBench, compared with $0.31$, $0.26$, and $0.59$ for formulation-aware joint selection; union subsets reach $0.59$, $0.56$, and $0.59$ already at $75$ calls.}

\subsection{Cross-Formulation Generalization}\label{subsec:generalization}

\begin{figure*}[t]
\centering
\includegraphics[width=0.32\linewidth]{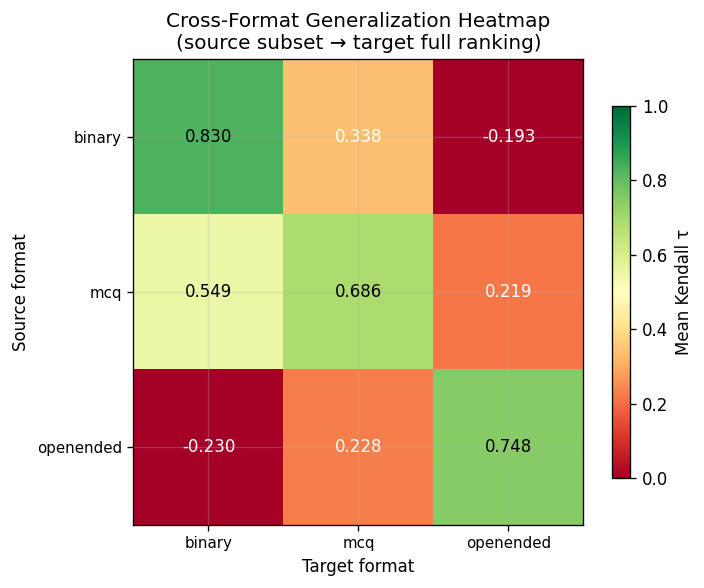}
\includegraphics[width=0.32\linewidth]{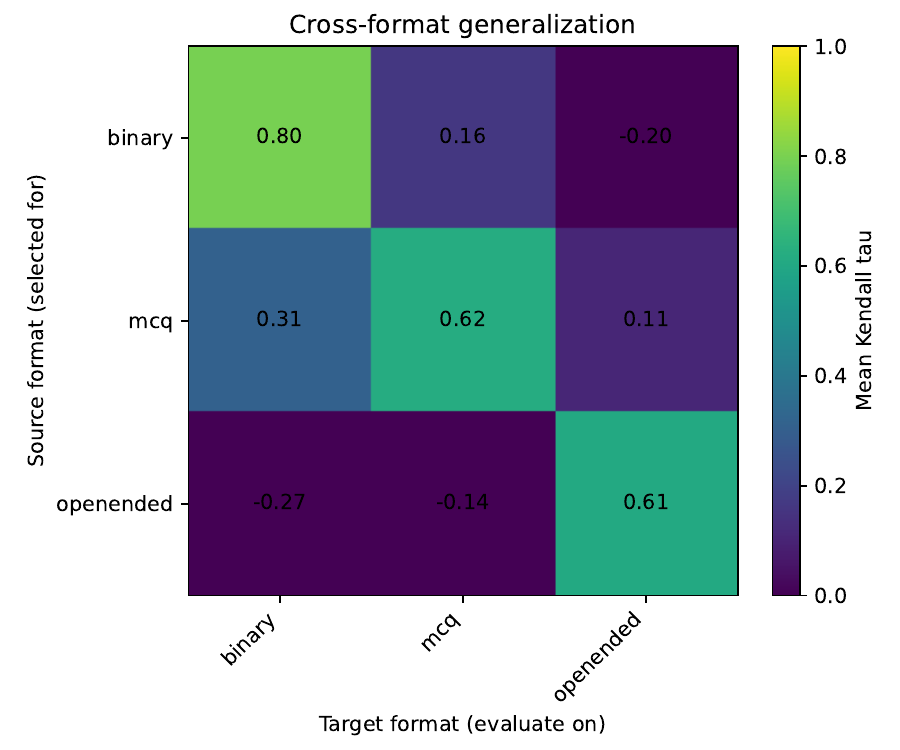}
\includegraphics[width=0.32\linewidth]{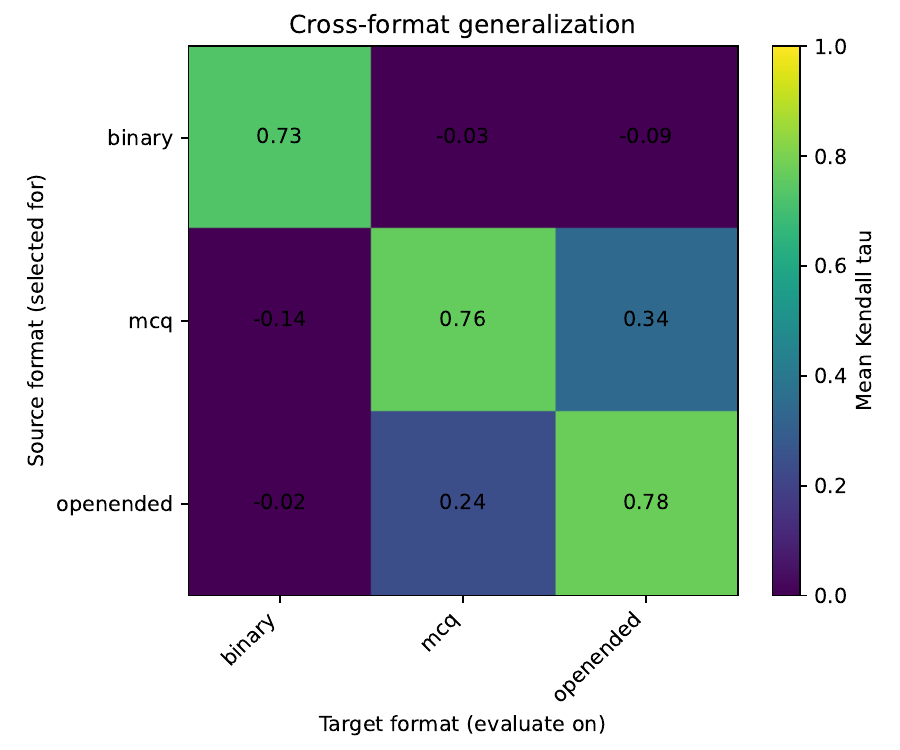}
\caption{
Cross-formulation generalization. Subsets perform best on the formulation used for selection and degrade when evaluated on other formulations.
}
\label{fig:cross_format_heatmap}
\end{figure*}

Figure~\ref{fig:cross_format_heatmap} shows that subsets selected for one formulation generalize imperfectly to others. Performance is highest on the formulation used for selection and degrades when evaluated on others. 
This confirms that different formulations induce partially distinct evaluation signals. It also explains why compact joint subsets can recover average rankings while still underperforming in worst-case evaluation: they do not explicitly guarantee coverage of formulation-specific structure.
Additional analyses of subset behavior across task categories are provided in Appendix~\ref{app:category_subset}.

\paragraph{Summary.}%
If rankings depend on task formulation, robust comparison requires several formulations, and formulation-aware subset selection makes this practical. Across MME, MMBench, and OCRBench, small joint subsets recover most of the full ranking, while larger union subsets add robustness in the worst-case formulation.

\section{Related Work}\label{sec:related_work}

\paragraph{Multimodal benchmark evaluation.}
Benchmarks such as MME, MMBench, and MM-Vet~\cite{mme,mmbench,mmvet} are widely used to rank MLLMs, and prior work has examined dataset bias, distribution shift, and contamination~\cite{torralba_dataset_bias,recht_imagenet}. We instead ask whether rankings remain stable across tasks that target the same capability.

\paragraph{Prompt sensitivity and evaluation design.}
LMs are sensitive to prompt phrasing and format~\cite{prompt_sensitivity,sclar2024quantifying}. \rev{MCQ evaluation has its own artifacts, such as sensitivity to option order and answering from the options alone~\cite{zheng2024large,balepur2024artifacts}, and it can disagree with generative evaluation of the same questions~\cite{wang2024look}. For MLLMs, CircularEval~\cite{mmbench} tests robustness to option order, and MMStar~\cite{chen2024mmstar} removes items solvable without the image.} In contrast, we study how task formulation changes \emph{relative model rankings} showing that changing formulation alone can substantially alter model comparisons even when visual content and semantic goals are preserved.

\paragraph{Psychometrics and item selection.}
We use FA~\cite{fabrigar_factor_analysis} and IRT~\cite{lord1980applications} to analyze evaluation structure and select compact subsets. \rev{tinyBenchmarks~\citep{polo2024tinybenchmarks} selects anchor items to estimate performance under a fixed format, and PromptEval~\citep{polo2024prompteval} estimates performance across prompt templates of the same task in text-only settings. Neither varies the input and output structure of the task, and both target average performance.} We \rev{model formulation-dependent item difficulty} and optimize for ranking preservation in the worst-case formulation.

\section{Conclusion}\label{sec:conclusion}

This paper investigates the reliability of multimodal  evaluation through standard benchmarks, demonstrating that model performance on a given capability is not invariant;  it is highly conditioned on  the textual {\em task formulation} and various benchmark-specific design characteristics. 
Changing the textual task formulation while keeping the visual input and semantic target intact can substantially change absolute success rates and change relative model rankings. \rev{A single-format ranking should therefore be read as a ranking under that formulation, not as a ranking of the capability itself.}

\rev{We therefore recommend reporting formulation-conditional rankings. When the formulation a model will face in deployment is known, rankings under that formulation are the relevant ones; when it is not, results across formulations show whether a comparison is robust.}
To make this practical, we propose a {\em formulation-aware subset selection framework} based on Item Response Theory (IRT). We explicitly model format-dependent item difficulty, allowing one to reconstruct overall model rankings with high fidelity using only a small fraction of the total benchmark items.

\section{Limitations}

Our study has several limitations. 
First, we consider only three task formulations (binary, multiple-choice, and open-ended), and open-ended evaluation relies on an LLM-based judge~\cite{llm_judge_bias}, although our findings persist under EM scoring of constrained formats\rev{, a second judge from a different model family, and human validation by one annotator}. 
Second, while controlled experiments involve 16 MLLMs, bootstrapping and the 250-model analysis support robustness, though larger model pools would yield tighter estimates. 
\rev{Third, the selection method uses a shared ability per model and therefore cannot represent rank reversals itself; it requires an initial multi-formulation evaluation of reference models, and a new model with an unusual formulation profile may be ranked less accurately until the subset is recalibrated.}
Finally, we isolate task formulation as one source of evaluation instability. Future work should examine its interaction with dataset-specific biases and other evaluation factors.

\subsection*{AI use statement}
In this work, we used generative AI tools for synthetic data generation and as an automated evaluation judge. Specifically, multiple LLMs were employed to generate plausible distractors and formulate prompt variants for benchmark augmentation, as described in Section~\ref{sec:format} and Appendix~\ref{app:augmentation_details}. 
Additionally, an LLM judge was utilized to score open-ended responses, validated against human annotations. We also used generative AI tools to assist in editing and polishing the manuscript text. We have not used generative AI for drafting paper sections, proving mathematical claims, or research ideation. All AI-generated synthetic items and model evaluations were manually verified on representative subsets by the authors, and we take full responsibility for the final content, claims, and artifacts of this work.

\subsection*{Ethics statement}

This work adheres to standard research ethics guidelines. Our study relies exclusively on publicly available multimodal benchmark datasets and models. The synthetic task augmentations introduced in this paper are derived strictly from these existing public assets and do not introduce private personal data or harmful content. Human validation was conducted solely on public benchmark examples to assess annotation and judge consistency, presenting no ethical concerns.

\subsection*{Reproducibility statement}

To ensure reproducibility, all formal methodologies, including the PAF procedure (Appendix~\ref{app:paf_details}) and the formulation-aware 2PL IRT subset selection framework (Appendix~\ref{app:irt}), are mathematically detailed in the paper. 
The data generation protocols, prompt templates, and LLM judge specifications used for benchmark augmentation are described in Section~\ref{sec:format} and Appendix~\ref{app:augmentation_details}. 
Anonymized source code implementing the evaluation pipelines, subset selection algorithms, and the formulation-augmented benchmark datasets are provided in the supplementary material and will be made publicly available upon release.



\bibliography{references}
\bibliographystyle{arxiv}

\appendix
\section{Principal Axis Factoring Details}\label{app:paf_details}

Principal Axis Factoring (PAF) is an exploratory factor analysis method~\cite{fabrigar_factor_analysis,bartholomew_latent} that decomposes shared variance among observed variables. Given a correlation matrix $R$, PAF seeks a decomposition
\[
R = \Lambda \Lambda^\top + \Psi,
\]
where $\Lambda$ represents factor loadings and $\Psi$ is a diagonal matrix of uniqueness terms.

Unlike PCA, which explains total variance, PAF focuses on common variance shared across variables. The estimation proceeds by iteratively refining communalities and extracting latent factors.

In this work, we apply PAF to the task correlation matrix to identify latent dimensions of shared model-ranking behavior. These latent factors are not tied to explicit capability labels, supporting the analysis in Section~\ref{sec:global_structure}.

\paragraph{Rotation.} 
We apply rotation to the extracted factors, following~\citet{maimon2026benchmarksskillslowrankfactors}. The rotation allows factors to correlate, which is appropriate here because benchmark-specific factors are expected to be correlated through overall model strength. As a result, the general factor evident in the unrotated eigenvalues is not isolated as a single rotated factor but distributed across factors. All reported loadings are rotated loadings.

\section{Robustness of Benchmark-Conditioned Structure}\label{app:structure_robustness}
\subsection{Full PAF Loading Matrix}\label{app:paf_full}

\begin{figure*}[h]
    \centering
    \includegraphics[width=\linewidth]{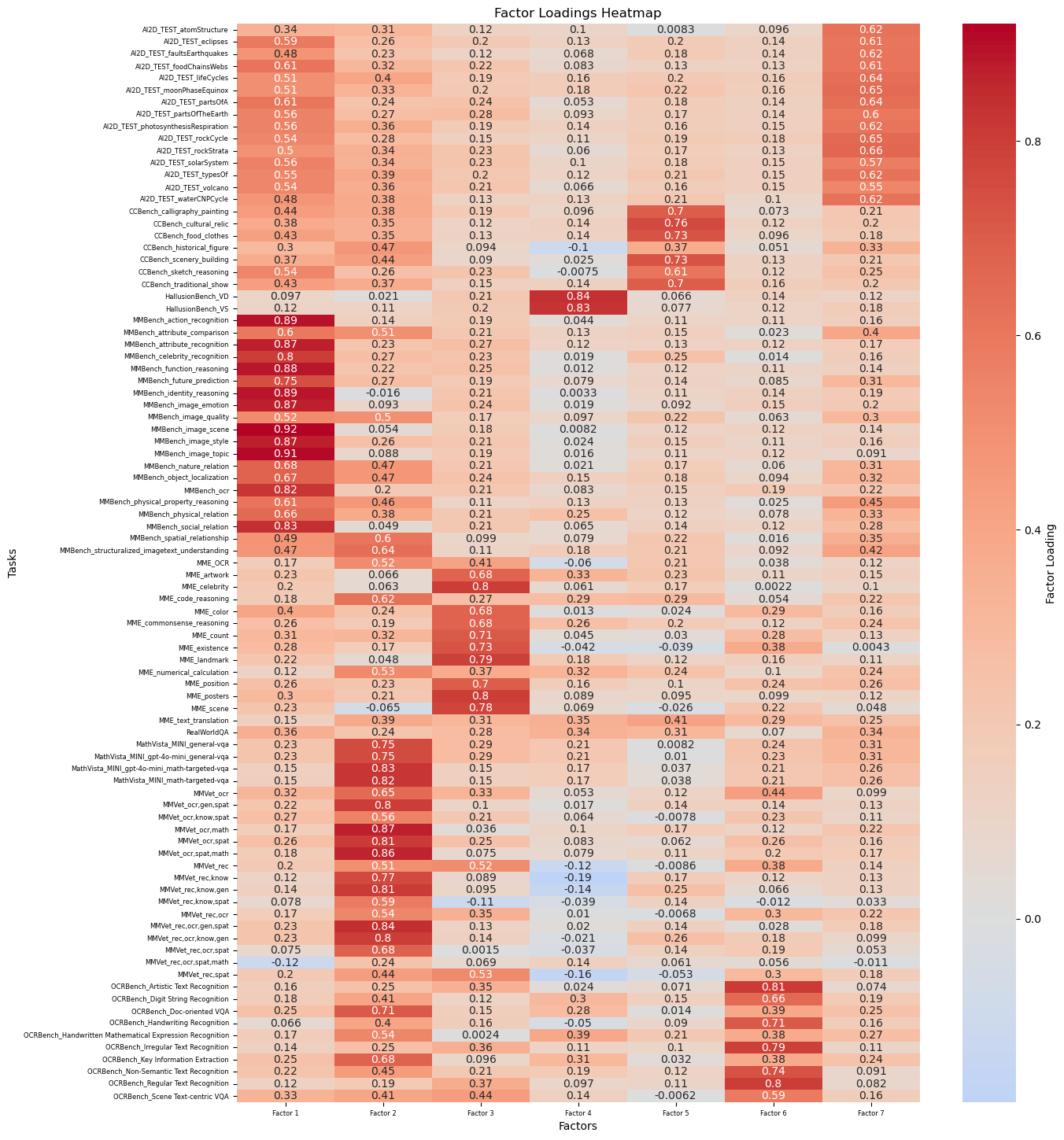}
    \caption{
    Full PAF loading matrix across all tasks. The same benchmark-conditioned structure observed in the main text is visible at full resolution: tasks from the same benchmark consistently co-load on shared latent factors. Compared to the representative subset shown in Figure~\ref{fig:paf}, this visualization provides complete coverage of all tasks.
    }
    \label{fig:paf_full}
\end{figure*}

Figure~\ref{fig:paf_full} shows the full PAF loading matrix across all tasks.

\paragraph{Interpretation.}
The full loading matrix confirms that the benchmark-conditioned structure observed in the main text is not an artifact of selecting a representative task subset. Across the full task set, tasks from the same benchmark consistently co-load on shared latent factors.

\subsection{Normalization Robustness}\label{app:normalization}

We evaluate the robustness of the findings in Section~\ref{sec:global_structure} to different normalization strategies. In addition to the default per-task $z$-score normalization used in the main experiments, we consider:

\begin{itemize}
    \item per-task min-max normalization,
    \item per-benchmark $z$-score normalization.
\end{itemize}

For each normalization scheme, we rerun the full analysis pipeline, including factor analysis, benchmark-conditioned consistency, and benchmark-level ranking correlations.

\subsection{Summary of Results}

Table~\ref{tab:normalization_robustness} summarizes the agreement between each normalization scheme and the baseline.

\begin{table*}[h]
\centering
\small
\caption{
Agreement between normalization schemes and the baseline. Factor structure, benchmark consistency ordering, and cross-benchmark correlations remain highly stable.
}
\begin{tabular}{lccc}
\toprule
Normalization & Mean Factor Congruence & Kendall (Consistency Order) & Kendall (Benchmark Matrix) \\
\midrule
Task $z$-score (baseline) & 1.00 & 1.00 & 1.00 \\
Task min-max & $\approx 0.99$ & $\approx 1.00$ & $\approx 0.98$ \\
Benchmark $z$-score & $\approx 0.97$ & $\approx 1.00$ & $\approx 0.95$ \\
\bottomrule
\end{tabular}
\label{tab:normalization_robustness}
\end{table*}
Overall, factor structure, benchmark consistency ordering, and cross-benchmark ranking relationships remain stable across normalization choices.

\subsection{Factor Stability}\label{app:stability}

We evaluate robustness of the factor structure across factor counts and model subsets.

\begin{figure}[h]
\centering
\includegraphics[width=0.6\linewidth]{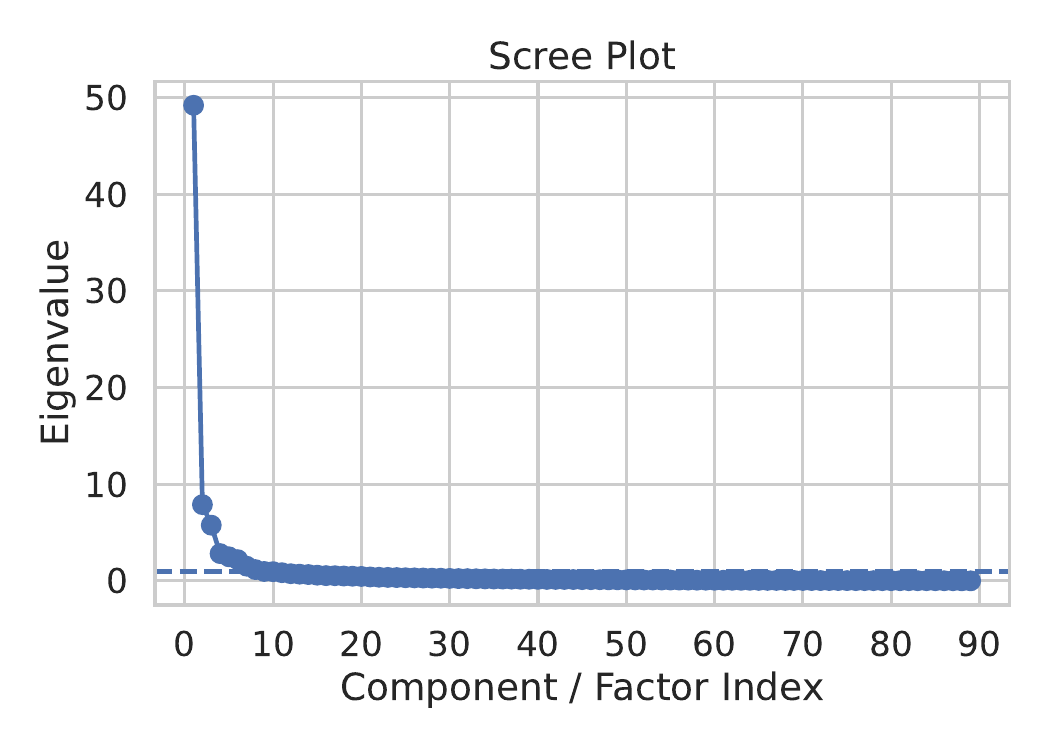}
\caption{Scree plot of eigenvalues.}
\label{fig:scree}
\end{figure}

\begin{figure}[h]
\centering
\includegraphics[width=0.7\linewidth]{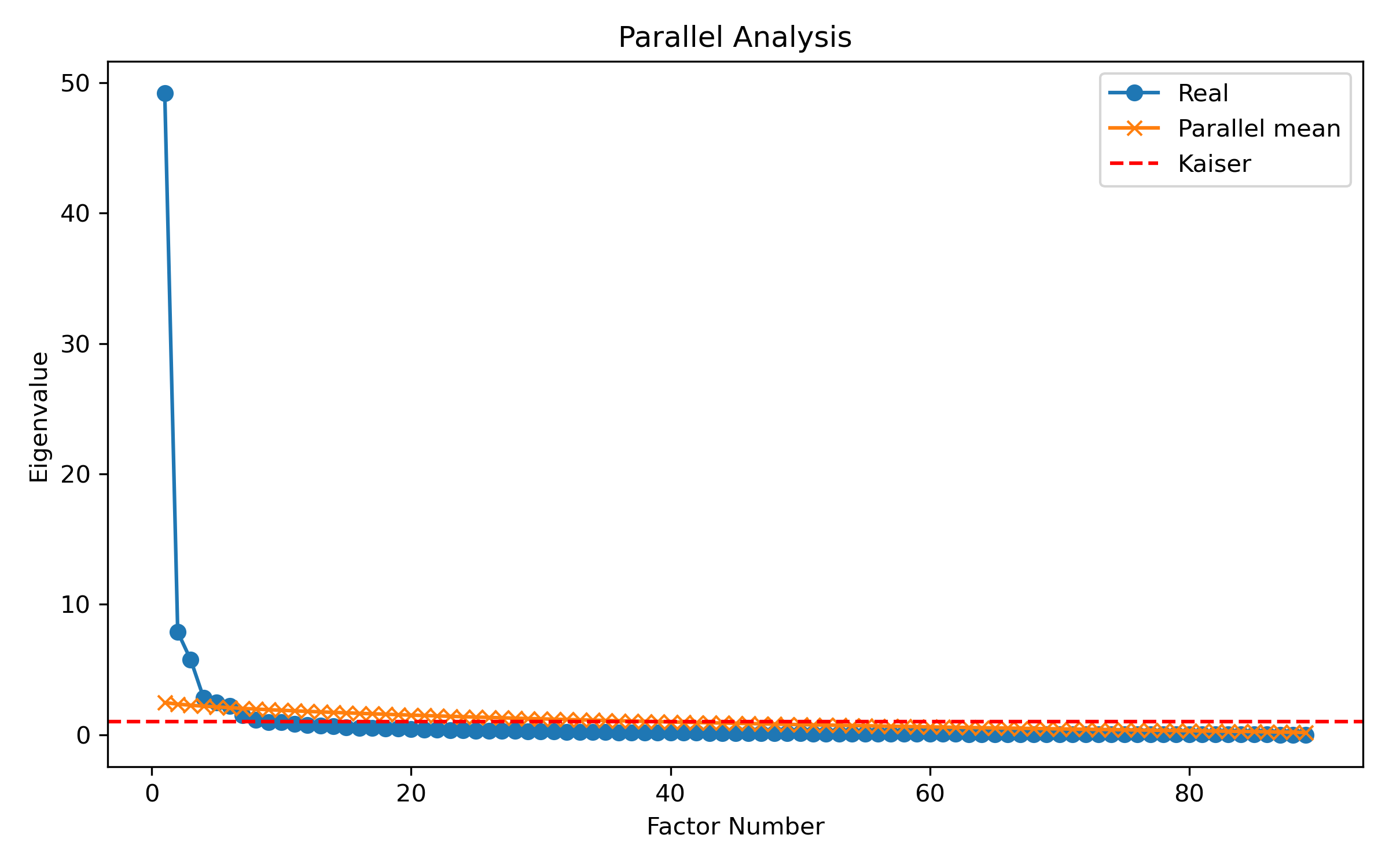}
\caption{Parallel analysis comparing observed eigenvalues to random baseline.}
\label{fig:parallel}
\end{figure}

\paragraph{Factor count selection.}
To determine the appropriate number of factors, we use both scree analysis~\cite{cattell_scree} and parallel analysis~\cite{horn_parallel}. Figure~\ref{fig:scree} shows the scree plot of eigenvalues, while Figure~\ref{fig:parallel} compares observed eigenvalues to a random baseline.
The first eigenvalue ($\approx$49 across $\sim$90 tasks) indicates a dominant general factor: stronger models tend to perform well across all tasks. Our claim concerns the structure beyond this factor. The additional factors retained by parallel analysis align with benchmark identity rather than with capability labels (Figure~\ref{fig:paf}).

\paragraph{Stability across factor counts.}
We evaluate the robustness of the factor structure by fitting PAF models with varying numbers of factors $k \in \{5,6,7,8,9\}$ and computing congruence between neighboring solutions using Tucker's congruence coefficient~\cite{lorenzo_congruence}.
Table~\ref{tab:factor_congruence} reports the resulting congruence scores.

\begin{table}[h]
\centering
\small
\caption{
Factor congruence across different numbers of factors. High values indicate that the factor structure is stable across dimensionalities.
}
\begin{tabular}{cccc}
\toprule
$k_{\text{small}}$ & $k_{\text{large}}$ & Mean Congruence & Min Congruence \\
\midrule
5 & 6 & 0.975 & 0.918 \\
6 & 7 & 0.974 & 0.896 \\
7 & 8 & 0.999 & 0.999 \\
8 & 9 & 0.968 & 0.752 \\
\bottomrule
\end{tabular}
\label{tab:factor_congruence}
\end{table}

Across all tested values of $k$, mean congruence remains above $0.96$, indicating that the dominant latent structure is stable across a reasonable range of factor counts.

\paragraph{Model subsampling.}
We assess robustness to the set of evaluated models by repeatedly fitting the factor model on random subsamples of 80\% of models. For each subsample, we compute congruence with the full-data solution. The resulting mean congruence is $0.986 \pm 0.028$, indicating strong stability under model resampling.

\paragraph{Consistency stability.}

We further evaluate the robustness of benchmark-conditioned consistency scores under model subsampling. For each subsample, we recompute $Z(b)$ and examine the resulting benchmark ordering.
Benchmark consistency rankings remain unchanged under subsampling, indicating robustness of the observed structure.

\paragraph{Conclusion.}
Together, these analyses show that the global structure reported in Section~\ref{sec:global_structure} is robust to normalization choices, factor dimensionality, and model subsampling.

\subsection{Tasks with High Uniqueness}\label{app:uniqueness}

We examine the uniqueness terms $\Psi$ from the PAF decomposition to identify tasks not well explained by shared latent factors. Table~\ref{tab:high_uniqueness} lists tasks with high uniqueness values ($\geq 0.4$).

\begin{table}[h]
\centering
\small
\caption{
Tasks with high uniqueness values. These tasks are less well explained by the shared latent structure.
}
\begin{tabular}{lc}
\toprule
Task & Uniqueness \\
\midrule
MME\_OCR & 0.47 \\
RealWorldQA & 0.40 \\
MMVet\_rec,ocr,spat,math & 0.89 \\
MMVet\_rec,know,spat & 0.61 \\
CCBench\_historical\_figure & 0.42 \\
\bottomrule
\end{tabular}
\label{tab:high_uniqueness}
\end{table}

High uniqueness indicates task-specific variability beyond the dominant benchmark-conditioned structure.

\subsection{Benchmark Consistency Profiles}\label{app:consistency_results}

We further analyze benchmark-conditioned consistency scores $Z(b)$ introduced in Section~\ref{sec:global_structure}.

\begin{figure}[h]
\centering
\includegraphics[width=0.6\linewidth]{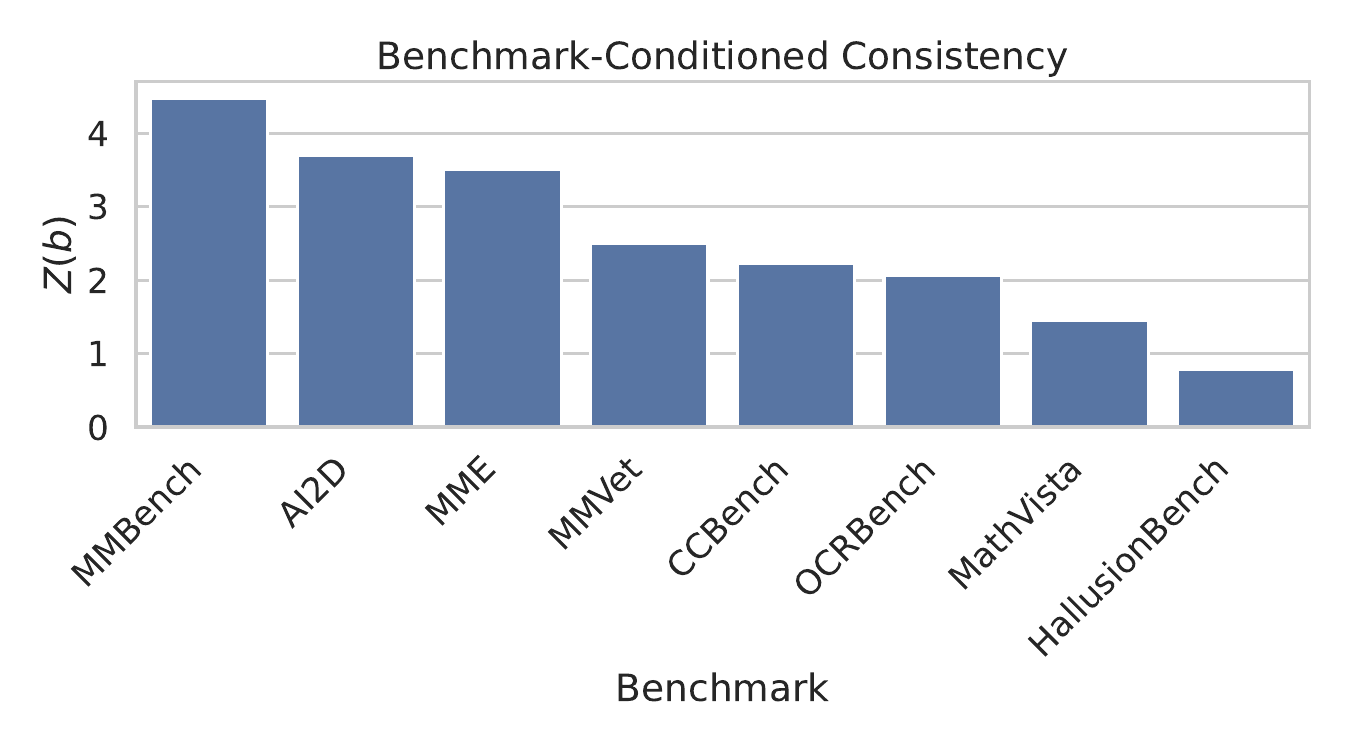}
\caption{
Benchmark-conditioned consistency scores $Z(b)$. Higher values indicate stronger coherence of model behavior within a benchmark.
}
\label{fig:benchmark_consistency}
\end{figure}

Figure~\ref{fig:benchmark_consistency} shows the baseline consistency scores for each benchmark. We observe substantial variation in internal coherence: some benchmarks (e.g., AI2D, MMBench) exhibit strong consistency across tasks, while others (e.g., MME, MMVet) show weaker structure.

\begin{figure}[h]
\centering
\includegraphics[width=0.8\linewidth]{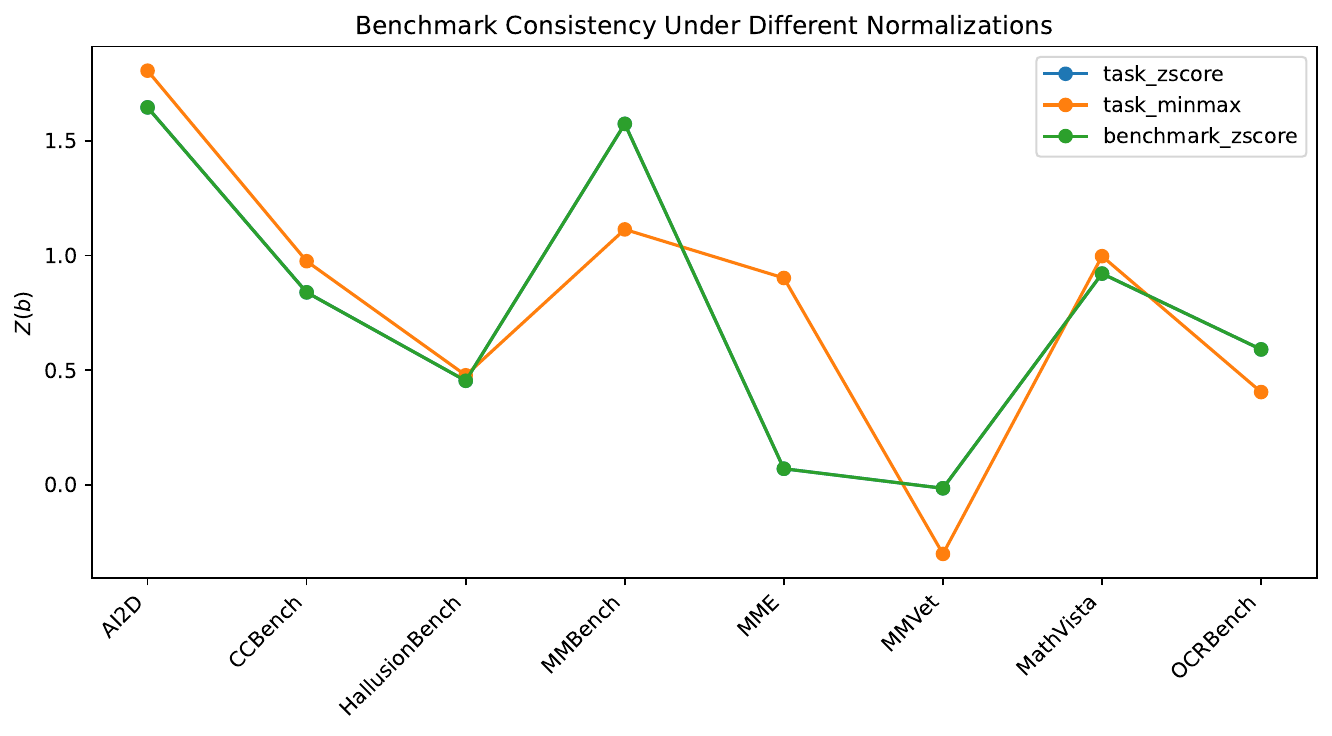}
\caption{
Benchmark consistency scores $Z(b)$ under different normalization schemes. The relative ordering of benchmarks is stable across normalization choices.
}
\label{fig:normalization_consistency}
\end{figure}

To assess robustness, Figure~\ref{fig:normalization_consistency} shows consistency scores under different normalization schemes. The curves largely overlap, and the relative ordering of benchmarks remains unchanged.

These results indicate that benchmark-conditioned consistency is not an artifact of normalization, but reflects intrinsic properties of the evaluation benchmarks.

\subsection{Discussion}

Across all normalization strategies, we observe:

\begin{itemize}
    \item Near-perfect stability of factor structure (mean congruence $> 0.96$)
    \item Identical ordering of benchmarks by consistency
    \item Strong preservation of cross-benchmark ranking relationships
\end{itemize}

These results indicate that the benchmark-conditioned structure identified in Section~\ref{sec:global_structure} is not an artifact of score scaling, but reflects intrinsic properties of the evaluation benchmarks.

\section{Additional Benchmark-Level Structure}\label{app:benchmark_structure}
\subsection{Geometric Visualization of Task Space}\label{app:tsne}

\begin{figure}[h]
\centering
\includegraphics[width=0.8\linewidth]{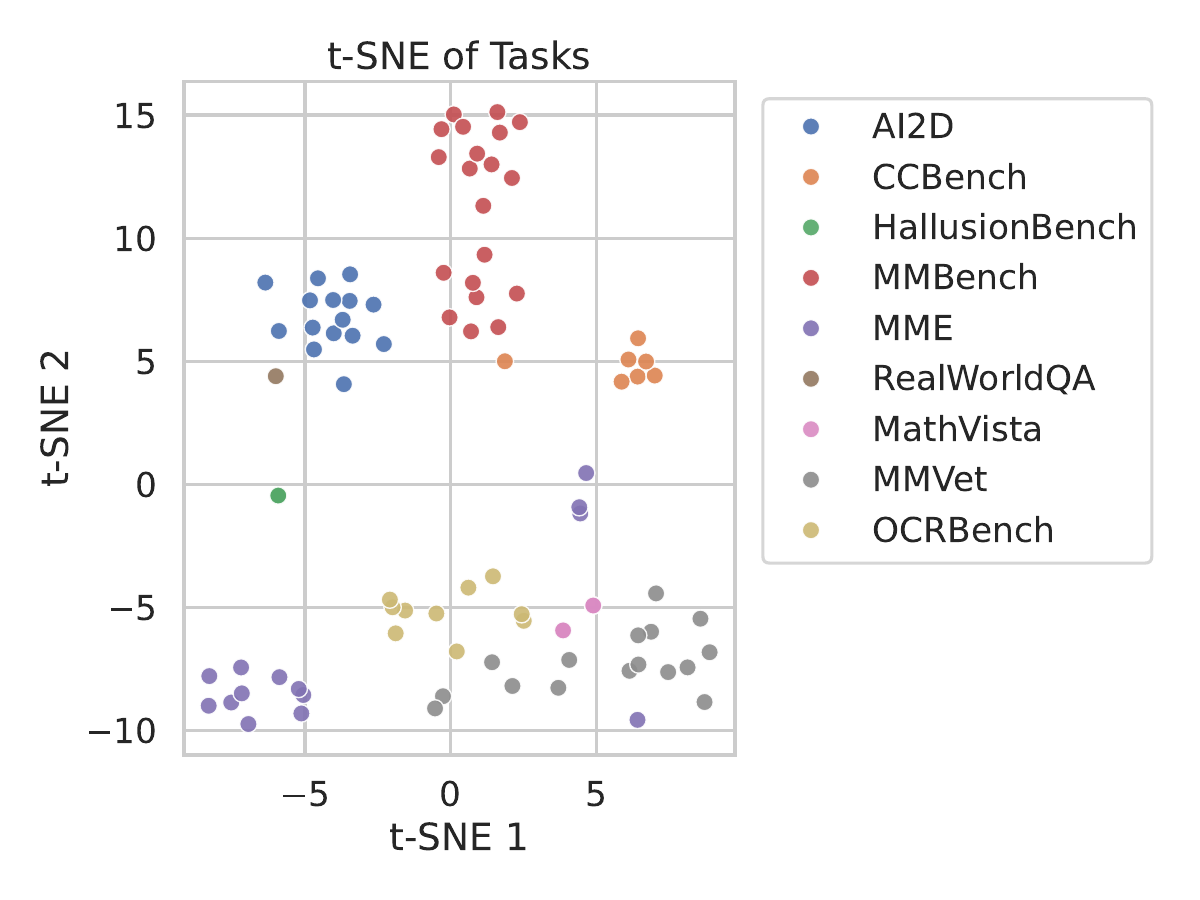}
\caption{
t-SNE embedding of tasks based on model performance. Tasks tend to cluster according to benchmark identity, although clusters are not perfectly separated.
}
\label{fig:tsne_tasks_app}
\end{figure}

To provide an intuitive view of the task space, we apply t-SNE~\cite{tsne} to task representations derived from model performance vectors. Figure~\ref{fig:tsne_tasks_app} shows the resulting embedding.

The visualization is consistent with the factor analysis in Section~\ref{sec:global_structure}: tasks from the same benchmark tend to group together, although boundaries are not sharp. This figure is qualitative and is intended as a complement to the quantitative analyses in the main text.

\subsection{Benchmark-Level Ranking Agreement}\label{app:benchmark_ranking}

\begin{figure}[h]
\centering
\includegraphics[width=0.8\linewidth]{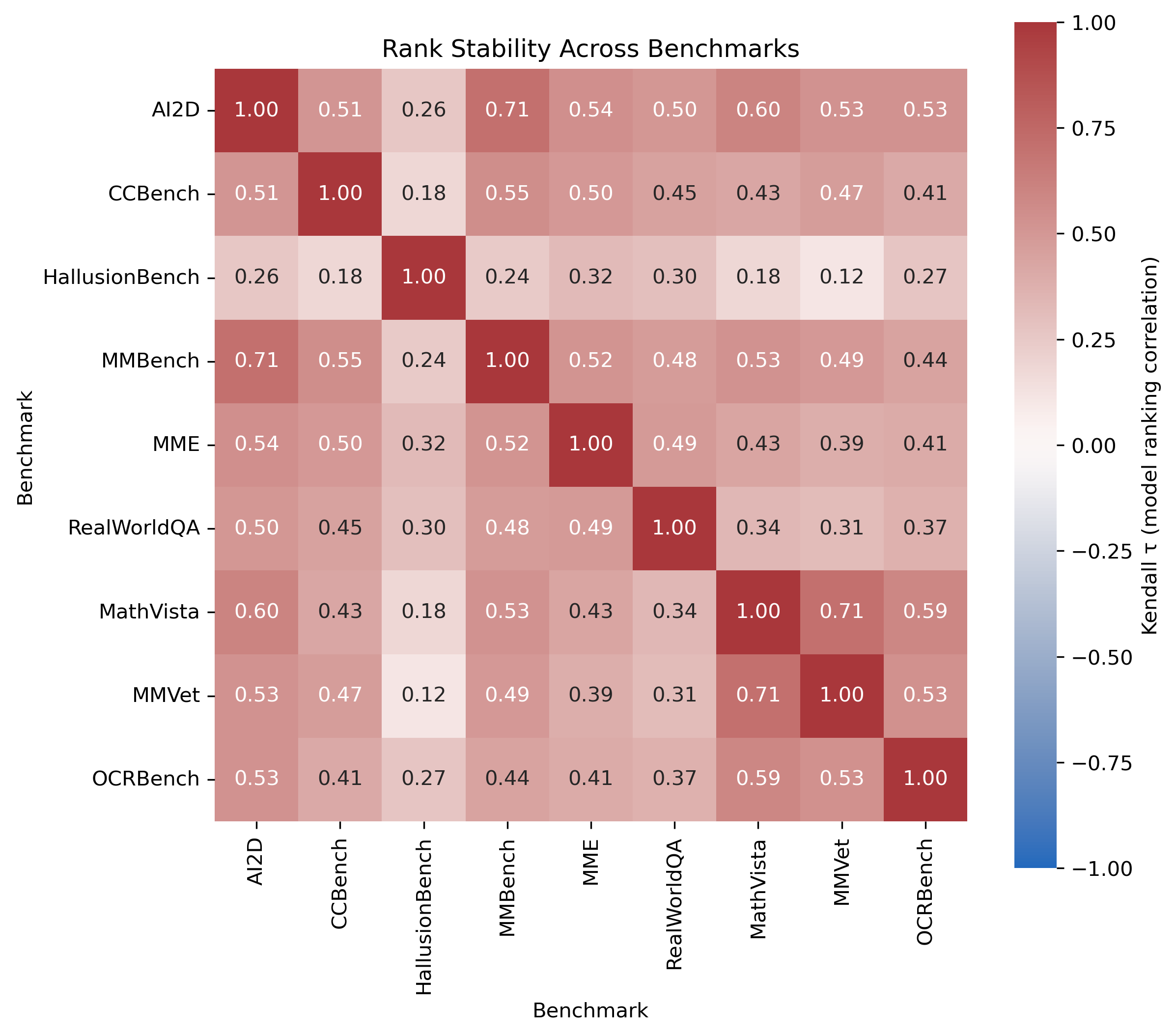}
\caption{
Kendall's $\tau$ correlation between benchmark-induced model rankings. Several benchmark pairs exhibit only moderate or low agreement, indicating benchmark-dependent rankings.
}
\label{fig:benchmark_kendall_app}
\end{figure}

We compute benchmark-induced model rankings by averaging model performance within each benchmark and measuring pairwise agreement using Kendall's $\tau$~\cite{kendall_tau}. Figure~\ref{fig:benchmark_kendall_app} shows the resulting benchmark-level ranking correlation matrix.

Several benchmark pairs exhibit only moderate or low agreement, providing additional evidence that benchmarks are not interchangeable evaluation instruments even when they are used to compare the same set of models.

\section{Additional Cross-Benchmark Task-Pair Analyses}\label{app:task_pairs}

This section provides additional analyses supporting the cross-benchmark task-pair results in Section~\ref{sec:global_structure}.
\subsection{\rev{Capability Labels and All Same-Capability Pairs}}\label{app:capability_pairs}

\rev{We assign one capability label to each of the $87$ tasks in the model-by-task matrix. Some benchmarks present their categories as the abilities they measure (e.g., the ability dimensions of MMBench), while in others the categories describe content or topic, so category names alone cannot be compared across benchmarks. We therefore use a shared set of $14$ capability labels (e.g., OCR and text recognition, scene recognition, celebrity recognition, object localization, numerical and math reasoning, document and chart understanding). One author and an LLM (Claude Opus 4.6) assigned labels independently, from the task name, its benchmark, and the task description in the benchmark paper (Cohen's $\kappa=0.92$). Disagreements were resolved by the author. Labels are assigned per task, not per item and not per pair of tasks. Two tasks form a same-capability pair if they received the same label, so no pair is selected by hand. A label describes what a task is \emph{intended} to measure, and we do not assume that tasks with the same label measure the same underlying ability; whether they rank models consistently is what Section~\ref{sec:global_structure} tests.}

\begin{figure}[h]
\centering
\includegraphics[width=0.6\linewidth]{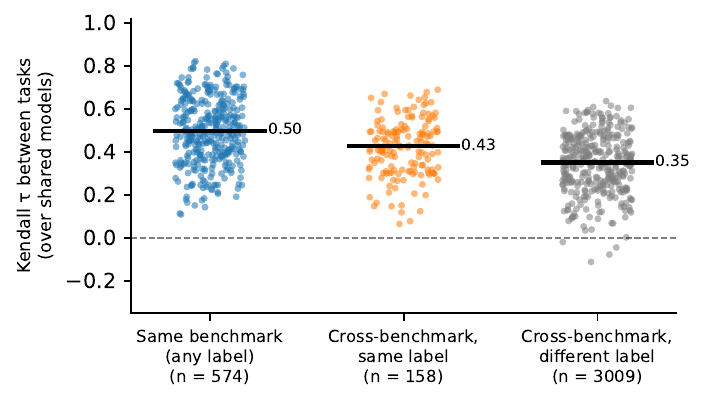}
\caption{\rev{Kendall's $\tau$ between task pairs from the same benchmark, from different benchmarks with the same capability label, and from different benchmarks with different labels.}}
\label{fig:capability_pairs}
\end{figure}

\rev{We then compute Pearson, Spearman, and Kendall correlations for every pair of tasks evaluated on at least $30$ common models ($3{,}741$ pairs). Table~\ref{tab:task_pair_full} lists all $158$ cross-benchmark pairs that share a capability label. Table~\ref{tab:pair_groups} compares them with the other groups of task pairs (Figure~\ref{fig:capability_pairs}). Holding the capability label fixed, moving from the same benchmark to a different benchmark lowers the median agreement from $0.64$ to $0.43$, which is no higher than the agreement between unrelated tasks that only share a benchmark ($0.44$).

\begin{table}[h]
\centering
\small
\caption{\rev{Median Kendall's $\tau$ between pairs of tasks, by whether they share a benchmark and a capability label.}}
\label{tab:pair_groups}
\begin{tabular}{lcc}
\toprule
Task pairs & Pairs & Median $\tau$ \\
\midrule
Same benchmark, same capability & 169 & 0.64 \\
Same benchmark, different capability & 405 & 0.44 \\
Different benchmarks, same capability & 158 & 0.43 \\
Different benchmarks, different capability & 3{,}009 & 0.35 \\
\bottomrule
\end{tabular}
\end{table}
 Table~\ref{tab:cross_benchmark} in the main text shows one pair per capability, chosen as the most direct one-to-one match between task definitions.}

\begin{scriptsize}
\setlength{\tabcolsep}{1pt}
\begin{longtable}{p{4.1cm} p{5.4cm} p{3.5cm} p{0.5cm} p{0.9cm} p{0.9cm} p{0.9cm}}
\caption{\rev{All cross-benchmark task pairs that share a capability label and are evaluated on at least $30$ common models ($158$ pairs), sorted by capability and Kendall's $\tau$. $n$: number of models evaluated on both tasks.}}\label{tab:task_pair_full}\\
\toprule
Task 1 & Task 2 & Capability & $n$ & Pearson & Spearman & Kendall \\
\midrule\endfirsthead
\toprule
Task 1 & Task 2 & Capability & $n$ & Pearson & Spearman & Kendall \\
\midrule\endhead
\bottomrule\endfoot
CCBench traditional show & MME posters & Artwork / style / culture & 226 & 0.44 & 0.42 & 0.30 \\
MMBench image style & MME artwork & Artwork / style / culture & 227 & 0.45 & 0.42 & 0.30 \\
CCBench cultural relic & MME posters & Artwork / style / culture & 226 & 0.39 & 0.43 & 0.31 \\
CCBench food clothes & MME posters & Artwork / style / culture & 226 & 0.42 & 0.44 & 0.32 \\
CCBench sketch reasoning & MME posters & Artwork / style / culture & 226 & 0.51 & 0.46 & 0.33 \\
MMBench image style & MME posters & Artwork / style / culture & 227 & 0.55 & 0.49 & 0.35 \\
CCBench sketch reasoning & MME artwork & Artwork / style / culture & 226 & 0.47 & 0.50 & 0.37 \\
CCBench calligraphy painting & MME posters & Artwork / style / culture & 226 & 0.48 & 0.50 & 0.37 \\
CCBench cultural relic & MME artwork & Artwork / style / culture & 226 & 0.45 & 0.53 & 0.39 \\
CCBench calligraphy painting & MME artwork & Artwork / style / culture & 226 & 0.46 & 0.53 & 0.39 \\
CCBench food clothes & MME artwork & Artwork / style / culture & 226 & 0.46 & 0.55 & 0.40 \\
CCBench traditional show & MME artwork & Artwork / style / culture & 226 & 0.48 & 0.54 & 0.40 \\
CCBench sketch reasoning & MMBench image style & Artwork / style / culture & 224 & 0.75 & 0.63 & 0.46 \\
CCBench food clothes & MMBench image style & Artwork / style / culture & 224 & 0.65 & 0.66 & 0.48 \\
CCBench cultural relic & MMBench image style & Artwork / style / culture & 224 & 0.63 & 0.65 & 0.49 \\
CCBench calligraphy painting & MMBench image style & Artwork / style / culture & 224 & 0.69 & 0.66 & 0.49 \\
CCBench traditional show & MMBench image style & Artwork / style / culture & 224 & 0.69 & 0.67 & 0.50 \\
\midrule
CCBench historical figure & MME celebrity & Celebrity / identity & 226 & 0.21 & 0.22 & 0.15 \\
CCBench historical figure & MMBench identity reasoning & Celebrity / identity & 224 & 0.41 & 0.43 & 0.29 \\
MMBench identity reasoning & MME celebrity & Celebrity / identity & 227 & 0.39 & 0.44 & 0.31 \\
MMBench celebrity recog. & MME celebrity & Celebrity / identity & 227 & 0.50 & 0.49 & 0.34 \\
CCBench historical figure & MMBench celebrity recog. & Celebrity / identity & 224 & 0.56 & 0.60 & 0.43 \\
\midrule
MMBench image quality & MME color & Color / attribute & 227 & 0.55 & 0.55 & 0.40 \\
MMBench attribute recog. & MME color & Color / attribute & 227 & 0.68 & 0.59 & 0.43 \\
MMBench attribute comparison & MME color & Color / attribute & 227 & 0.59 & 0.61 & 0.45 \\
\midrule
MMBench physical property reasoning & MME commonsense reasoning & Commonsense / physical reasoning & 227 & 0.51 & 0.53 & 0.38 \\
MMBench function reasoning & MME commonsense reasoning & Commonsense / physical reasoning & 227 & 0.54 & 0.54 & 0.40 \\
MMBench nature relation & MME commonsense reasoning & Commonsense / physical reasoning & 227 & 0.55 & 0.52 & 0.40 \\
MMBench future prediction & MME commonsense reasoning & Commonsense / physical reasoning & 227 & 0.57 & 0.60 & 0.44 \\
\midrule
AI2D TEST atomStructure & OCRBench Key Information Extraction & Document / chart / diagram & 253 & 0.49 & 0.52 & 0.38 \\
AI2D TEST atomStructure & OCRBench Doc-oriented VQA & Document / chart / diagram & 253 & 0.52 & 0.56 & 0.40 \\
AI2D TEST faultsEarthquakes & OCRBench Doc-oriented VQA & Document / chart / diagram & 253 & 0.52 & 0.58 & 0.42 \\
AI2D TEST faultsEarthquakes & OCRBench Key Information Extraction & Document / chart / diagram & 253 & 0.51 & 0.59 & 0.42 \\
AI2D TEST atomStructure & MMBench structuralized imagetext under. & Doc. / chart / diagram & 249 & 0.66 & 0.64 & 0.47 \\
AI2D TEST volcano & OCRBench Key Information Extraction & Document / chart / diagram & 253 & 0.63 & 0.65 & 0.47 \\
AI2D TEST rockStrata & OCRBench Key Information Extraction & Document / chart / diagram & 253 & 0.60 & 0.67 & 0.48 \\
AI2D TEST volcano & OCRBench Doc-oriented VQA & Document / chart / diagram & 253 & 0.65 & 0.67 & 0.48 \\
AI2D TEST partsOfTheEarth & OCRBench Key Information Extraction & Document / chart / diagram & 253 & 0.62 & 0.67 & 0.49 \\
AI2D TEST partsOfTheEarth & OCRBench Doc-oriented VQA & Document / chart / diagram & 253 & 0.62 & 0.67 & 0.49 \\
AI2D TEST solarSystem & OCRBench Key Information Extraction & Document / chart / diagram & 253 & 0.63 & 0.68 & 0.49 \\
AI2D TEST eclipses & OCRBench Key Information Extraction & Document / chart / diagram & 253 & 0.63 & 0.67 & 0.49 \\
AI2D TEST faultsEarthquakes & MMBench structuralized imagetext under. & Doc. / chart / diagram & 249 & 0.70 & 0.67 & 0.49 \\
AI2D TEST waterCNPCycle & OCRBench Key Information Extraction & Document / chart / diagram & 253 & 0.61 & 0.68 & 0.50 \\
AI2D TEST eclipses & OCRBench Doc-oriented VQA & Document / chart / diagram & 253 & 0.63 & 0.68 & 0.50 \\
AI2D TEST rockStrata & OCRBench Doc-oriented VQA & Document / chart / diagram & 253 & 0.63 & 0.69 & 0.50 \\
AI2D TEST rockCycle & OCRBench Key Information Extraction & Document / chart / diagram & 253 & 0.62 & 0.69 & 0.50 \\
AI2D TEST solarSystem & OCRBench Doc-oriented VQA & Document / chart / diagram & 253 & 0.65 & 0.69 & 0.51 \\
AI2D TEST waterCNPCycle & OCRBench Doc-oriented VQA & Document / chart / diagram & 253 & 0.62 & 0.71 & 0.51 \\
AI2D TEST rockCycle & OCRBench Doc-oriented VQA & Document / chart / diagram & 253 & 0.63 & 0.70 & 0.52 \\
AI2D TEST partsOfA & OCRBench Key Information Extraction & Document / chart / diagram & 253 & 0.58 & 0.71 & 0.52 \\
AI2D TEST foodChainsWebs & OCRBench Key Information Extraction & Document / chart / diagram & 253 & 0.64 & 0.71 & 0.53 \\
AI2D TEST partsOfA & OCRBench Doc-oriented VQA & Document / chart / diagram & 253 & 0.59 & 0.72 & 0.54 \\
AI2D TEST foodChainsWebs & OCRBench Doc-oriented VQA & Document / chart / diagram & 253 & 0.65 & 0.72 & 0.54 \\
AI2D TEST typesOf & OCRBench Key Information Extraction & Document / chart / diagram & 253 & 0.66 & 0.74 & 0.55 \\
AI2D TEST photosynthesisRespiration & OCRBench Key Information Extraction & Document / chart / diagram & 253 & 0.67 & 0.74 & 0.55 \\
AI2D TEST moonPhaseEquinox & OCRBench Key Information Extraction & Document / chart / diagram & 253 & 0.65 & 0.74 & 0.56 \\
MMBench structuralized imagetext under. & OCRBench Key Information Extraction & Document / chart / diagram & 249 & 0.76 & 0.76 & 0.56 \\
AI2D TEST photosynthesisRespiration & OCRBench Doc-oriented VQA & Document / chart / diagram & 253 & 0.68 & 0.75 & 0.56 \\
AI2D TEST partsOfTheEarth & MMBench structuralized imagetext under. & Doc. / chart / diagram & 249 & 0.77 & 0.76 & 0.57 \\
AI2D TEST moonPhaseEquinox & OCRBench Doc-oriented VQA & Document / chart / diagram & 253 & 0.67 & 0.75 & 0.57 \\
MMBench structuralized imagetext under. & OCRBench Doc-oriented VQA & Document / chart / diagram & 249 & 0.78 & 0.78 & 0.58 \\
AI2D TEST lifeCycles & OCRBench Key Information Extraction & Document / chart / diagram & 253 & 0.70 & 0.77 & 0.58 \\
AI2D TEST volcano & MMBench structuralized imagetext under. & Doc. / chart / diagram & 249 & 0.81 & 0.77 & 0.58 \\
AI2D TEST typesOf & OCRBench Doc-oriented VQA & Document / chart / diagram & 253 & 0.69 & 0.78 & 0.59 \\
AI2D TEST rockCycle & MMBench structuralized imagetext under. & Doc. / chart / diagram & 249 & 0.79 & 0.78 & 0.59 \\
AI2D TEST lifeCycles & OCRBench Doc-oriented VQA & Document / chart / diagram & 253 & 0.72 & 0.78 & 0.59 \\
AI2D TEST solarSystem & MMBench structuralized imagetext under. & Doc. / chart / diagram & 249 & 0.81 & 0.78 & 0.60 \\
AI2D TEST eclipses & MMBench structuralized imagetext under. & Doc. / chart / diagram & 249 & 0.79 & 0.79 & 0.61 \\
AI2D TEST waterCNPCycle & MMBench structuralized imagetext under. & Doc. / chart / diagram & 249 & 0.80 & 0.80 & 0.61 \\
AI2D TEST rockStrata & MMBench structuralized imagetext under. & Doc. / chart / diagram & 249 & 0.81 & 0.80 & 0.62 \\
AI2D TEST photosynthesisRespiration & MMBench structuralized imagetext under. & Doc. / chart / diagram & 249 & 0.83 & 0.82 & 0.63 \\
AI2D TEST moonPhaseEquinox & MMBench structuralized imagetext under. & Doc. / chart / diagram & 249 & 0.82 & 0.81 & 0.64 \\
AI2D TEST partsOfA & MMBench structuralized imagetext under. & Doc. / chart / diagram & 249 & 0.78 & 0.82 & 0.65 \\
AI2D TEST foodChainsWebs & MMBench structuralized imagetext under. & Doc. / chart / diagram & 249 & 0.82 & 0.85 & 0.66 \\
AI2D TEST lifeCycles & MMBench structuralized imagetext under. & Doc. / chart / diagram & 249 & 0.86 & 0.86 & 0.68 \\
AI2D TEST typesOf & MMBench structuralized imagetext under. & Doc. / chart / diagram & 249 & 0.86 & 0.86 & 0.69 \\
\midrule
CCBench scenery building & MME landmark & Landmark / scenery & 226 & 0.32 & 0.42 & 0.30 \\
\midrule
MME numerical calculation & MMVet ocr,spat,math & Numerical / math reasoning & 231 & 0.64 & 0.62 & 0.46 \\
MME numerical calculation & MMVet ocr,math & Numerical / math reasoning & 231 & 0.66 & 0.65 & 0.47 \\
MME numerical calculation & MathVista MINI math-targeted-vqa & Numerical / math reasoning & 231 & 0.68 & 0.67 & 0.49 \\
MME numerical calculation & MathVista MINI general-vqa & Numerical / math reasoning & 231 & 0.68 & 0.68 & 0.49 \\
MathVista MINI general-vqa & MMVet ocr,math & Numerical / math reasoning & 253 & 0.80 & 0.82 & 0.63 \\
MathVista MINI general-vqa & MMVet ocr,spat,math & Numerical / math reasoning & 253 & 0.81 & 0.82 & 0.63 \\
MathVista MINI math-targeted-vqa & MMVet ocr,spat,math & Numerical / math reasoning & 253 & 0.83 & 0.84 & 0.65 \\
MathVista MINI math-targeted-vqa & MMVet ocr,math & Numerical / math reasoning & 253 & 0.84 & 0.85 & 0.67 \\
\midrule
HallusionBench VS & MME existence & Object existence / hallucination & 231 & 0.22 & 0.27 & 0.20 \\
HallusionBench VD & MME existence & Object existence / hallucination & 231 & 0.22 & 0.29 & 0.21 \\
\midrule
MMBench physical relation & MMVet rec,spat & Object localization / spatial & 249 & 0.45 & 0.39 & 0.27 \\
MME position & MMVet rec,spat & Object localization / spatial & 231 & 0.61 & 0.41 & 0.29 \\
MMBench object localization & MMVet rec,spat & Object localization / spatial & 249 & 0.52 & 0.47 & 0.33 \\
MMBench spatial relationship & MMVet rec,spat & Object localization / spatial & 249 & 0.46 & 0.47 & 0.33 \\
MMBench physical relation & MME position & Object localization / spatial & 227 & 0.60 & 0.59 & 0.43 \\
MMBench spatial relationship & MME position & Object localization / spatial & 227 & 0.54 & 0.58 & 0.43 \\
MMBench object localization & MME position & Object localization / spatial & 227 & 0.67 & 0.66 & 0.50 \\
\midrule
MME OCR & OCRBench Regular Text recog. & OCR / text recog. & 231 & 0.34 & 0.18 & 0.12 \\
MME OCR & OCRBench Handwriting recog. & OCR / text recog. & 231 & 0.30 & 0.22 & 0.15 \\
MME OCR & OCRBench Artistic Text recog. & OCR / text recog. & 231 & 0.39 & 0.22 & 0.15 \\
MME OCR & OCRBench Irregular Text recog. & OCR / text recog. & 231 & 0.42 & 0.30 & 0.21 \\
MME OCR & OCRBench Digit String recog. & OCR / text recog. & 231 & 0.37 & 0.33 & 0.23 \\
MMBench ocr & OCRBench Handwriting recog. & OCR / text recog. & 249 & 0.36 & 0.35 & 0.24 \\
MMVet rec,ocr & OCRBench Handwriting recog. & OCR / text recog. & 253 & 0.46 & 0.35 & 0.25 \\
MMVet ocr,spat & OCRBench Regular Text recog. & OCR / text recog. & 253 & 0.50 & 0.39 & 0.27 \\
MMBench ocr & OCRBench Artistic Text recog. & OCR / text recog. & 249 & 0.42 & 0.39 & 0.27 \\
MME OCR & OCRBench Scene Text-centric VQA & OCR / text recog. & 231 & 0.50 & 0.39 & 0.27 \\
MMVet rec,ocr & OCRBench Artistic Text recog. & OCR / text recog. & 253 & 0.53 & 0.39 & 0.28 \\
MME OCR & OCRBench Non-Semantic Text recog. & OCR / text recog. & 231 & 0.44 & 0.40 & 0.28 \\
MME text translation & MMVet rec,ocr & OCR / text recog. & 231 & 0.47 & 0.42 & 0.30 \\
MMVet rec,ocr & OCRBench Regular Text recog. & OCR / text recog. & 253 & 0.47 & 0.41 & 0.30 \\
MMBench ocr & MMVet rec,ocr & OCR / text recog. & 249 & 0.41 & 0.41 & 0.30 \\
MME text translation & OCRBench Artistic Text recog. & OCR / text recog. & 231 & 0.47 & 0.43 & 0.30 \\
MMBench ocr & MME OCR & OCR / text recog. & 227 & 0.41 & 0.42 & 0.30 \\
MMVet ocr,spat & OCRBench Artistic Text recog. & OCR / text recog. & 253 & 0.52 & 0.43 & 0.30 \\
MMVet rec,ocr & OCRBench Irregular Text recog. & OCR / text recog. & 253 & 0.53 & 0.42 & 0.30 \\
MMBench ocr & OCRBench Regular Text recog. & OCR / text recog. & 249 & 0.41 & 0.44 & 0.31 \\
MME OCR & OCRBench Handwritten Math. Expression recog. & OCR / text recog. & 231 & 0.38 & 0.44 & 0.31 \\
MMBench ocr & OCRBench Irregular Text recog. & OCR / text recog. & 249 & 0.43 & 0.45 & 0.32 \\
MMVet ocr & OCRBench Regular Text recog. & OCR / text recog. & 253 & 0.63 & 0.45 & 0.32 \\
MMVet ocr,spat & OCRBench Irregular Text recog. & OCR / text recog. & 253 & 0.54 & 0.46 & 0.32 \\
MMVet rec,ocr & OCRBench Non-Semantic Text recog. & OCR / text recog. & 253 & 0.56 & 0.45 & 0.32 \\
MME text translation & OCRBench Handwriting recog. & OCR / text recog. & 231 & 0.53 & 0.47 & 0.33 \\
MME OCR & MMVet rec,ocr & OCR / text recog. & 231 & 0.55 & 0.47 & 0.34 \\
MMVet rec,ocr & OCRBench Digit String recog. & OCR / text recog. & 253 & 0.53 & 0.48 & 0.35 \\
MMBench ocr & OCRBench Non-Semantic Text recog. & OCR / text recog. & 249 & 0.50 & 0.50 & 0.35 \\
MMVet ocr & OCRBench Artistic Text recog. & OCR / text recog. & 253 & 0.67 & 0.50 & 0.36 \\
MMVet ocr,spat & OCRBench Handwriting recog. & OCR / text recog. & 253 & 0.57 & 0.52 & 0.36 \\
MMVet rec,ocr & OCRBench Handwritten Math. Expression recog. & OCR / text recog. & 253 & 0.49 & 0.53 & 0.38 \\
MME text translation & OCRBench Regular Text recog. & OCR / text recog. & 231 & 0.50 & 0.55 & 0.39 \\
MMBench ocr & OCRBench Scene Text-centric VQA & OCR / text recog. & 249 & 0.59 & 0.56 & 0.40 \\
MMVet ocr & OCRBench Irregular Text recog. & OCR / text recog. & 253 & 0.68 & 0.56 & 0.41 \\
MMVet rec,ocr & OCRBench Scene Text-centric VQA & OCR / text recog. & 253 & 0.69 & 0.55 & 0.41 \\
MME OCR & MMVet ocr & OCR / text recog. & 231 & 0.56 & 0.56 & 0.41 \\
MME text translation & OCRBench Irregular Text recog. & OCR / text recog. & 231 & 0.56 & 0.59 & 0.41 \\
MMVet ocr & OCRBench Handwriting recog. & OCR / text recog. & 253 & 0.64 & 0.58 & 0.41 \\
MMVet ocr,spat & OCRBench Digit String recog. & OCR / text recog. & 253 & 0.65 & 0.59 & 0.42 \\
MMBench ocr & MMVet ocr & OCR / text recog. & 249 & 0.57 & 0.58 & 0.43 \\
MME text translation & MMVet ocr,spat & OCR / text recog. & 231 & 0.61 & 0.59 & 0.43 \\
MMBench ocr & OCRBench Digit String recog. & OCR / text recog. & 249 & 0.51 & 0.61 & 0.43 \\
MMVet ocr,spat & OCRBench Scene Text-centric VQA & OCR / text recog. & 253 & 0.74 & 0.60 & 0.44 \\
MME text translation & OCRBench Digit String recog. & OCR / text recog. & 231 & 0.64 & 0.63 & 0.44 \\
MMVet ocr,spat & OCRBench Non-Semantic Text recog. & OCR / text recog. & 253 & 0.69 & 0.62 & 0.45 \\
MMBench ocr & MMVet ocr,spat & OCR / text recog. & 249 & 0.53 & 0.59 & 0.45 \\
MME OCR & MMVet ocr,spat & OCR / text recog. & 231 & 0.62 & 0.61 & 0.45 \\
MMBench ocr & MME text translation & OCR / text recog. & 227 & 0.49 & 0.63 & 0.46 \\
MME text translation & OCRBench Handwritten Math. Expression recog. & OCR / text recog. & 231 & 0.67 & 0.66 & 0.46 \\
MME text translation & OCRBench Non-Semantic Text recog. & OCR / text recog. & 231 & 0.63 & 0.65 & 0.46 \\
MME text translation & MMVet ocr & OCR / text recog. & 231 & 0.65 & 0.66 & 0.47 \\
MME text translation & OCRBench Scene Text-centric VQA & OCR / text recog. & 231 & 0.61 & 0.67 & 0.47 \\
MMVet ocr & OCRBench Digit String recog. & OCR / text recog. & 253 & 0.68 & 0.64 & 0.48 \\
MMVet ocr & OCRBench Non-Semantic Text recog. & OCR / text recog. & 253 & 0.77 & 0.68 & 0.49 \\
MMBench ocr & OCRBench Handwritten Math. Expression recog. & OCR / text recog. & 249 & 0.48 & 0.68 & 0.49 \\
MMVet ocr & OCRBench Scene Text-centric VQA & OCR / text recog. & 253 & 0.84 & 0.68 & 0.51 \\
MMVet ocr,spat & OCRBench Handwritten Math. Expression recog. & OCR / text recog. & 253 & 0.65 & 0.71 & 0.52 \\
MMVet ocr & OCRBench Handwritten Math. Expression recog. & OCR / text recog. & 253 & 0.63 & 0.75 & 0.56 \\
\midrule
MME scene & MMVet rec & Scene / topic recog. & 231 & 0.48 & 0.10 & 0.07 \\
MMBench image scene & MMVet rec & Scene / topic recog. & 249 & 0.36 & 0.12 & 0.08 \\
MMBench image scene & MME scene & Scene / topic recog. & 227 & 0.39 & 0.19 & 0.12 \\
MMBench image topic & MMVet rec & Scene / topic recog. & 249 & 0.37 & 0.23 & 0.16 \\
MMBench image topic & MME scene & Scene / topic recog. & 227 & 0.39 & 0.29 & 0.19 \\
\end{longtable}
\end{scriptsize}

\subsection{Rank Agreement Visualization}

\begin{figure}[h]
\centering
\includegraphics[width=0.7\linewidth]{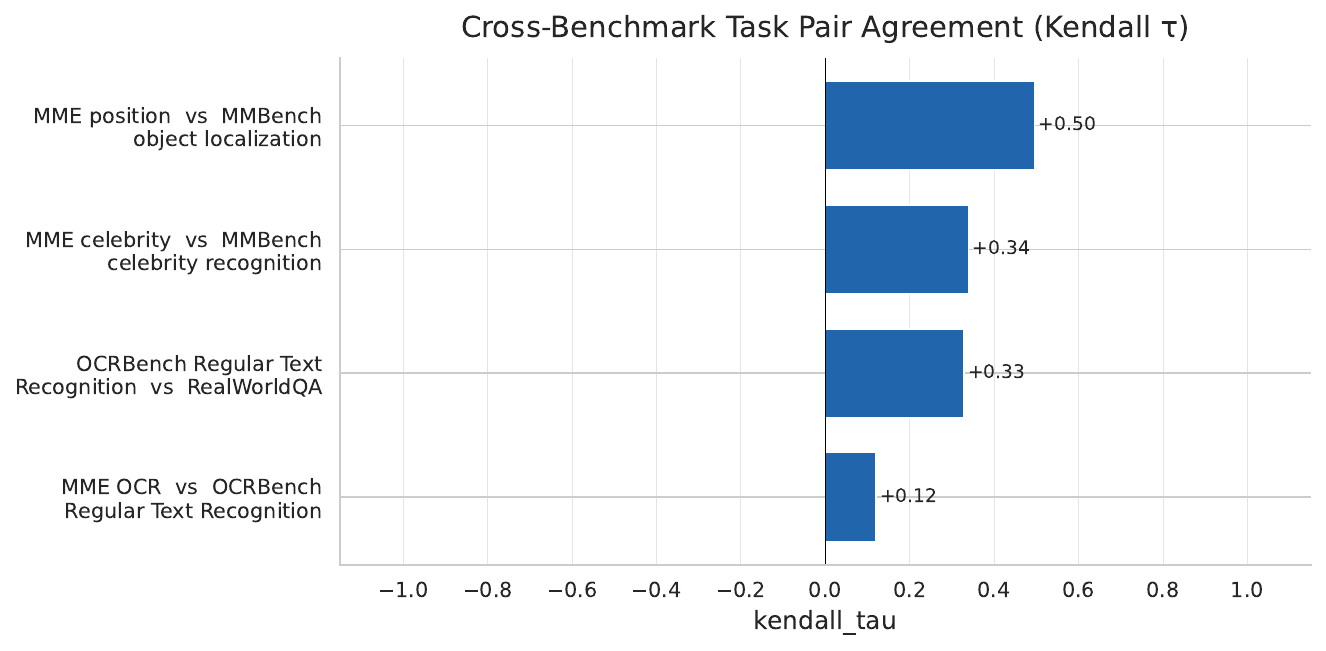}
\caption{
Kendall $\tau$ agreement across representative cross-benchmark task pairs. Agreement varies substantially, from weak alignment (e.g., OCR tasks with $\tau \approx 0.12$) to moderate alignment (e.g., localization tasks with $\tau \approx 0.50$).
}
\label{fig:task_pair_kendall}
\end{figure}

Figure~\ref{fig:task_pair_kendall} visualizes ranking agreement across representative task pairs. Agreement varies substantially, from weak alignment to moderate alignment.

\begin{figure*}[h]
\centering
\includegraphics[width=0.32\linewidth]{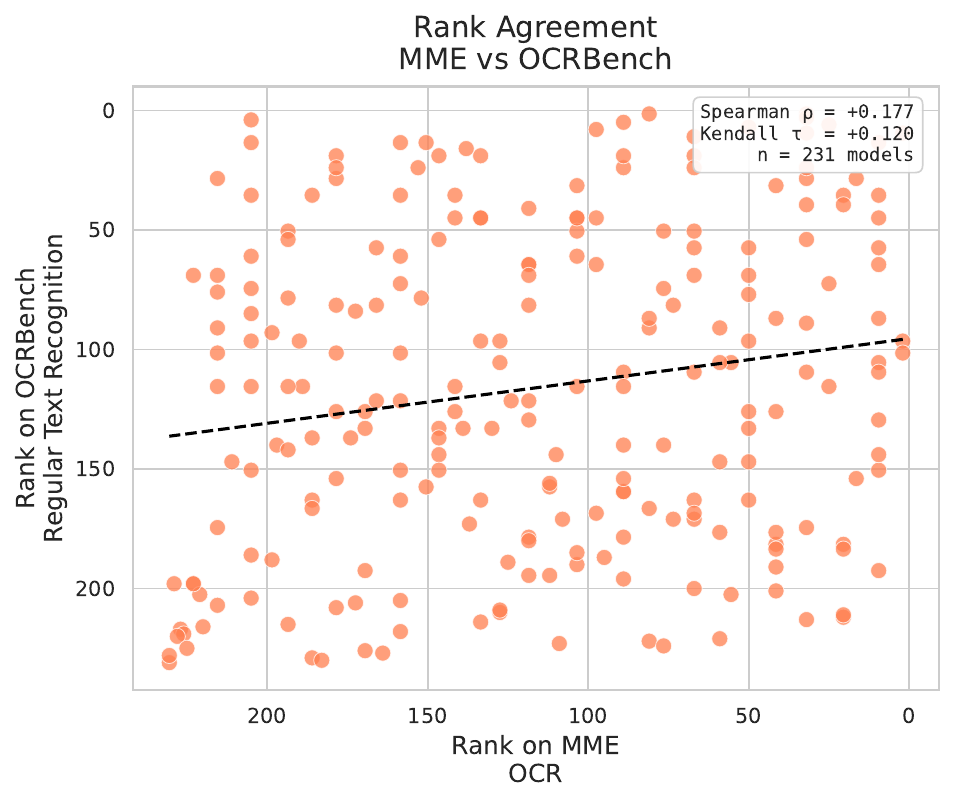}
\includegraphics[width=0.32\linewidth]{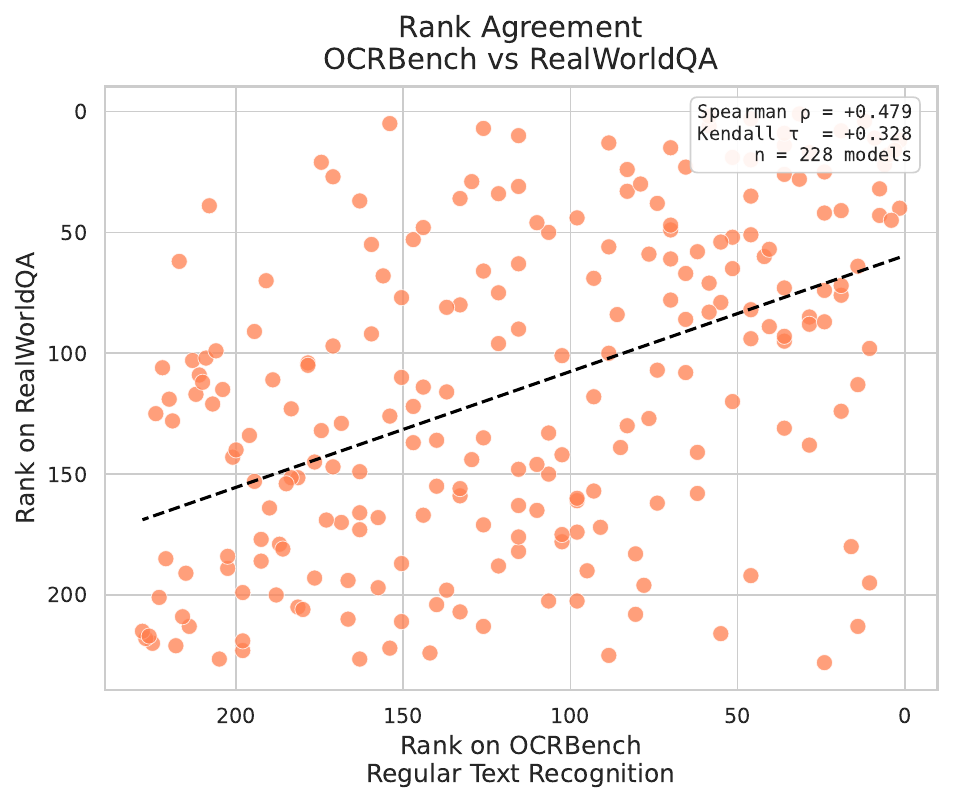}
\includegraphics[width=0.32\linewidth]{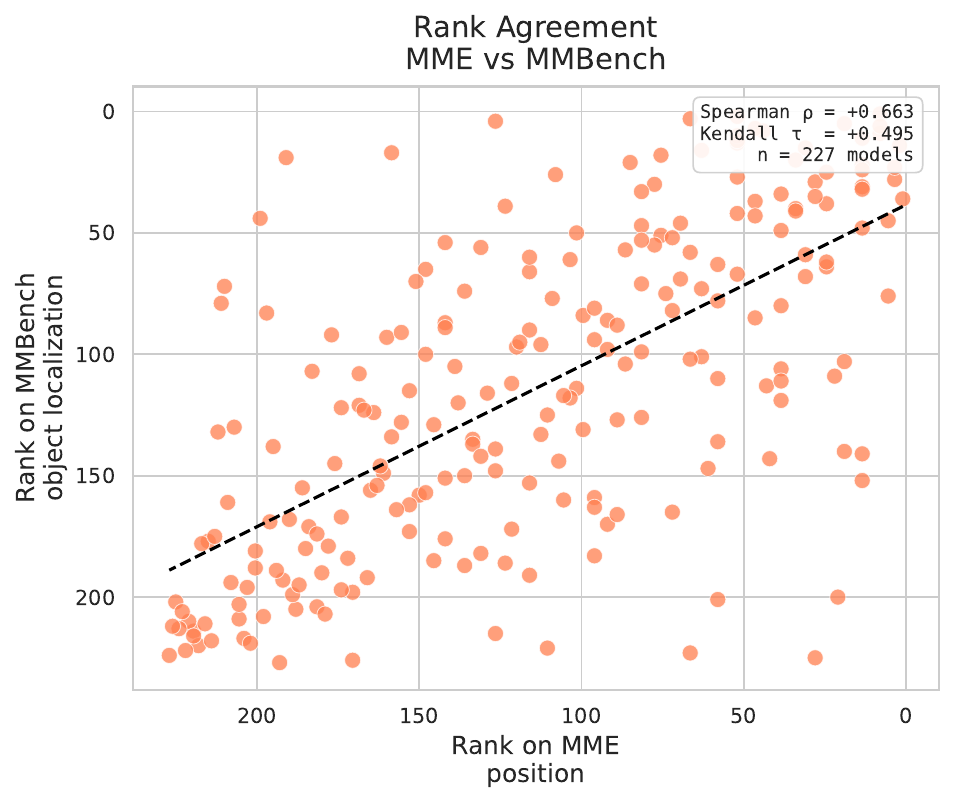}
\caption{
Rank agreement across representative task pairs. Substantial dispersion indicates inconsistent model ordering.
}
\label{fig:task_pair_scatter_app}
\end{figure*}

Figure~\ref{fig:task_pair_scatter_app} shows representative rank agreement patterns.

\paragraph{Interpretation.}
These results reinforce the conclusion that capability labels alone do not determine evaluation behavior: tasks labeled as targeting similar capabilities can induce substantially different model rankings across benchmarks.

\subsection{Score-Level Agreement}

\begin{figure*}[h]
\centering
\includegraphics[width=0.45\linewidth]{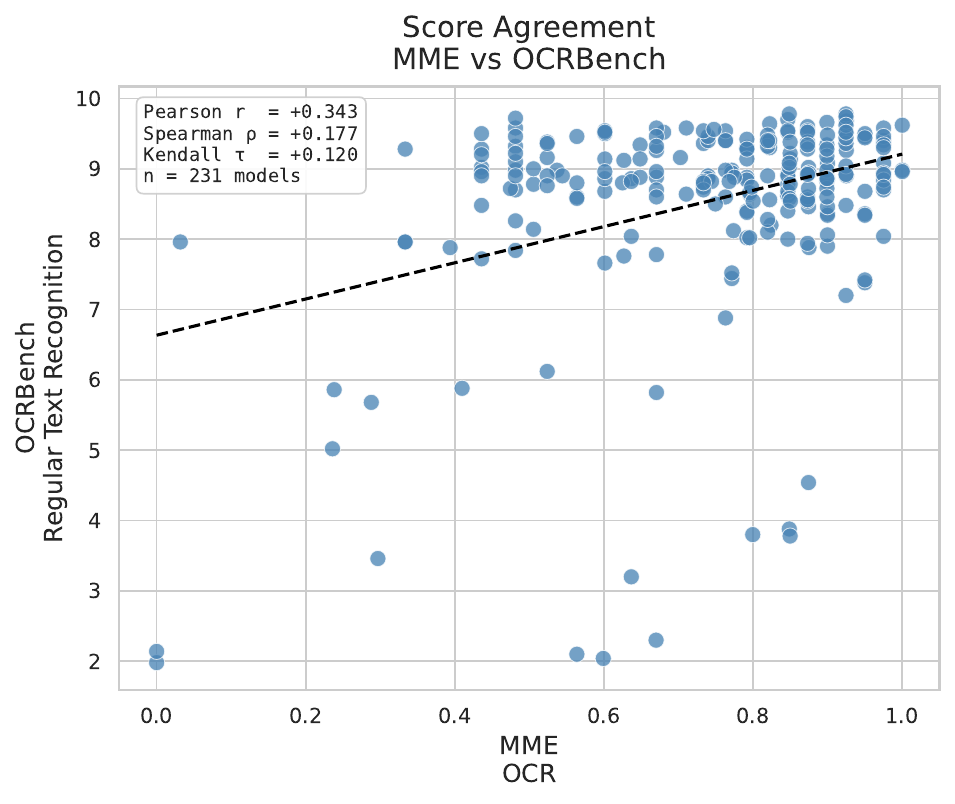}
\includegraphics[width=0.45\linewidth]{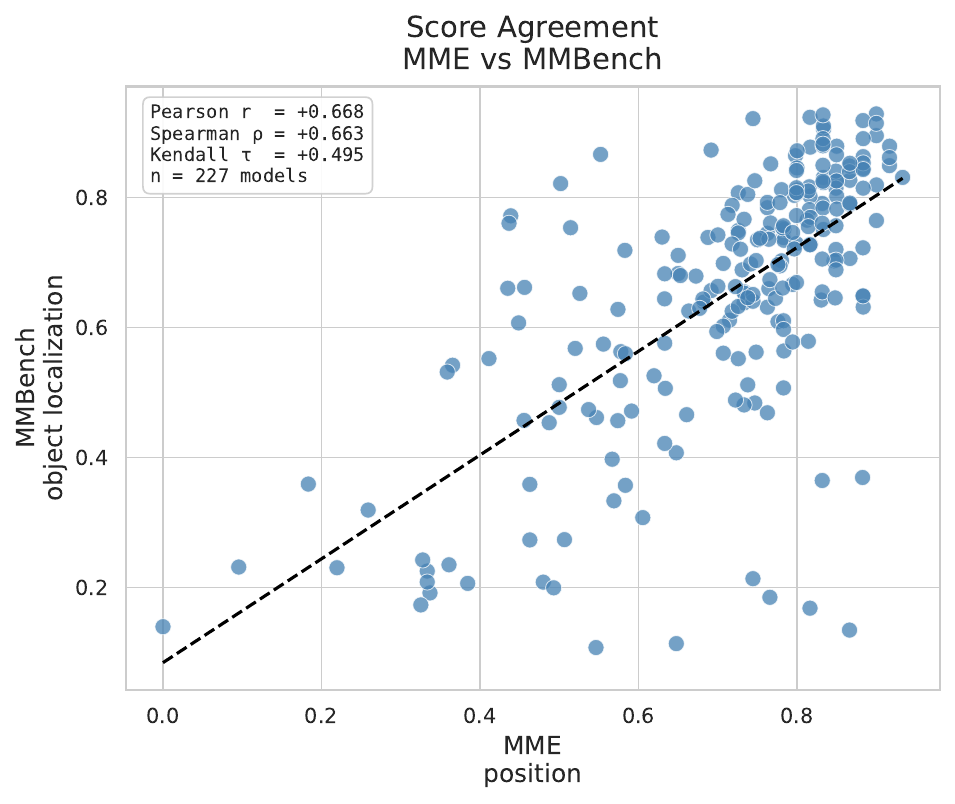}
\caption{
Score-level agreement across task pairs.
}
\label{fig:task_pair_score_scatter}
\end{figure*}

Figure~\ref{fig:task_pair_score_scatter} shows score-level correlations for representative task pairs.

\subsection{Distribution of Agreement}

\begin{figure}[h]
\centering
\includegraphics[width=0.7\linewidth]{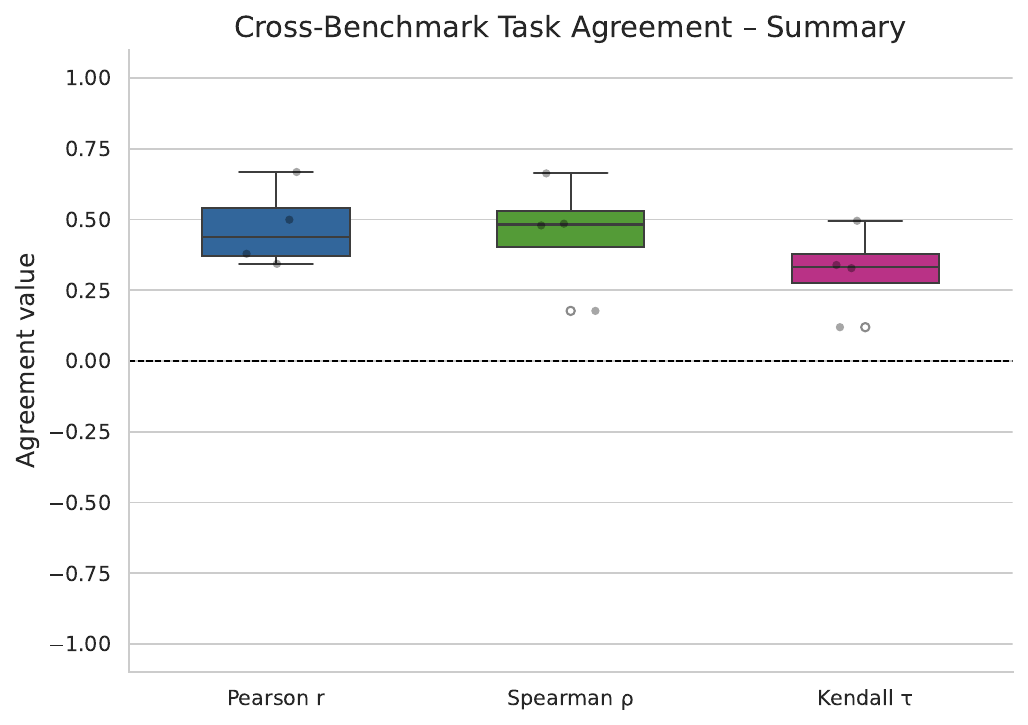}
\caption{
Distribution of agreement across task pairs. Alignment varies substantially across task types.
}
\label{fig:task_pair_distribution}
\end{figure}

Figure~\ref{fig:task_pair_distribution} summarizes the distribution of agreement metrics across evaluated task pairs.

\section{Benchmark Augmentation Details} \label{app:augmentation_details}

This section describes the construction of the formulation-augmented benchmarks used in Section~\ref{sec:format}.

\subsection{MME}

\subsubsection{Overview}
Starting from the original MME benchmark~\cite{mme}, which consists of binary yes/no questions, we construct two additional formulations for each example:

\begin{itemize}
    \item Multiple-choice (MCQ)
    \item Open-ended (free-form)
\end{itemize}

All variants share identical visual inputs and semantic targets. The goal is to isolate the effect of task formulation while keeping task content fixed.

\subsubsection{Multiple-Choice Construction}

For each binary question, we generate a multiple-choice version consisting of one correct answer and four distractors.

\paragraph{Distractor generation.}
We use 3 LLMs to generate plausible but incorrect answer options conditioned on the original question and image context. Distractors are designed to be semantically related to the correct answer while remaining incorrect.
Each of those LLMs independently generated a set of four distractors per item. For each item, we randomly selected one of the three sets, so every MCQ has one correct answer and four distractors from a single generator.

\paragraph{Answer randomization.}
The correct answer is inserted among the distractors and its position is randomized to avoid positional bias.

\paragraph{Consistency.}
We manually verify a subset of generated examples to ensure that:
\begin{itemize}
    \item distractors are not trivially invalid
    \item the correct answer remains unambiguous
\end{itemize}

\subsubsection{Open-Ended Construction}

We convert each binary question into an open-ended prompt using templated transformations.

\paragraph{Prompt reformulation.}
The original yes/no question is rewritten into a free-form query \rev{whose single answer is the binary target. For example, in MME \textit{count} (item 511), ``Is there a total of two people in the image?'' becomes ``How many people are in the image?'' (correct answer is: 2). All 30 \textit{existence} items use a singular question with a single answer.}

\paragraph{Semantic preservation.}
Prompts are constructed to preserve the original semantic target while removing answer constraints. This ensures that differences in performance arise from the response format rather than task reinterpretation.

\subsection{\rev{MMBench}}
\rev{MMBench items are natively multiple-choice (there are $4,329$ items in $20$ categories, with options labeled A-D). 

The \textbf{Open-ended version} removes the options and asks the question directly; its reference answer is the text of the correct option. 

The \textbf{Binary version} asks whether a given answer is correct, once with the correct option (answer ``Yes'') and once with a distractor from the same item (answer ``No''). }

\subsection{\rev{OCRBench}}
\rev{OCRBench items are originally open-ended ($1,000$ images in $10$ tasks). 

The \textbf{MCQ version} keeps the question and the reference string and adds four distractors generated with the same three-LLM protocol as for MME (with A-E options generated in random order). 

The \textbf{Binary version} pairs the reference string with one generated distractor as a ``Yes''/``No'' pair.}

\subsection{\rev{Equivalence Questions Check}}\label{app:audit}
\rev{We annotated every original item for equivalence across its three formulations. Two VLMs from different model families (DeepSeek-V4.1-Flash (\cite{deepseek_r1}) and Claude Haiku 4.5 (\cite{claude})) received the image, the three questions, and their reference answers, and judged four criteria: (C1) all versions target the same fact, (C2) each version has a single answer that can be determined from the image, (C3) no version requires an additional subtask and (C4) the reference answers are consistent. An item is marked as equivalent only if both evaluators accept all four criteria. Table~\ref{tab:audit} summarizes the results, and the bottom block of Table~\ref{tab:formulation_ranking} reports cross-formulation agreement on the verified items. Restricting further to items whose open-ended reference is a single short answer gives nearly the same set of items ($1{,}059$ / $3{,}464$ / $888$) and the same results.}

To validate this check, one author manually verified a random sample of 1,500 items (500 per benchmark), blind to the automatic decision; the manual and automatic decisions agree on 88.2\% of items, and in most disagreements the automatic check is stricter than the manual one, so the verified subset is conservative.

\begin{table}[h]
\centering
\small
\caption{\rev{Equivalence check. Pass rates require both checks to accept the criterion.}}
\label{tab:audit}
\begin{tabular}{lcccccc}
\toprule
Benchmark & Items & C1 & C2 & C3 & C4 & Verified \\
\midrule
MME      & 1,187 & 89.7\% & 93.3\% & 96.0\% & 91.1\% & 1,059 (89.2\%) \\
MMBench  & 4,329 & 86.5\% & 84.6\% & 91.5\% & 85.9\% & 3,475 (80.3\%) \\
OCRBench & 1,000 & 96.4\% & 96.6\% & 97.5\% & 88.9\% & 888 (88.8\%) \\
\bottomrule
\end{tabular}
\end{table}

\subsection{Evaluation Protocol}

\paragraph{Binary and MCQ.}
While constrained formats naturally align with exact matching against the ground-truth answer, we subjected these outputs to the same LLM-as-a-judge protocol used for open-ended queries. This unifies the evaluation pipeline and guarantees that the observed performance degradation in open-ended formats is driven by genuine model behavior rather than strictness artifacts of the judging mechanism

\paragraph{Open-ended evaluation.}
Open-ended responses are evaluated using an LLM-as-a-judge~\cite{llm_judge_bias}.

We use \texttt{DeepSeek-Reasoner}~\cite{deepseek_r1} to:
\begin{itemize}
    \item parse model outputs
    \item compare responses to reference answers
    \item assign binary correctness labels
\end{itemize}

The evaluation prompt instructs the judge to determine whether the model's response is semantically correct with respect to the ground truth.
To ensure judge reliability and mitigate evaluation noise, all open-ended responses were evaluated three times, with final correctness determined by majority vote.

\paragraph{Human validation of the judge.} We sampled 500 model responses across benchmarks and formulations (weighted toward open-ended responses, where judging is least trivial) and balanced across models. A human annotator, blind to the judge's decision, labeled each response as correct or incorrect against the reference answer. 
The judge agrees with human labels in 92\% of cases (Cohen's $\kappa{=}0.83$)\rev{: $97\%$ on Binary ($n=100$), $97\%$ on MCQ ($n=100$), and $89\%$ on Open-ended ($n=300$)}. 

\rev{\paragraph{EM.} For Binary and MCQ we also score every response with a deterministic EM parser. Table~\ref{tab:em_agreement} shows that it agrees with the judge on $99.1\%$ of the $280{,}794$ constrained responses.}

\rev{\paragraph{Second judge.} We re-scored samples of $9{,}612$ open-ended responses with a judge from a different model family (Claude Haiku 4.5 \citep{claude}). The two judges agree on $93.8\%$ of responses ($\kappa=0.87$). Table~\ref{tab:formulation_ranking} under each scoring variant is reported in Appendix~\ref{app:robustness}.}

\begin{table}[h]
\centering
\small
\caption{\rev{Agreement between EM and the LLM judge on constrained formulations.}}
\label{tab:em_agreement}
\begin{tabular}{llrcc}
\toprule
Benchmark & Format & $n$ & Agreement & $\kappa$ \\
\midrule
MME      & Binary & 37{,}984  & 99.3\% & 0.97 \\
         & MCQ    & 18{,}992  & 99.1\% & 0.97 \\
MMBench  & Binary & 121{,}212 & 99.4\% & 0.99 \\
         & MCQ    & 60{,}606  & 99.0\% & 0.96 \\
OCRBench & Binary & 28{,}000  & 98.6\% & 0.97 \\
         & MCQ    & 14{,}000  & 98.3\% & 0.89 \\
\midrule
All      &        & 280{,}794 & 99.1\% & 0.98 \\
\bottomrule
\end{tabular}
\end{table}

\paragraph{Robustness considerations.}
To reduce evaluation noise:
\begin{itemize}
    \item responses are normalized prior to evaluation
    \item ambiguous outputs are resolved using consistent judgment criteria
\end{itemize}

\subsection{Models Evaluated}\label{app:models}

We evaluate a diverse set of open-source and proprietary MLLMs: Aria, AzureGPT4o-mini, AzureGPT5-4, AzureGPT5-4-mini, Claude4 Sonnet, GLM-4.1V-9B-Thinking, GLM-4.6V-Flash, GeminiFlash2-5, Gemma3-27B, InternVL2-26B, InternVL3.5-30B-A3B, InternVL3.5-38B, Kimi-VL-A3B-Thinking-2506, Ovis2-8B, Qwen2.5-VL-7B-Instruct and molmo-7B-D-0924.

This set includes both open-source and proprietary models spanning a range of architectures and capabilities, including recent multimodal large language models~\cite{gpt4v, gemini, internvl, qwen_vl}.

\subsection{Discussion}

This augmentation procedure enables controlled comparison across task formulations while holding visual input and semantic targets fixed. While LLM-based generation and evaluation may introduce noise, the systematic differences observed in Section~\ref{sec:format} persist under EM and classification-only analyses, indicating that they are not driven by judge-based scoring.

\section{Ranking Stability Across Task Formulations}\label{app:format_scatter}

This appendix provides additional evidence for the instability of model rankings across task formulations.

\subsection{Pairwise Rank Agreement}

\begin{figure*}[t]
\centering
\includegraphics[width=0.9\linewidth]{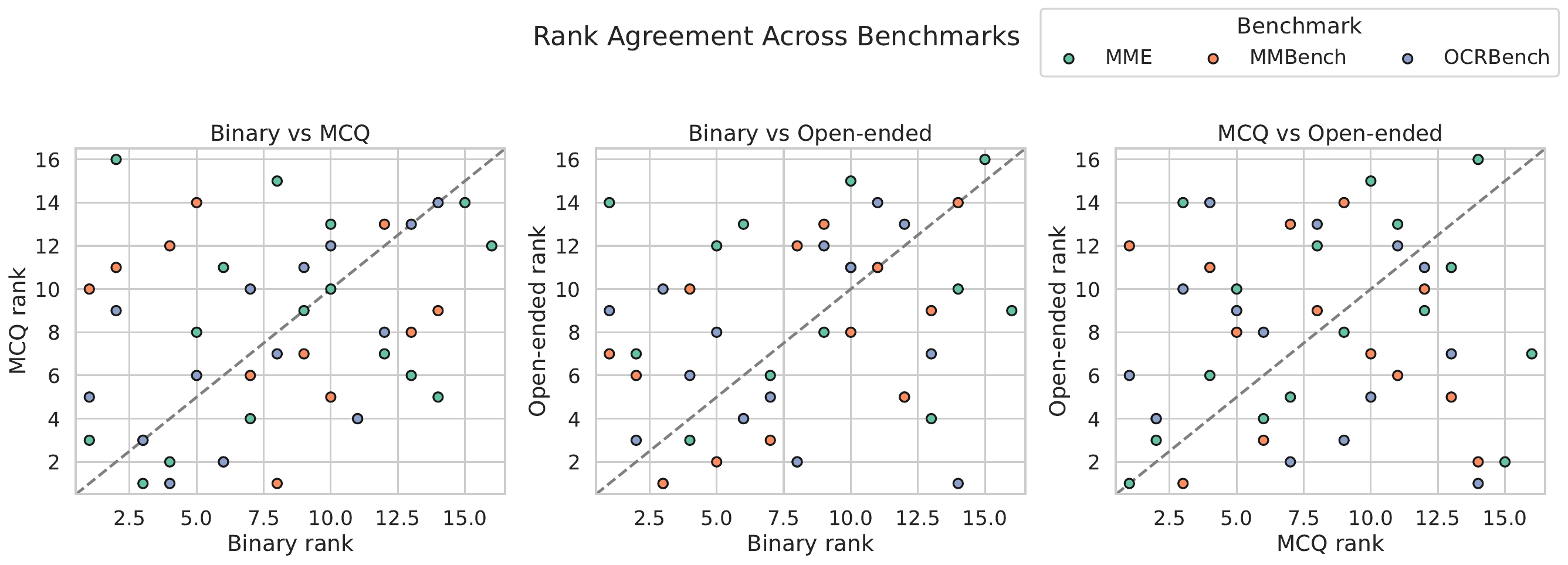}
\caption{Rank agreement across formulations. Each point is a model; the dashed line marks identical ranks. Points far from the diagonal are models whose rank changes with the formulation.}
\label{fig:format_scatter}
\end{figure*}

Figure~\ref{fig:format_scatter} visualizes pairwise model rankings across Binary, MCQ, and Open-ended formulations for MME.

Figure~\ref{fig:format_scatter} shows substantial dispersion across all formulation pairs. Even when formulations share identical images and semantic goals, model rankings are not preserved.

This result complements Table~\ref{tab:formulation_ranking} in the main paper and provides a visual illustration of formulation-induced ranking instability.

\subsection{Within-Format Baseline and Confidence Intervals}\label{app:within_format}

\paragraph{Motivation.} Low cross-format agreement is meaningful only relative to how stable a ranking is when the formulation does \emph{not} change. With a finite number of items and closely matched models, two rankings computed on different items of the same formulation will not agree perfectly. We therefore compare cross-format agreement against a within-format baseline that captures this item-sampling noise.

\paragraph{Procedure.} In each of 1{,}000 bootstrap iterations, we draw two disjoint samples $A$ and $B$ of 200 items each (without replacement) from a benchmark's item pool. For each formulation $f$, the within-format agreement is $\tau(f_A, f_B)$, the Kendall $\tau$ between model rankings computed on $A$ and on $B$ under the same formulation. For each formulation pair $(f,g)$, the cross-format agreement is $\tau(f_A, g_A)$, computed on the \emph{same} items. This comparison is conservative: cross-format rankings share items, which favors agreement, whereas within-format rankings do not. The \textit{Within-format} row of Table~\ref{tab:formulation_ranking} averages $\tau(f_A,f_B)$ over formulations. 
All $\pm$ values are half-widths of 95\% percentile intervals over iterations. Because subsamples contain 200 items rather than the full pool, these intervals are conservative.

\paragraph{Significance.} For each pair $(f,g)$ and iteration, we compute
\[
\Delta_{fg} = \tfrac{1}{2}\big(\tau(f_A,f_B)+\tau(g_A,g_B)\big) - \tau(f_A,g_A).
\]
A pair is marked $^{*}$ when the 2.5th percentile of $\Delta_{fg}$ is above zero, i.e., when the drop in agreement caused by changing the formulation exceeds what re-sampling items alone produces in at least 97.5\% of iterations.

\paragraph{Interpretation.} High within-format agreement indicates that a formulation ranks models reliably; cross-format agreement significantly below it indicates that the formulation itself, rather than item-sampling noise, changes model rankings. 
Within-format agreement is high on all three benchmarks (0.72–0.73 averaged over formulations). 
Within individual formulations, it is lowest for MCQ ($\tau = 0.59$ on MME and MMBench, and $0.69$ on OCRBench, vs.\ $0.70$-$0.86$ on Binary and Open-ended), where models score nearest ceiling ($84.9\%$-$92.5\%$ mean accuracy), leaving less room to separate them. 
However, saturation effects do not explain the low cross-formulation agreement: after removing near-saturation categories across all three benchmarks, all nine cross-formulation pairs remain significantly below within-format agreement. For example, even under strict any-format saturation removal on OCRBench, Binary vs.\ MCQ and Binary vs.\ Open remain at $\tau = 0.14$ and $0.01$ vs.\ $0.74$ within-format (Appendix~\ref{app:ceiling}).

\subsection{\rev{Robustness to Scoring}}\label{app:robustness}

\rev{We recompute Table~\ref{tab:formulation_ranking} under three alternative scoring schemes (Table~\ref{tab:robustness}). (b) Binary and MCQ responses are scored by a deterministic EM parser instead of the judge. (c) Open-ended responses are re-scored by a second judge from a different model family (Claude Haiku 4.5 \cite{claude}). Since the second judge scored a sample of $9,612$ responses ($658$ items), (c) and (d) are compared with (a$'$), the first judge on the same items. Under EM, $8$ of $9$ values remain significant in Table~\ref{tab:formulation_ranking}. On the judge subset, replacing the first judge by the second changes $\tau$ by at most $0.10$ and changes the significance of one value (OCRBench MCQ vs.\ Open). MME Binary vs.\ MCQ is not significant on this subset under either judge, because of the smaller number of items.}

\begin{table}[h]
\centering
\scriptsize
\setlength{\tabcolsep}{3pt}
\caption{\rev{Cross-formulation Kendall $\tau$ (Binary-MCQ / Binary-Open / MCQ-Open) under alternative scoring. $^{*}$: significantly below within-format.}}
\label{tab:robustness}
\begin{tabular}{llll}
\toprule
Scoring & MME & MMBench & OCRBench \\
\midrule
(a) Judge, all items              & $0.39^{*}$ / $-0.12^{*}$ / $0.30^{*}$ & $0.18^{*}$ / $-0.17^{*}$ / $0.22^{*}$ & $-0.05^{*}$ / $-0.03^{*}$ / $0.39^{*}$ \\
(b) EM for Binary, MCQ            & $0.43^{*}$ / $-0.14^{*}$ / $0.18^{*}$ & $0.33^{*}$ / $-0.10^{*}$ / $0.09^{*}$ & $0.00^{*}$ / $0.02^{*}$ / $0.53$ \\
\midrule
(a$'$) Judge, 658-item subset     & $0.45$ / $0.01^{*}$ / $0.20^{*}$     & $0.13^{*}$ / $-0.06^{*}$ / $0.12^{*}$ & $-0.08^{*}$ / $-0.06^{*}$ / $0.22^{*}$ \\
(c) Second judge for Open         & $0.45$ / $0.08^{*}$ / $0.28^{*}$     & $0.13^{*}$ / $0.02^{*}$ / $0.22^{*}$  & $-0.08^{*}$ / $-0.03^{*}$ / $0.30$ \\
(d) EM + second judge             & $0.42$ / $0.05^{*}$ / $0.18^{*}$     & $0.23^{*}$ / $0.08^{*}$ / $0.19^{*}$  & $-0.03^{*}$ / $0.00^{*}$ / $0.44$ \\
\midrule
Within-format (a)                 & $0.72$ & $0.73$ & $0.73$ \\

\bottomrule
\end{tabular}
\end{table}

\subsection{\rev{Robustness To Saturation Effects}}\label{app:ceiling}

\rev{To test whether the ranking changes are driven by saturated categories, we remove every category in which more than half of the models exceed $90\%$ accuracy, in the benchmark's original formulation (Binary for MME, MCQ for MMBench, Open-ended for OCRBench) (Table~\ref{tab:ceiling}). In their MME and OCRBench have few near-saturation categories ($97.5\%$ and $90.0\%$ of the items are kept), while MMBench is partly saturated under MCQ ($39.5\%$ kept). In all cases, the cross-formulation values remain significantly below within-format agreement. On MMBench, the $11$ categories above $90\%$ under MCQ (mean $93.6\%$) average $58.9\%$ in the open-ended formulation on the same images, suggesting that the high scores reflect the formulation more than easy content.}

\begin{table}[h]
\centering
\scriptsize
\setlength{\tabcolsep}{3pt}
\caption{\rev{Cross-formulation Kendall $\tau$ (Binary-MCQ / Binary-Open / MCQ-Open) after removing near-saturation categories. $^{*}$: significantly below within-format.}}
\label{tab:ceiling}
\begin{tabular}{lllll}
\toprule
Filter & Items kept & MME & MMBench & OCRBench \\
\midrule
None & 1{,}187 / 4{,}329 / 1{,}000 & $0.39^{*}$ / $-0.12^{*}$ / $0.30^{*}$ & $0.18^{*}$ / $-0.17^{*}$ / $0.22^{*}$ & $-0.05^{*}$ / $-0.03^{*}$ / $0.39^{*}$ \\
Native formulation & 1{,}157 / 1{,}708 / 900 & $0.40^{*}$ / $-0.11^{*}$ / $0.30^{*}$ & $0.13^{*}$ / $-0.13^{*}$ / $0.17^{*}$ & $-0.06^{*}$ / $-0.05^{*}$ / $0.38^{*}$ \\
\bottomrule
\end{tabular}
\end{table}

\subsection{\rev{Pairwise Reversals and Model Selection}}\label{app:reversals}

\rev{Table~\ref{tab:flips} counts, for each pair of formulations, the model pairs whose order is reversed. No pair of formulations agrees on the top-ranked model or on the set of top-3 models on any benchmark. Table~\ref{tab:regret} reports, for a model chosen as the best under one formulation or under the average over formulations, its rank under each formulation.}

\begin{table}[h]
\centering
\small
\caption{\rev{Model pairs whose order is reversed between formulations.}}
\label{tab:flips}
\begin{tabular}{lccc}
\toprule
 & Binary vs.\ MCQ & Binary vs.\ Open & MCQ vs.\ Open \\
\midrule
MME (120 pairs)     & 29.2\% & 56.7\% & 33.3\% \\
MMBench (91 pairs)  & 41.8\% & 61.5\% & 35.2\% \\
OCRBench (91 pairs) & 52.8\% & 53.8\% & 30.8\% \\
\bottomrule
\end{tabular}
\end{table}

\begin{table}[h]
\centering
\small
\caption{\rev{Rank (Binary / MCQ / Open) of the model selected as best by each criterion, and its worst rank across formulations.}}
\label{tab:regret}

\begin{tabular}{llcccc}
\toprule
Benchmark & Selected by & Ranks (B / M / O) & Worst rank & Gaps to\#1 (B / M / O, pp) & Worst gap (pp) \\
\midrule
MME      & Binary  & 1 / 4 / 16  & 16         & 0.00 / 1.77 / 30.75 & 30.75 \\
         & MCQ     & 13 / 1 / 2  & 13         & 13.23 / 0.00 / 3.11 & 13.23 \\
         & Open    & 3 / 3 / 1   & \textbf{3} & 1.77 / 1.26 / 0.00  & \textbf{1.77} \\
         & Average & 3 / 3 / 1   & \textbf{3} & 1.77 / 1.26 / 0.00  & \textbf{1.77} \\
\midrule
MMBench  & Binary  & 1 / 6 / 5   & 6          & 0.00 / 2.38 / 3.97  & 3.97 \\
         & MCQ     & 4 / 1 / 3   & \textbf{4} & 0.45 / 0.00 / 3.44  & \textbf{3.44} \\
         & Open    & 12 / 5 / 1  & 12         & 16.19 / 1.85 / 0.00 & 16.19 \\
         & Average & 4 / 1 / 3   & \textbf{4} & 0.45 / 0.00 / 3.44  & \textbf{3.44} \\
\midrule
OCRBench & Binary  & 1 / 14 / 14 & 14         & 0.00 / 22.60 / 18.60 & 22.60 \\
         & MCQ     & 9 / 1 / 4   & 9          & 1.05 / 0.00 / 3.80   & 3.80 \\
         & Open    & 4 / 6 / 1   & \textbf{6} & 0.30 / 3.70 / 0.00   & 3.70 \\
         & Average & 6 / 4 / 2   & \textbf{6} & 0.75 / 1.60 / 0.10   & \textbf{1.60} \\
\bottomrule
\end{tabular}
\end{table}

\subsection{Rank Shift Across Formulations}

To further quantify ranking instability, we measure the maximum rank shift for each model:

\[
\mathrm{Shift}(m)=
\max_{f_1,f_2}
|r_m^{(f_1)}-r_m^{(f_2)}|.
\]

\begin{figure*}[t]
\centering
\includegraphics[width=0.32\linewidth]{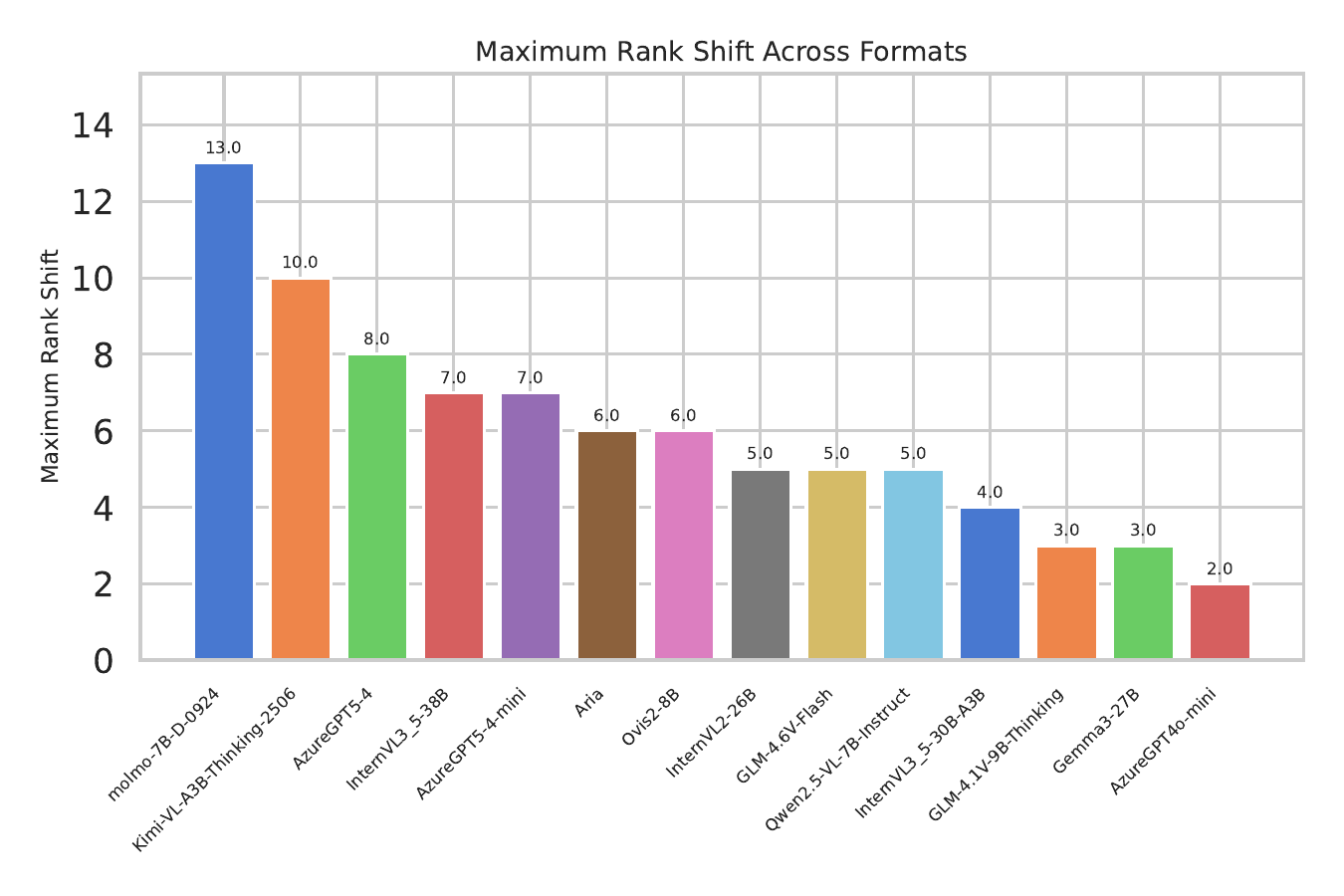}
\includegraphics[width=0.32\linewidth]{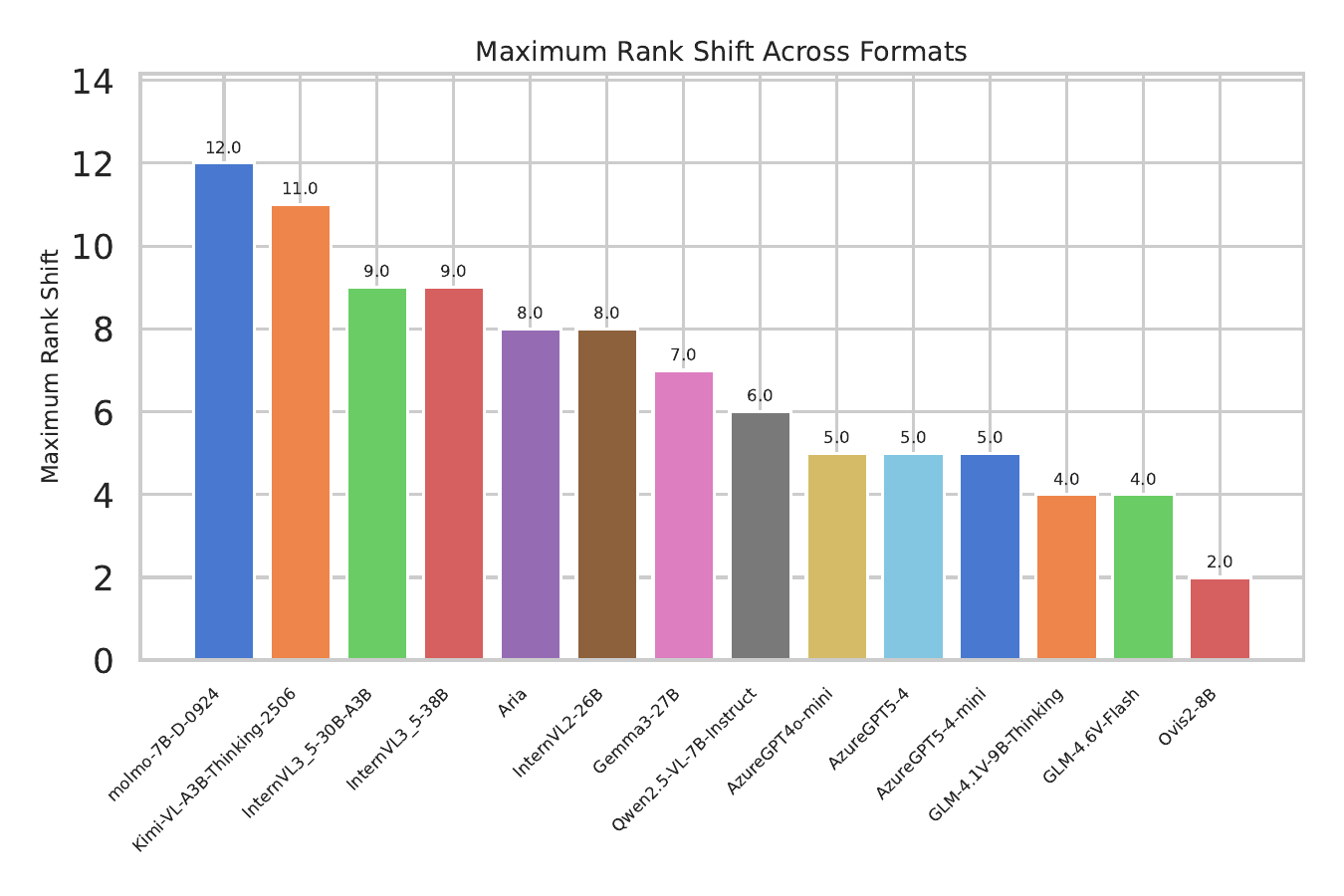}
\includegraphics[width=0.32\linewidth]{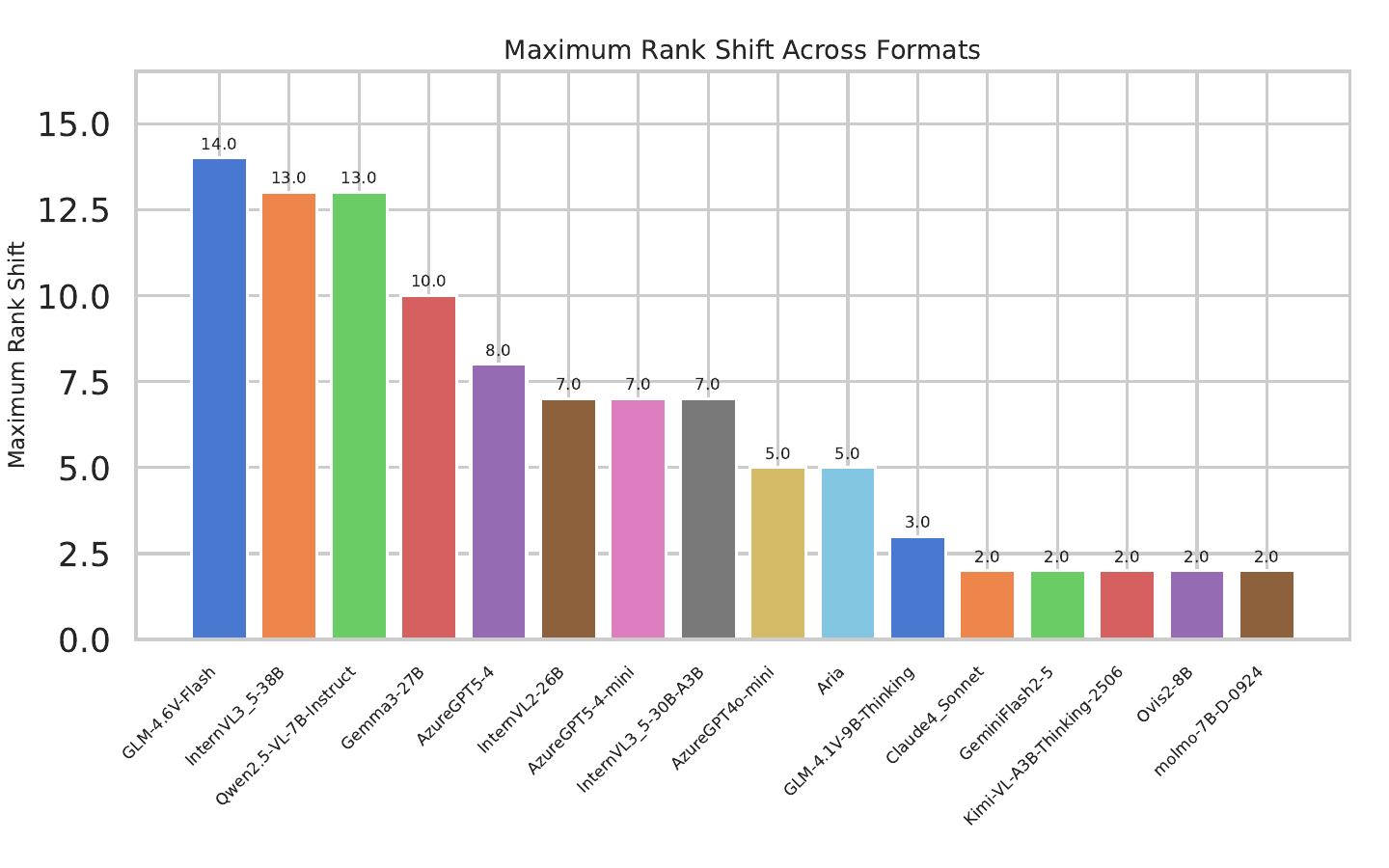}
\caption{
Maximum rank shift across formulations for each model.
}
\label{fig:rank_shift}
\end{figure*}

Figure~\ref{fig:rank_shift} shows that formulation effects are not uniform across models. While some models remain relatively stable, others undergo substantial ranking changes depending on how the task is formulated.

\paragraph{Interpretation.}

These results confirm that task formulation affects not only absolute performance but also relative model comparison. Ranking instability therefore reflects a systematic consequence of evaluation design rather than random evaluation noise.

\section{Instance-Level Analysis Across Benchmarks}\label{app:instance_analysis}

This appendix provides detailed analyses supporting the instance-level findings in Section~\ref{sec:format}.

\subsection{Unified Correctness Patterns}

\begin{figure*}[t]
\centering
\includegraphics[width=0.8\linewidth]{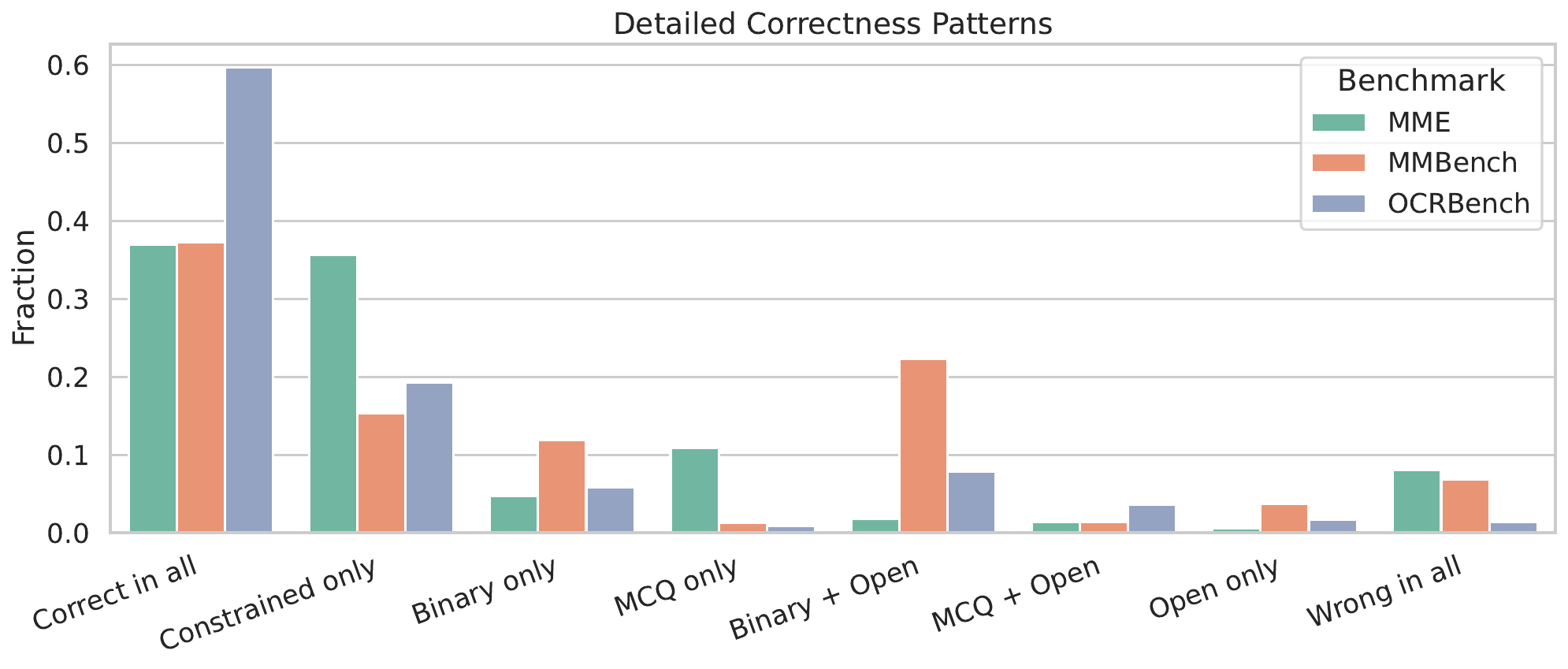}
\caption{
detailed correctness-pattern distribution across benchmarks.}
\label{fig:instance_patterns_all}
\end{figure*}

Figure~\ref{fig:instance_patterns_all} summarizes correctness-pattern distributions across MME, MMBench, and OCRBench.

Across all three benchmarks, the dominant formulation-sensitive pattern corresponds to constrained-only correctness: examples that are solved under Binary and MCQ formulations but fail under Open-ended evaluation.

Open-only patterns remain comparatively rare.

\paragraph{Interpretation.}

The same asymmetry appears across benchmark families despite substantial differences in task content and benchmark design. This indicates that formulation sensitivity is not specific to a particular benchmark.

\subsection{Detailed Correctness Patterns}

Figure~\ref{fig:format_effects}(c) reports the full distribution over the eight possible correctness combinations.

While several mixed patterns exist, constrained-only correctness remains the dominant formulation-sensitive behavior.

\subsection{Cross-Formulation Agreement}

Table~\ref{tab:instance_agreement_app} reports agreement between formulations at the instance level.

\begin{table}[t]
\centering
\small
\caption{
Instance-level agreement across formulations.
Agreement denotes the fraction of model-item pairs receiving the same correctness label under both formulations, while Jaccard measures overlap among correctly solved examples.
\rev{Constrained formulations agree most strongly on MME and MMBench, while MCQ and Open-ended agree most strongly on OCRBench, mirroring the rank-correlation pattern.}
}
\begin{tabular}{llcc}
\toprule
Benchmark & Formulation Pair & Agreement & Jaccard \\
\midrule

\multirow{3}{*}{MME}
& Binary vs.\ MCQ & High & High \\
& Binary vs.\ Open & Moderate & Low \\
& MCQ vs.\ Open & Moderate & Low \\

\midrule

\multirow{3}{*}{MMBench}
& Binary vs.\ MCQ & Moderate & Moderate \\
& Binary vs.\ Open & Moderate & Moderate \\
& MCQ vs.\ Open & Moderate & Moderate \\

\midrule

\multirow{3}{*}{OCRBench}
& Binary vs.\ MCQ & High & High \\
& Binary vs.\ Open & Moderate & Moderate \\
& MCQ vs.\ Open & High & Moderate \\

\bottomrule
\end{tabular}
\label{tab:instance_agreement_app}
\end{table}

Agreement is substantially higher between constrained formulations than between constrained and Open-ended evaluation.

This confirms that task formulation changes which examples are solved correctly rather than merely rescaling overall performance.

\subsection{Aggregate Performance Across Formulations}

Figure~\ref{fig:format_effects} (a) reports average performance under Binary, MCQ, and Open-ended formulations for all three benchmarks.

Across all benchmarks, constrained formulations consistently yield higher performance than Open-ended evaluation.

Although the absolute performance levels differ between benchmarks, the ordering of formulations remains remarkably stable: Binary and MCQ outperform Open-ended evaluation in every benchmark.

\paragraph{Interpretation.}

The consistency of this pattern suggests that formulation effects are not tied to a specific benchmark design. Instead, constrained formulations appear to systematically simplify the prediction problem by reducing the effective answer space.

\section{Formulation Sensitivity Across Categories and Benchmarks}\label{app:task_format_sensitivity}
We next investigate whether formulation sensitivity is restricted to specific task categories.

\subsection{Category-Level Correctness Patterns}

\begin{figure}[t]
\centering
\includegraphics[width=0.7\linewidth]{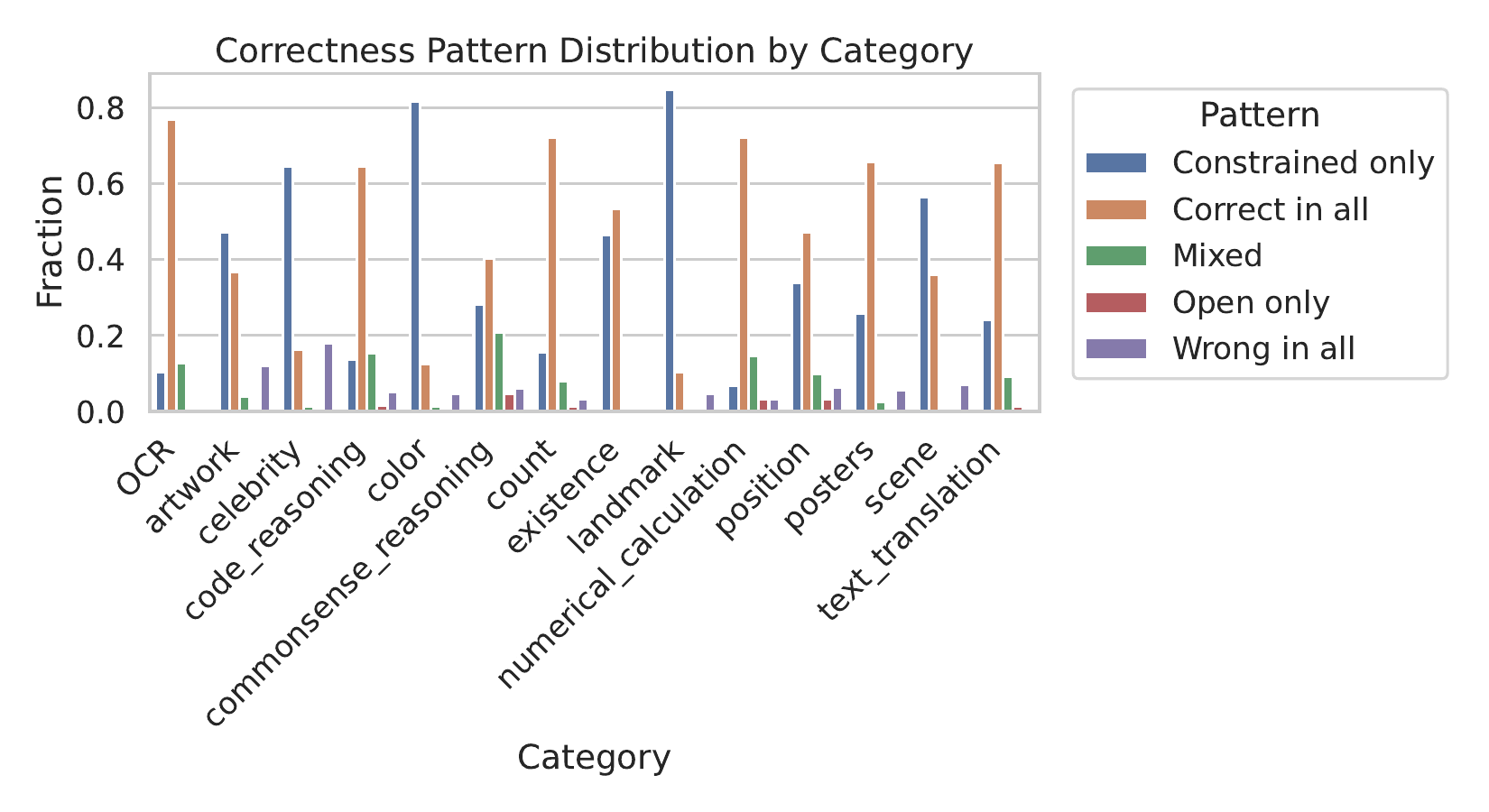}
\includegraphics[width=0.7\linewidth]{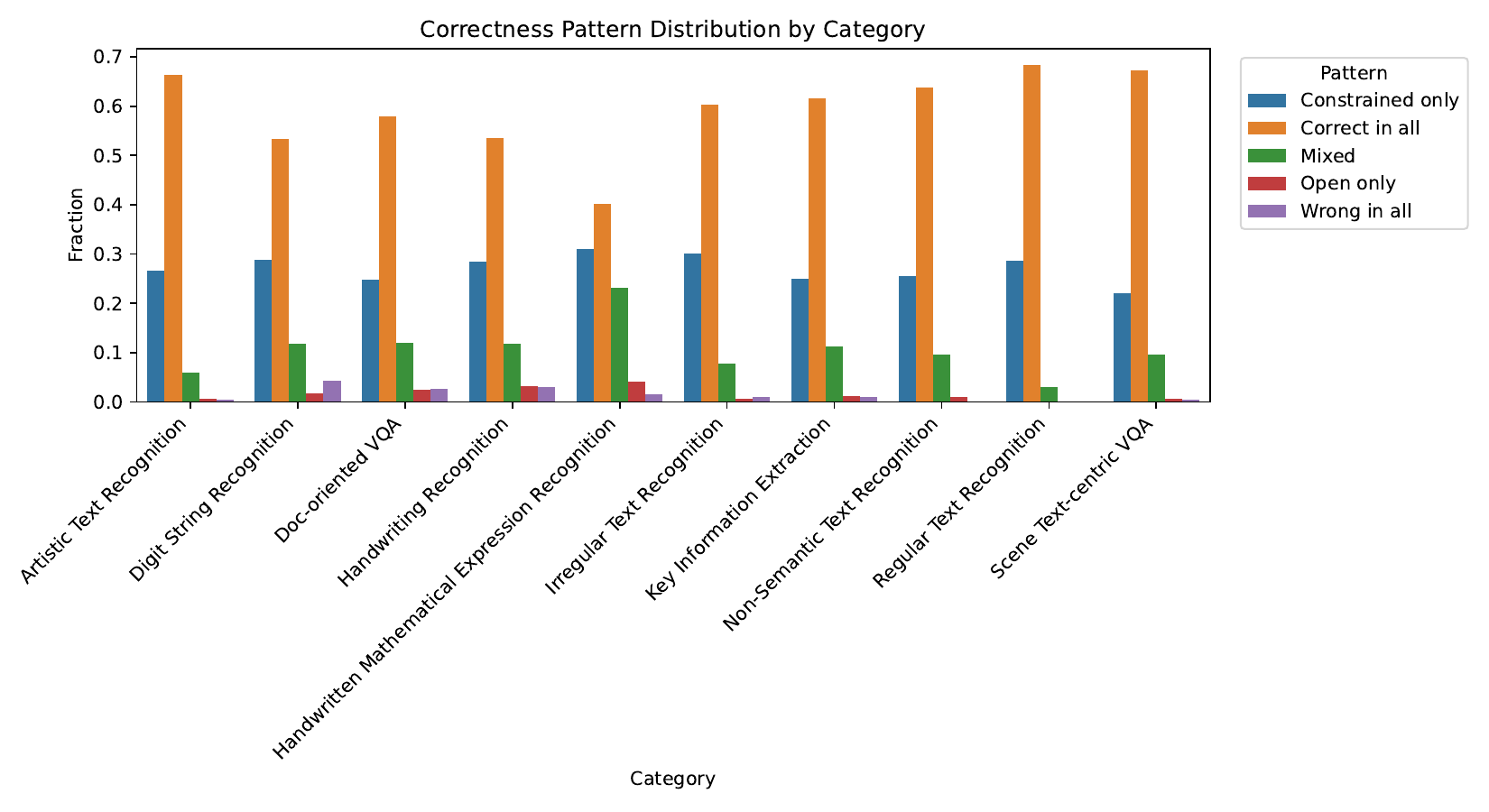}
\includegraphics[width=0.7\linewidth]{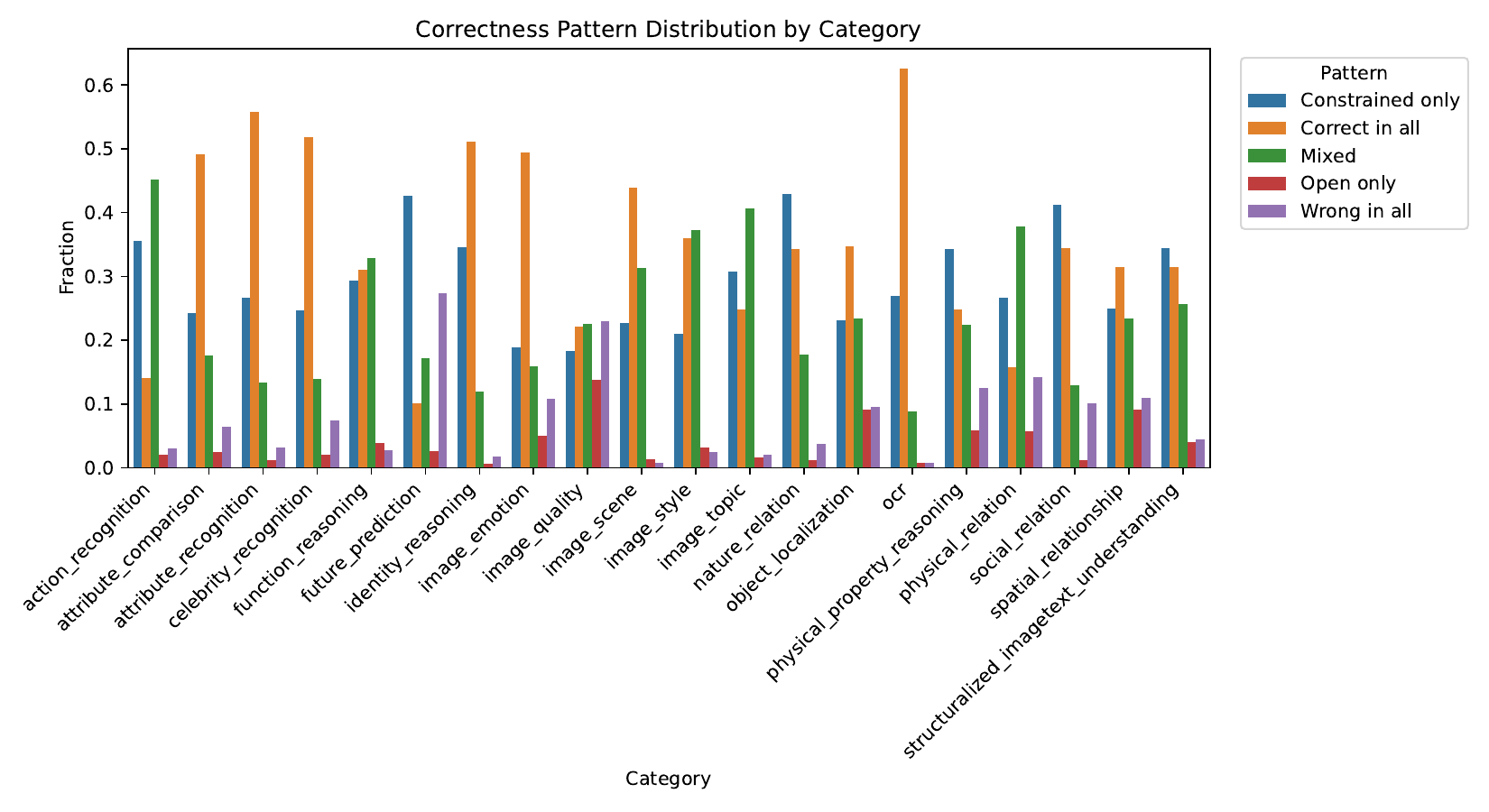}
\caption{
Correctness-pattern distributions across different categories.
}
\label{fig:category_patterns_app}
\end{figure}

Figure~\ref{fig:category_patterns_app} shows that formulation-sensitive behavior appears across diverse task categories.

\subsection{Category-Level Summary Statistics}

Table~\ref{tab:category_summary} reports the proportion of examples exhibiting constrained-only and open-only correctness patterns.

\begin{table}[h]
\centering
\caption{
Fraction of examples per category (MME) exhibiting format-sensitive correctness patterns.
}
\scalebox{0.85}{
\small
\begin{tabular}{lcc}
\toprule
Category & Constrained-only (\%) & Open-only (\%) \\
\midrule
OCR & 8.95 & 0.53 \\
Artwork & 41.92 & 0.55 \\
Celebrity & 56.53 & 0.15 \\
Code Reasoning & 10.79 & 2.63 \\
Color & 78.07 & 0.00 \\
Common\_sense\_reasoning & 25.86 & 6.02 \\
Counting & 12.46 & 3.51 \\
Existence & 46.84 & 0.00 \\
Landmark & 80.95 & 0.00 \\
numerical\_calculation & 5.00 & 5.00 \\
Position & 28.95 & 5.96 \\
Posters & 22.34 & 0.47 \\
Scene & 54.37 & 0.05 \\
Text Recognition & 19.21 & 1.05 \\
\bottomrule
\end{tabular}
}
\label{tab:category_summary}
\end{table}
\begin{table}[h]
\centering
\small
\caption{\rev{Category-level correctness patterns on MMBench.}}
\begin{tabular}{lcc}
\toprule
Category & Constrained-only (\%) & Open-only (\%) \\
\midrule
Action recognition & 74.25 & 0.17 \\
Attribute comparison & 22.59 & 3.80 \\
Attribute recognition & 22.51 & 0.35 \\
Celebrity recognition & 25.94 & 0.16 \\
Function reasoning & 49.39 & 0.78 \\
Future prediction & 46.26 & 2.09 \\
Identity reasoning & 21.10 & 0.20 \\
Image emotion & 24.61 & 1.57 \\
Image quality & 39.48 & 2.86 \\
Image scene & 41.12 & 0.16 \\
Image style & 49.73 & 0.17 \\
Image topic & 58.78 & 0.31 \\
Nature relation & 27.06 & 1.32 \\
Object localization & 40.43 & 2.29 \\
OCR & 14.15 & 0.46 \\
Physical property reasoning & 41.98 & 2.80 \\
Physical relation & 59.57 & 2.28 \\
Social relation & 29.49 & 1.37 \\
Spatial relationship & 31.56 & 4.32 \\
Struct.\ image-text understanding & 43.47 & 1.29 \\
\bottomrule
\end{tabular}
\label{tab:category_summary_mmbench}
\end{table}
\begin{table}[h]
\centering
\small
\caption{\rev{Category-level correctness patterns on OCRBench.}}
\begin{tabular}{lcc}
\toprule
Category & Constrained-only (\%) & Open-only (\%) \\
\midrule
Artistic text recognition & 9.14 & 0.00 \\
Digit string recognition & 23.14 & 0.00 \\
Doc-oriented VQA & 13.61 & 2.21 \\
Handwriting recognition & 25.14 & 0.14 \\
Handwritten math expression recognition & 40.36 & 0.43 \\
Irregular text recognition & 11.00 & 0.43 \\
Key information extraction & 12.25 & 0.82 \\
Non-semantic text recognition & 10.00 & 1.57 \\
Regular text recognition & 3.43 & 0.14 \\
Scene text-centric VQA & 10.00 & 0.39 \\
\bottomrule
\end{tabular}
\label{tab:category_summary_ocrbench}
\end{table}
Across most categories, constrained-only correctness substantially exceeds open-only correctness.
\rev{On MMBench and OCRBench (Tables~\ref{tab:category_summary_mmbench} and~\ref{tab:category_summary_ocrbench}), this holds in every category ($14$-$74\%$ vs.\ $0.2$-$4.3\%$ on MMBench; $3$-$40\%$ vs.\ $0$-$2.2\%$ on OCRBench).}

This indicates that the asymmetry between constrained and open-ended evaluation is not tied to a small number of categories but appears broadly across task types.

\subsection{Model-Level Instability}

\begin{figure}[h]
\centering
\includegraphics[width=0.7\linewidth]{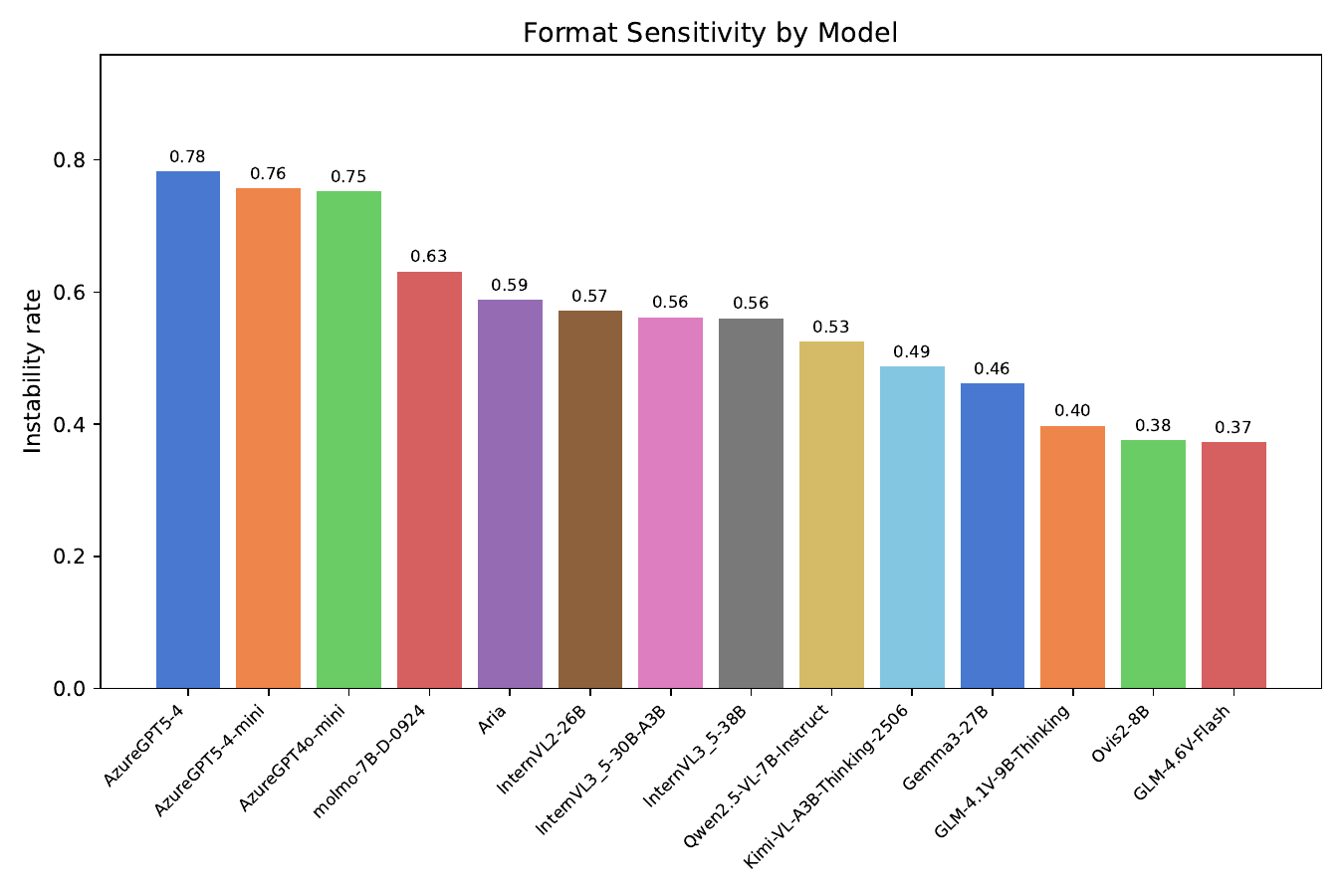}
\includegraphics[width=0.7\linewidth]{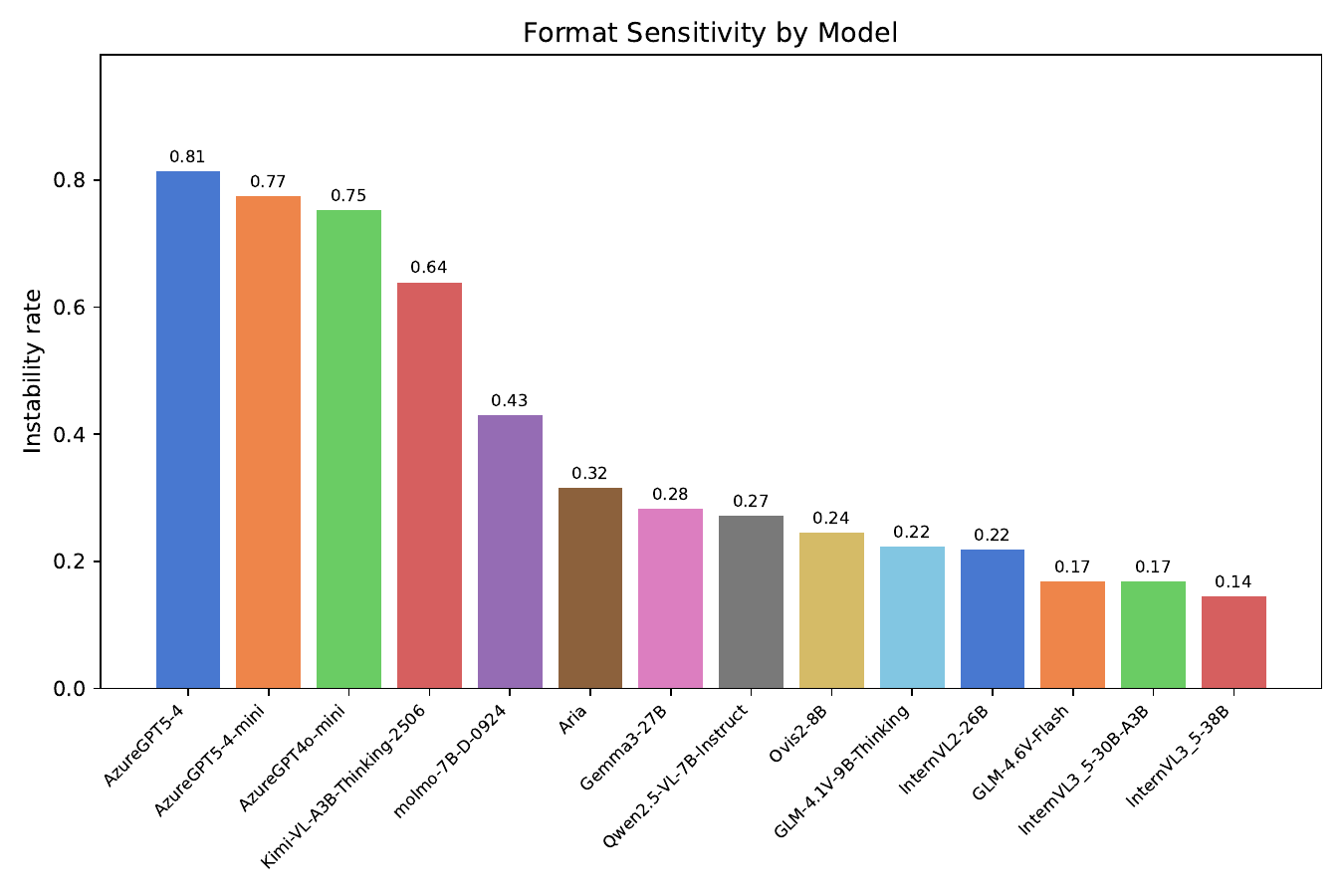}
\includegraphics[width=0.7\linewidth]{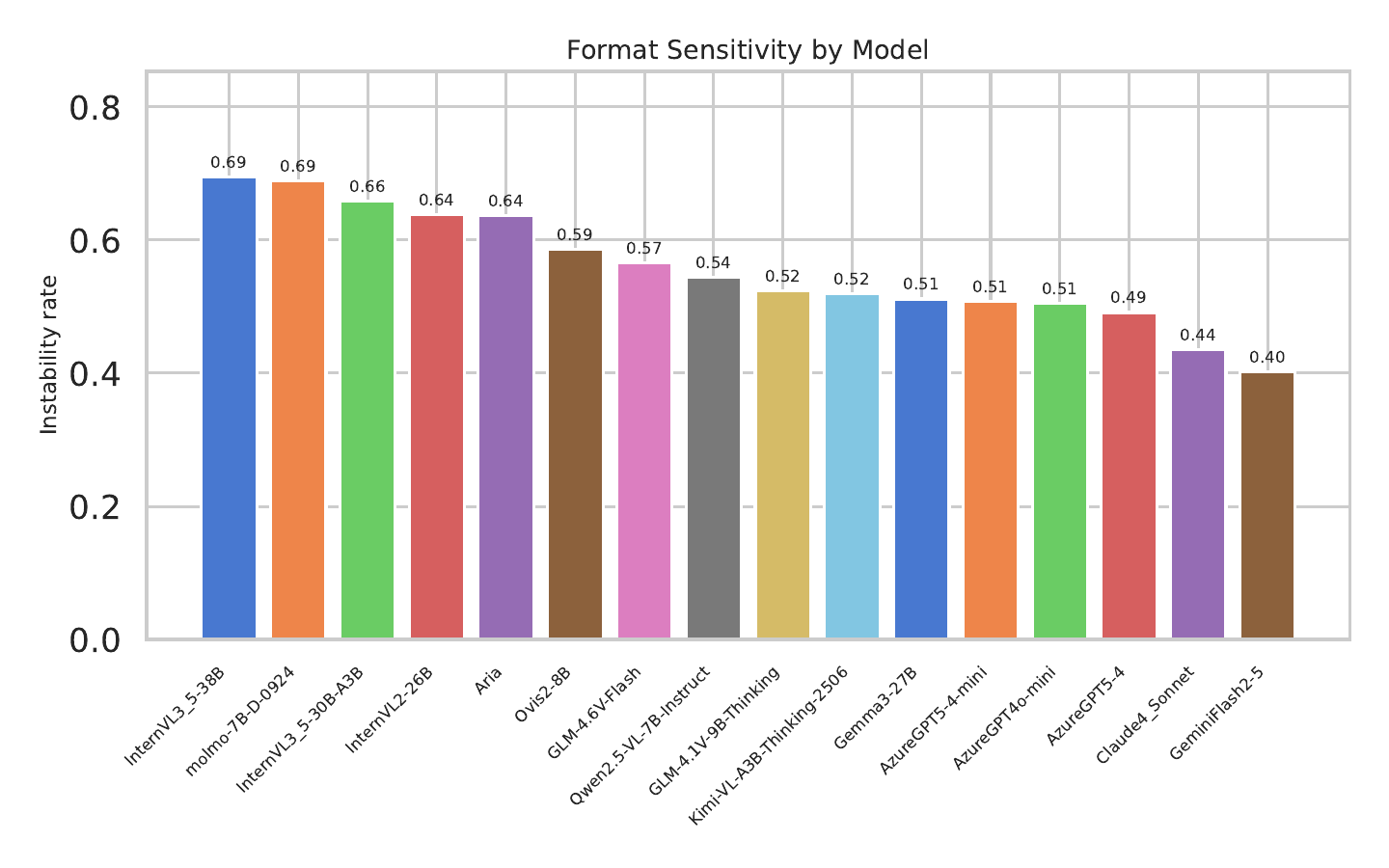}
\caption{Format sensitivity per model: fraction of items whose correctness differs across Binary, MCQ, and Open-ended formulations.}
\label{fig:model_instability}
\end{figure}

Figure~\ref{fig:model_instability} shows that formulation sensitivity is distributed across models rather than concentrated in a small subset of them.

\subsection{Aggregated Category Performance}

\begin{figure}[t]
\centering
\includegraphics[width=0.8\linewidth]{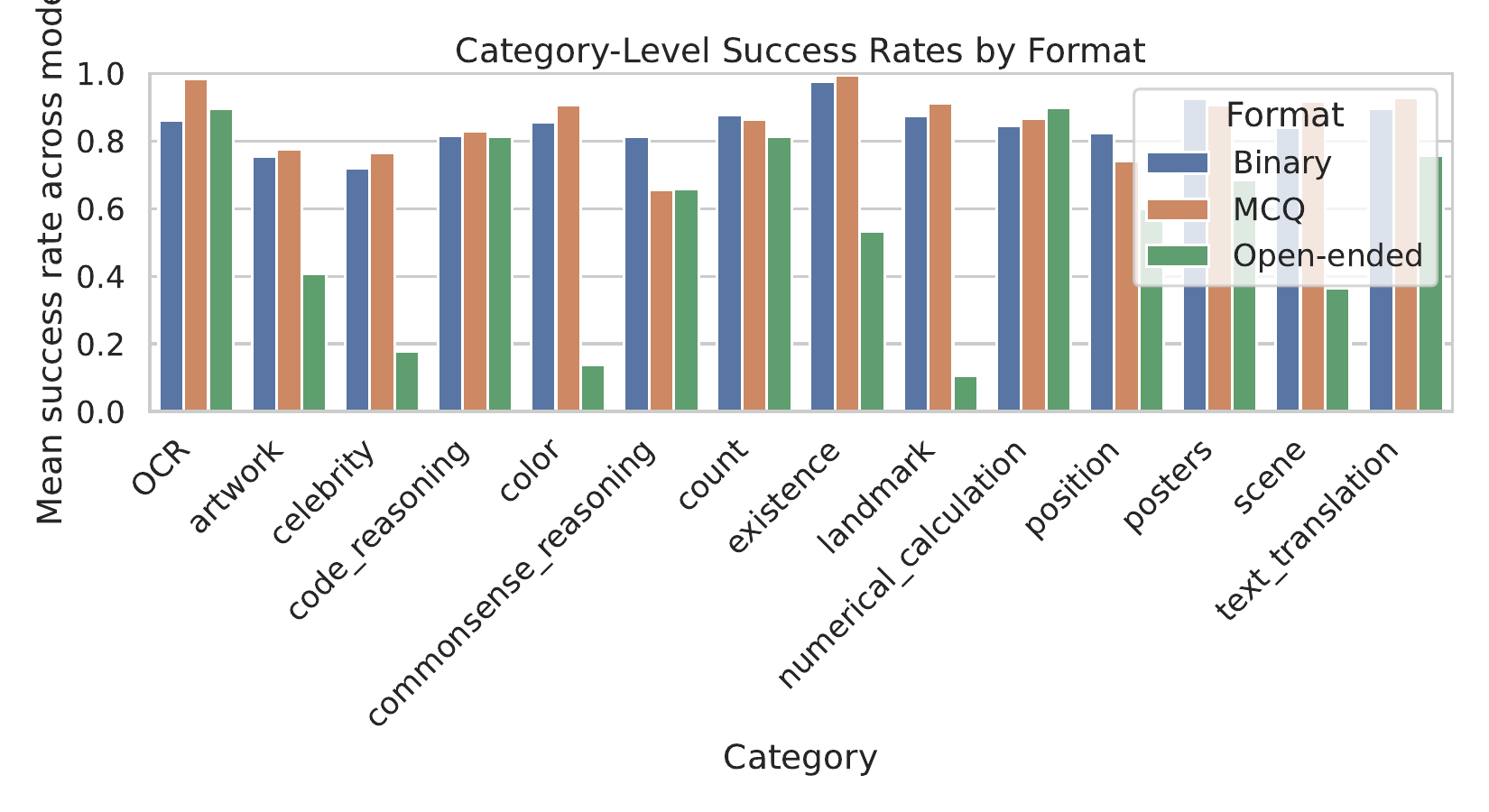}
\includegraphics[width=0.8\linewidth]{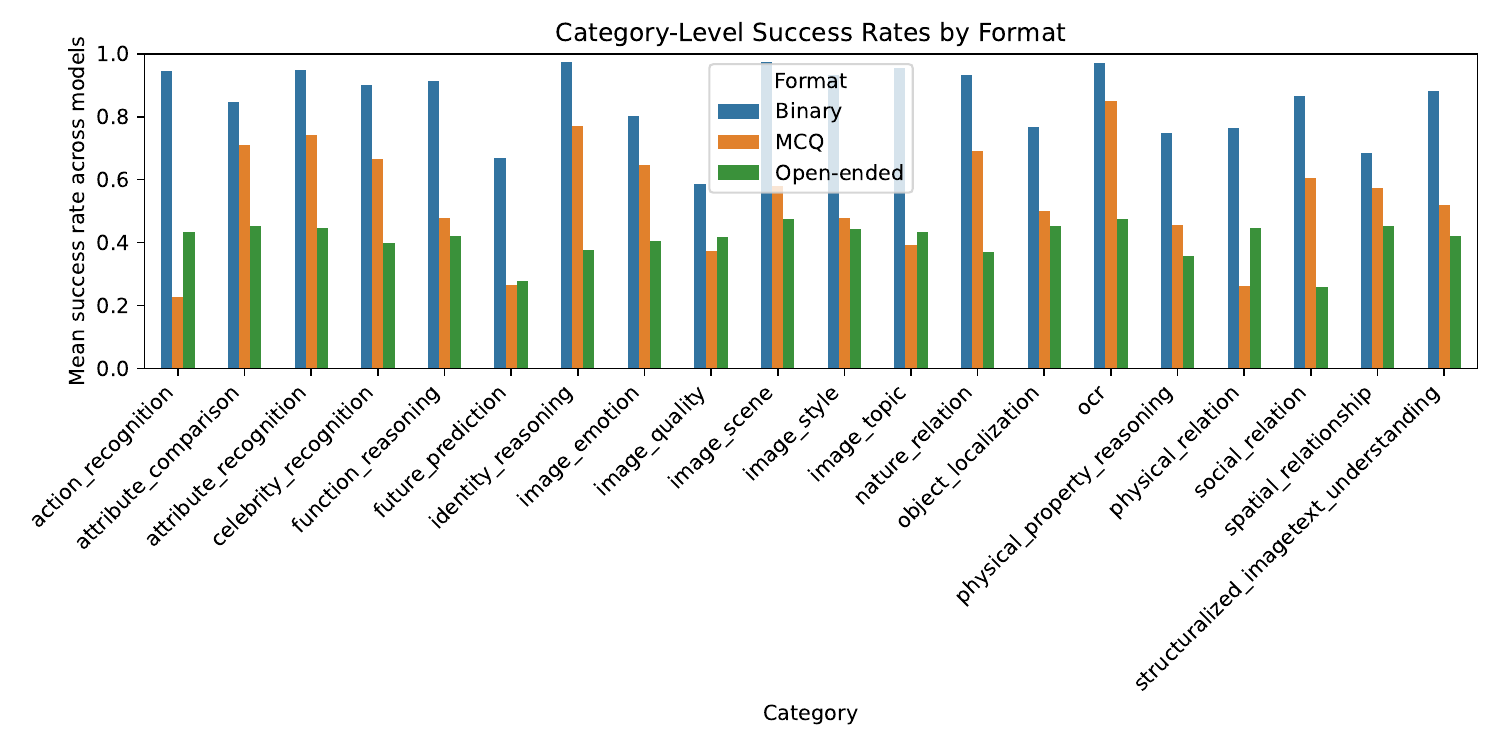}
\includegraphics[width=0.8\linewidth]{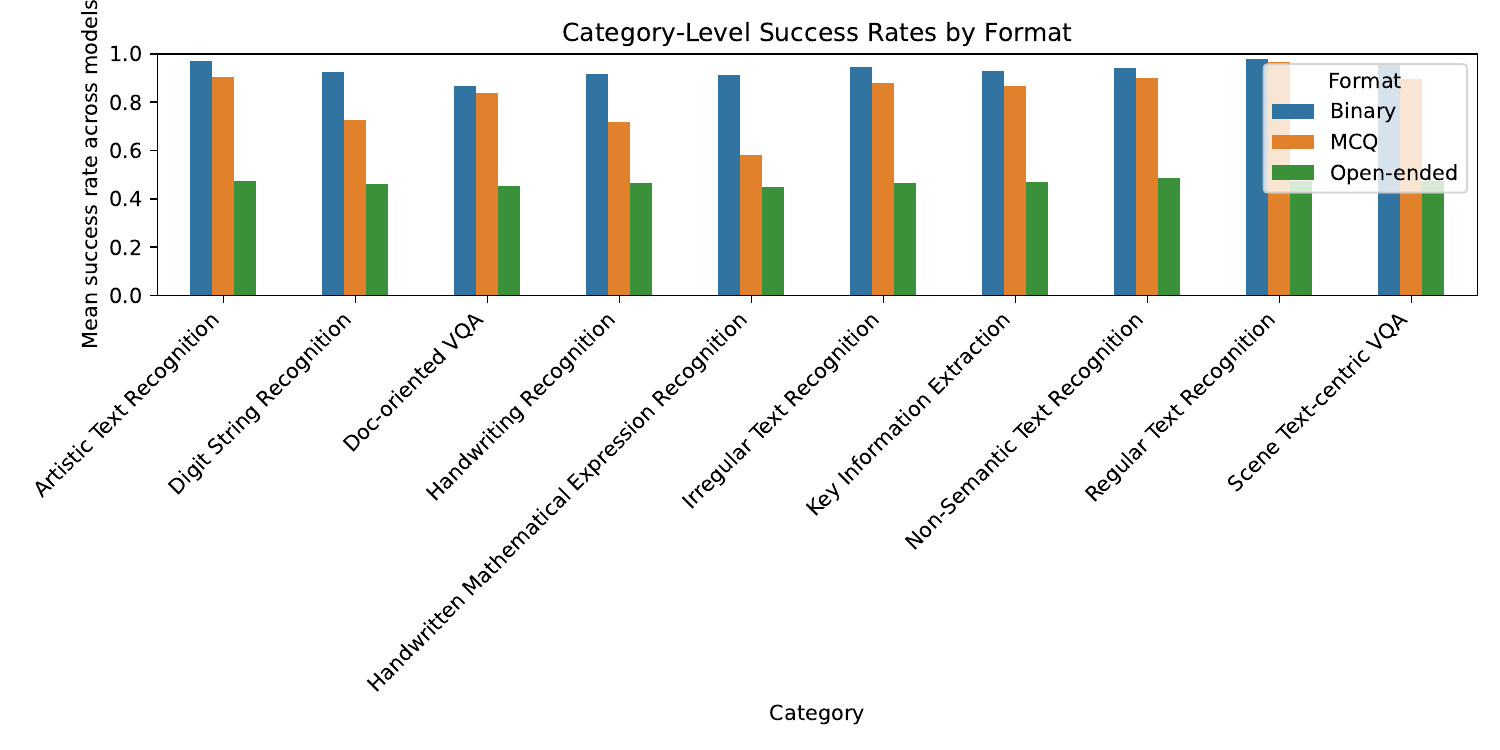}
\caption{
Mean success rate per category and formulation.
}
\label{fig:agg_category_success}
\end{figure}

Figure~\ref{fig:agg_category_success} shows that constrained formulations consistently yield higher performance than Open-ended evaluation across categories.

\paragraph{Summary.}

Across categories, models, and items, constrained formulations systematically increase success rates relative to Open-ended evaluation. This provides a mechanistic explanation for the aggregate ranking instability observed in Section~\ref{sec:format}.

This section provides additional analysis of how task formulation affects consistency at the task level.

\subsection{Task-Level Consistency Across Formats}

We measure consistency for each task by computing agreement across its format variants. Table~\ref{tab:task_format_consistency} reports the mean within-task correlation and the corresponding standardized consistency score.

\begin{table}[h]
\centering
\small
\caption{
Task-level consistency across formats for MME benchmark. Positive values indicate stable behavior across formats, while low or negative values indicate strong format sensitivity.
}
\begin{tabular}{lcc}
\toprule
Task & Mean Within Corr & $Z$-Consistency \\
\midrule
Posters & 0.77 & 1.69 \\
Text Translation & 0.70 & 1.50 \\
Code Reasoning & 0.64 & 1.33 \\
Numerical Calculation & 0.64 & 1.32 \\
Celebrity & 0.63 & 1.29 \\
Count & 0.50 & 0.92 \\
Commonsense Reasoning & 0.38 & 0.58 \\
Landmark & 0.37 & 0.56 \\
Artwork & 0.29 & 0.32 \\
Color & 0.26 & 0.24 \\
Existence & 0.17 & -0.01 \\
Position & 0.13 & -0.11 \\
OCR & 0.08 & -0.27 \\
Scene & -0.12 & -0.84 \\
\bottomrule
\end{tabular}
\label{tab:task_format_consistency}
\end{table}
\begin{table}[h]
\centering
\small
\caption{\rev{Task-level consistency across formats for MMBench.}}
\begin{tabular}{lcc}
\toprule
Task & Mean Within Corr & $Z$-Consistency \\
\midrule
Social relation & 0.57 & 1.94 \\
Celebrity recognition & 0.55 & 1.84 \\
Image emotion & 0.50 & 1.63 \\
Object localization & 0.31 & 0.78 \\
Physical property reasoning & 0.28 & 0.65 \\
Attribute recognition & 0.27 & 0.63 \\
Struct.\ image-text understanding & 0.20 & 0.31 \\
Identity reasoning & 0.19 & 0.27 \\
Nature relation & 0.18 & 0.24 \\
Physical relation & 0.11 & -0.09 \\
Function reasoning & 0.06 & -0.32 \\
Image style & 0.02 & -0.50 \\
Spatial relationship & -0.01 & -0.62 \\
OCR & -0.01 & -0.65 \\
Attribute comparison & -0.03 & -0.73 \\
Action recognition & -0.08 & -0.93 \\
Image topic & -0.09 & -0.97 \\
Future prediction & -0.10 & -1.05 \\
Image quality & -0.13 & -1.17 \\
Image scene & -0.15 & -1.25 \\
\bottomrule
\end{tabular}
\label{tab:task_format_consistency_mmbench}
\end{table}
\begin{table}[h]
\centering
\small
\caption{\rev{Task-level consistency across formats for OCRBench.}}
\begin{tabular}{lcc}
\toprule
Task & Mean Within Corr & $Z$-Consistency \\
\midrule
Non-semantic text recognition & 0.44 & 1.70 \\
Irregular text recognition & 0.25 & 0.68 \\
Key information extraction & 0.18 & 0.33 \\
Digit string recognition & 0.17 & 0.30 \\
Handwriting recognition & 0.16 & 0.25 \\
Doc-oriented VQA & 0.15 & 0.17 \\
Handwritten math expression recognition & 0.11 & -0.06 \\
Scene text-centric VQA & 0.06 & -0.32 \\
Artistic text recognition & -0.07 & -0.99 \\
Regular text recognition & -0.27 & -2.07 \\
\bottomrule
\end{tabular}
\label{tab:task_format_consistency_ocrbench}
\end{table}

\paragraph{Interpretation.}
Consistency varies substantially across tasks. Some tasks remain stable across formats, while others exhibit strong format sensitivity, with model behavior changing significantly under different interaction regimes.

This supports the interpretation in Section~\ref{sec:format} that evaluation instability is not uniform, but driven by specific task types.

\section{Formulation-Conditioned Structure}\label{app:mme_structure}

In Section~\ref{sec:format}, we showed that changing task formulation affects aggregate scores, model rankings, and instance-level correctness. Here we provide additional structural analyses showing that format also contributes to the covariance structure of model behavior.

\subsection{Setup}

We construct a model-by-task matrix over the augmented MME dataset, where each column corresponds to a category-format pair, such as OCR-Binary, OCR-MCQ, or OCR-Open-ended. Since all formats are derived from the same underlying examples, variation across columns reflects category and task formulation rather than different image content.

\subsection{Cross-Format Ranking Agreement}

Figure~\ref{fig:format_scatter} reports model-ranking agreement across formats using Pearson, Spearman, and Kendall correlations.
The figure shows that Binary and MCQ rankings are more closely aligned than either is with Open-ended evaluation. This supports the main finding that task formulation affects model ordering.
Agreement is consistently lowest between the most dissimilar formulations, Binary and Open-ended ($\tau \le 0.10$ on all three benchmarks), while the most aligned pair varies by benchmark. At the instance level, constrained formulations generally agree more with each other than with Open-ended evaluation (Table~\ref{tab:instance_agreement_app}). Formulation therefore affects both which items are solved and how models are ordered, and its effect on rankings is not predictable from the benchmark alone.

\subsection{Within- vs.\ Cross-Format Agreement}

\begin{figure}[h]
\centering
\includegraphics[width=0.9\linewidth]{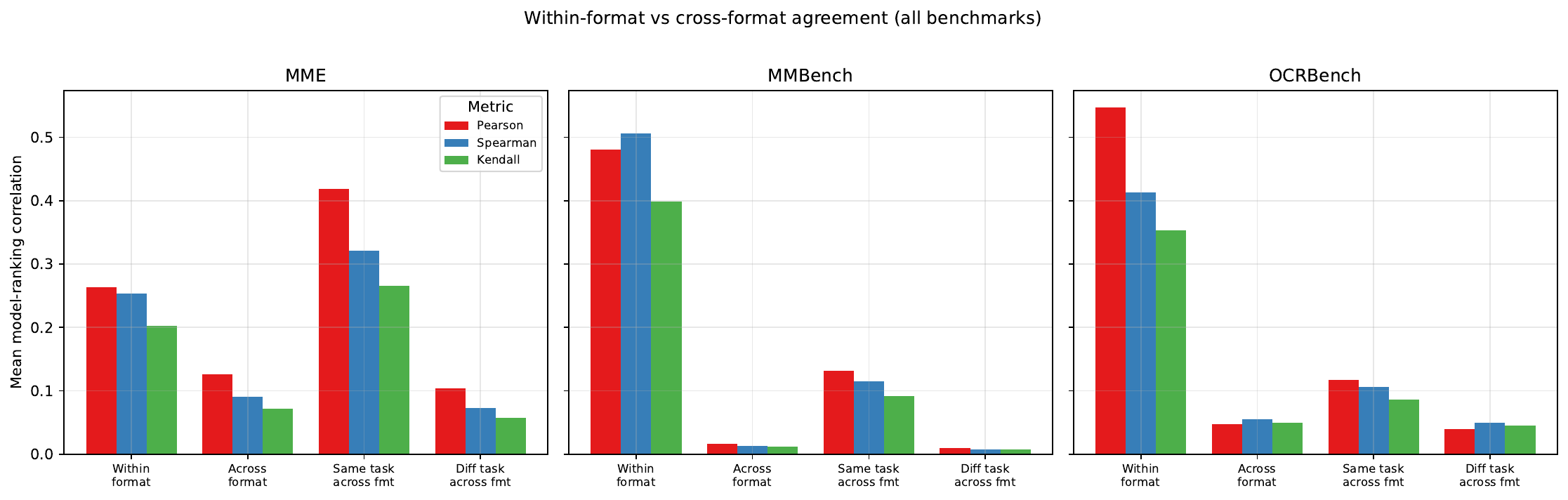}
\caption{
Mean correlation under different comparison conditions. Agreement is highest within the same format and lower across formats, even when the underlying task is fixed.
}
\label{fig:within_cross_format}
\end{figure}

Figure~\ref{fig:within_cross_format} compares agreement within formats, across formats for the same task, and across both tasks and formats.

Figure~\ref{fig:within_cross_format} shows that cross-format agreement for the same task is substantially lower than within-format agreement. This indicates that changing format can alter model behavior even without changing task content.

\subsection{Task Correlation Structure}

\begin{figure*}[h]
\centering
\includegraphics[width=\linewidth]{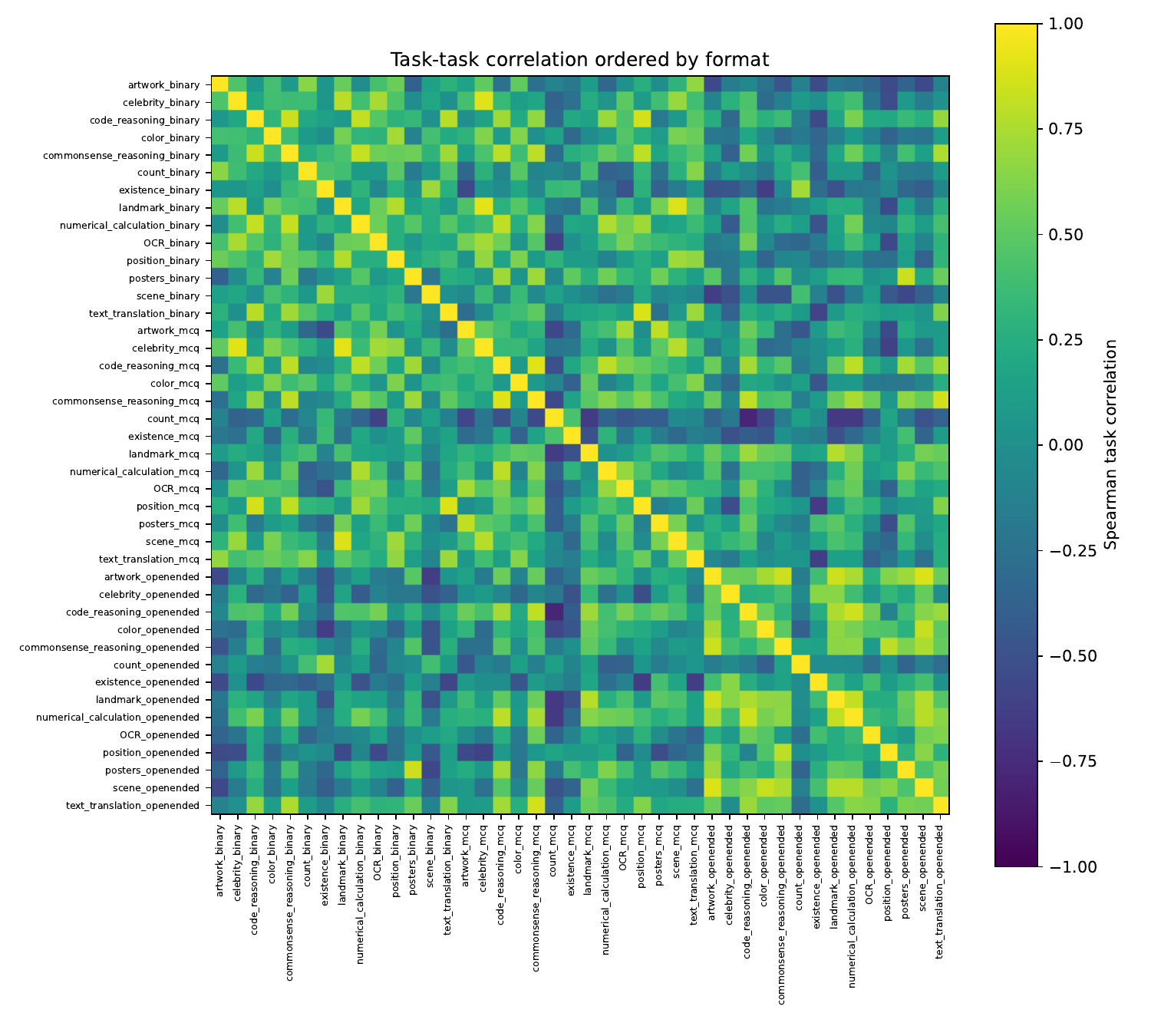}
\includegraphics[width=\linewidth]{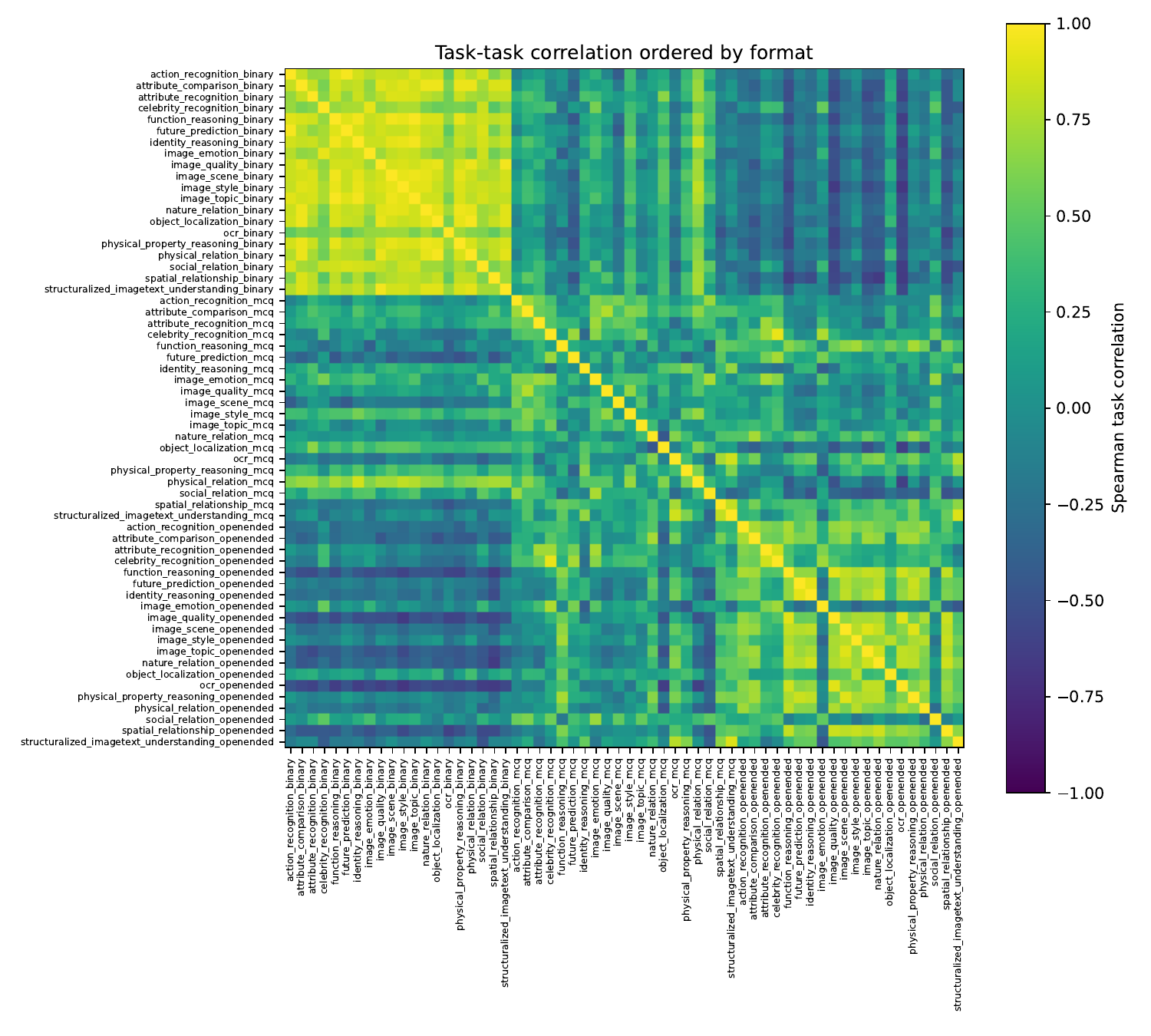}
\includegraphics[width=\linewidth]{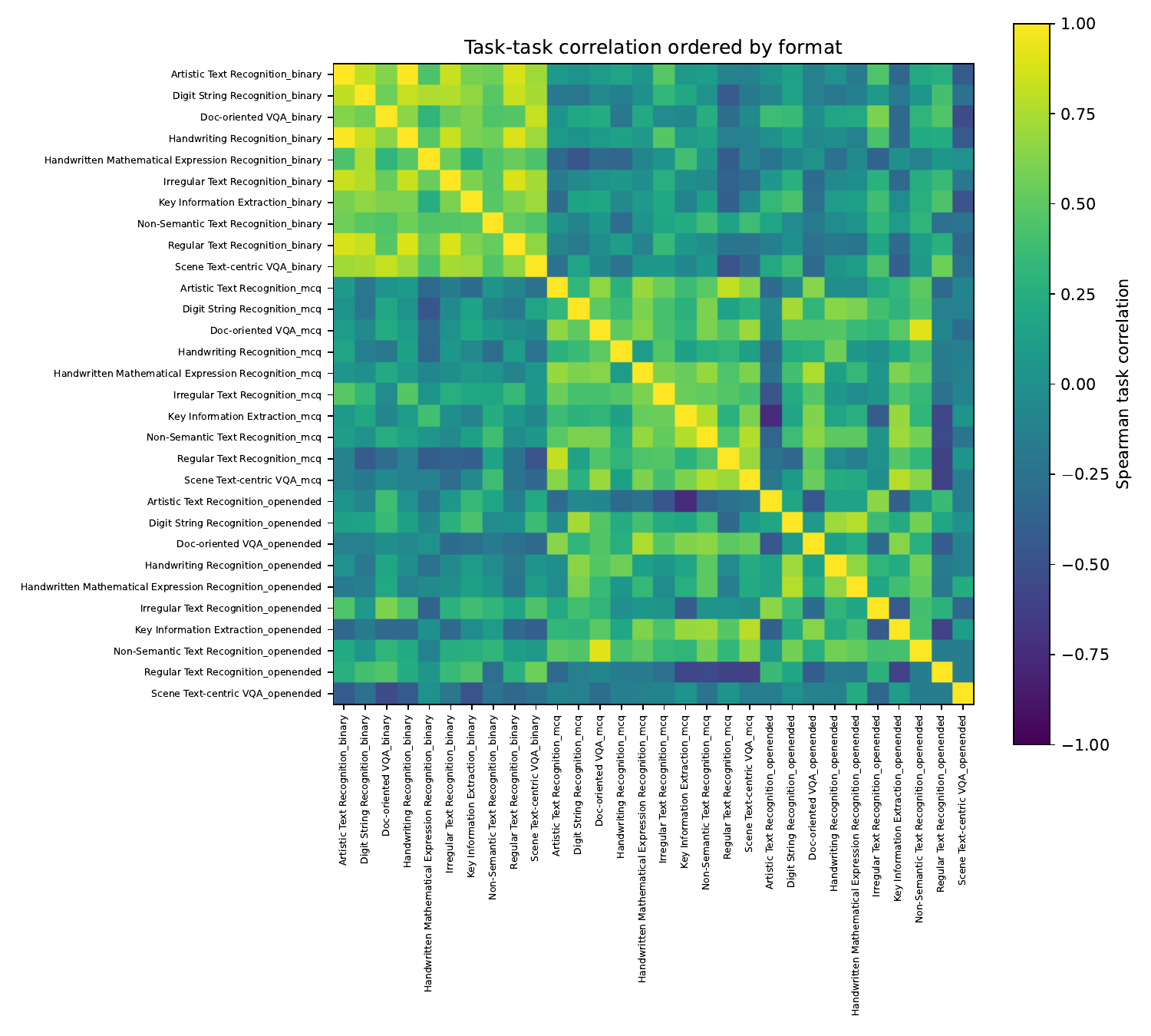}
\caption{
Task-task correlation matrix ordered by format. Partial block structure is visible, especially for open-ended evaluation.
}
\label{fig:task_corr_format}
\end{figure*}

Figure~\ref{fig:task_corr_format} shows the task-task correlation matrix ordered by format.

Figure~\ref{fig:task_corr_format} shows partial grouping by task formulation. Open-ended variants display distinct correlation patterns relative to constrained formats, suggesting that format contributes to the latent structure of model behavior.

\subsection{Factor Stability and Base Task Structure}

\begin{figure}[h]
\centering
\includegraphics[width=0.55\linewidth]{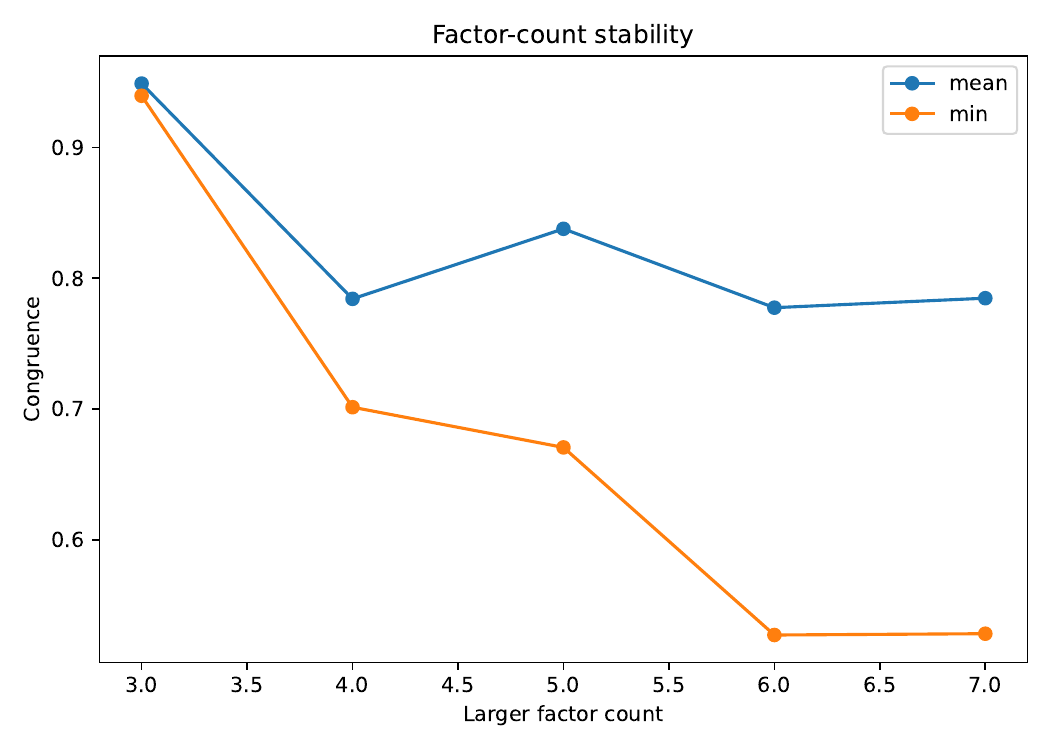}
\caption{
Factor congruence across different numbers of factors. The structure is moderately stable across dimensionalities.
}
\label{fig:factor_stability}
\end{figure}

Figure~\ref{fig:factor_stability} reports factor congruence across different numbers of factors.

\begin{figure}[h]
\centering
\includegraphics[width=\linewidth]{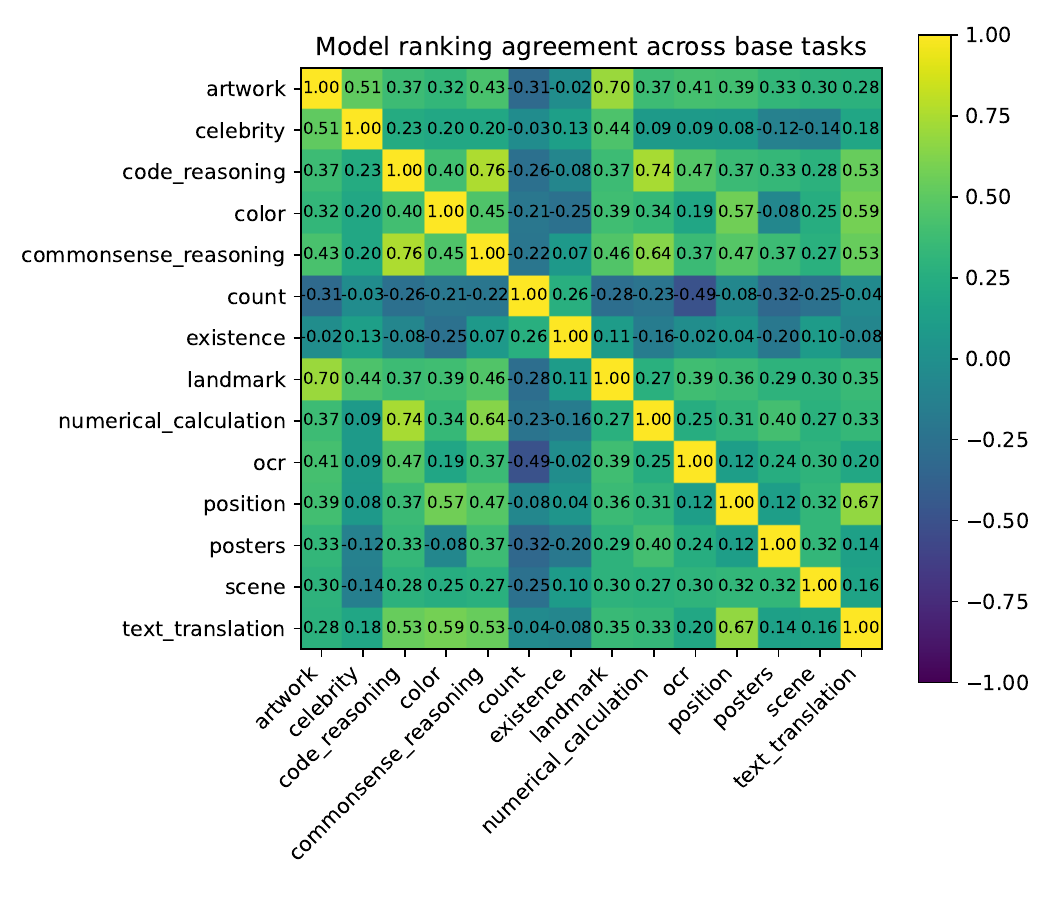}
\includegraphics[width=\linewidth]{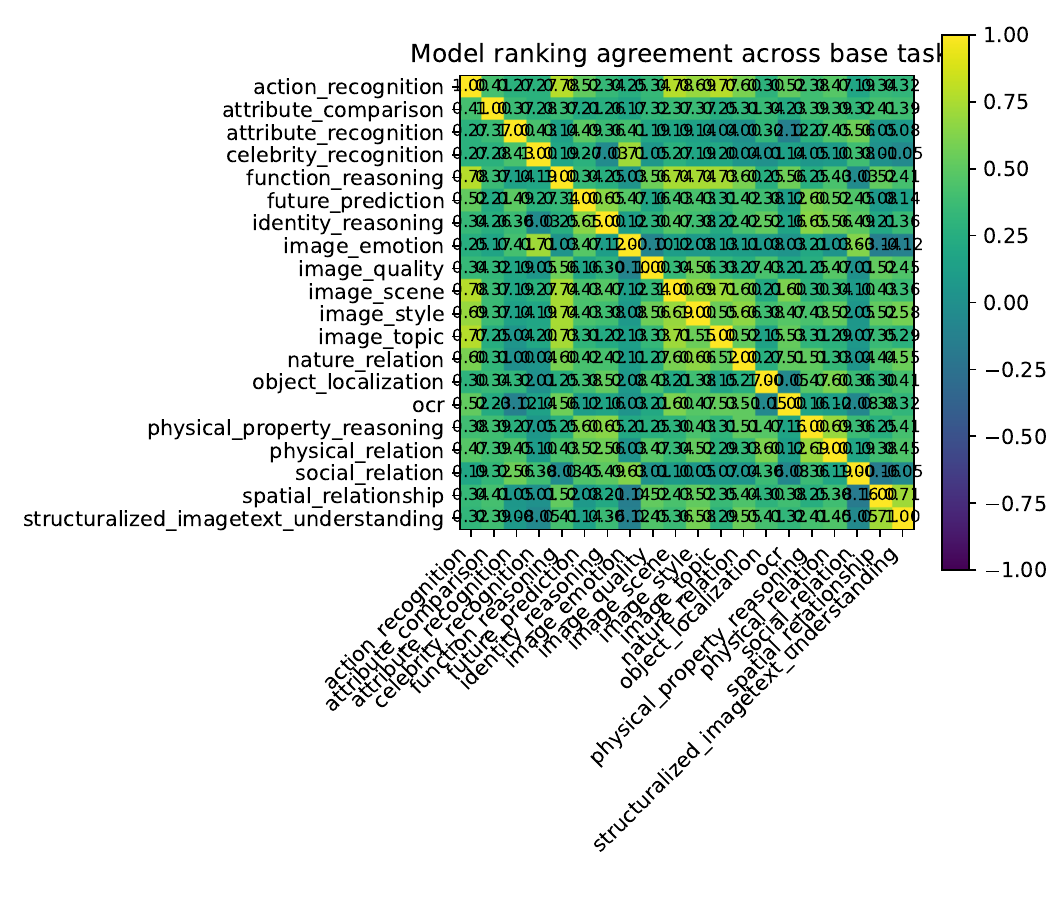}
\includegraphics[width=\linewidth]{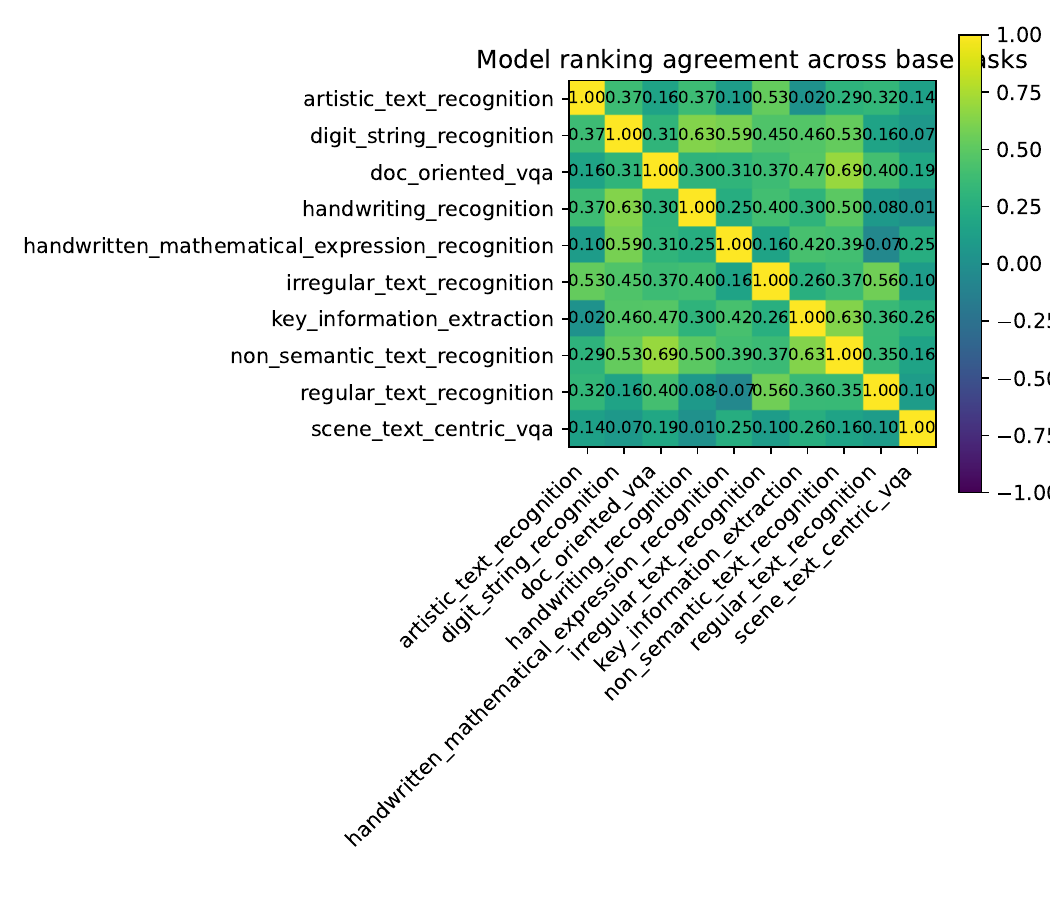}
\caption{
Model ranking agreement across base tasks, ignoring format. Agreement varies substantially, indicating heterogeneous task structure even before accounting for format variation.
}
\label{fig:base_task_corr}
\end{figure}

Figure~\ref{fig:base_task_corr} shows model-ranking agreement across base tasks after ignoring format.

Figures~\ref{fig:factor_stability} and~\ref{fig:base_task_corr} show that the augmented MME structure is not explained by format alone. Task/category structure also contributes. This supports the interpretation that format is one important source of evaluation variability, rather than the sole cause.

\paragraph{Summary.}
The augmented MME analysis shows that task formulation contributes to the structure of model behavior: ranking agreement is lowest between the most dissimilar formulations, and cross-format agreement for the same task is lower than within-format agreement (Figure~\ref{fig:within_cross_format}). This provides structural support for the controlled findings in Section~\ref{sec:format}.

\subsection{\rev{Summary Across Benchmarks and Model $\times$ Formulation Interaction}}\label{app:interaction}

\rev{Across all three benchmarks, pairs of tasks evaluated in the same formulation agree more than pairs evaluated in different formulations (mean Kendall's $\tau$ of $0.20$ vs.\ $0.07$ on MME, $0.40$ vs.\ $0.01$ on MMBench, and $0.35$ vs.\ $0.05$ on OCRBench). On MMBench and OCRBench, the same task evaluated in two formulations agrees less ($\tau=0.09$) than different tasks evaluated in the same formulation.}

\rev{If formulations only changed item difficulty, a 2PL model with a shared ability per model and formulation-specific item difficulty ($\theta_m$, $b_{i,f}$) would explain the responses as well as a model that also allows a separate ability per formulation ($\theta_{m,f}$). We compare the two on held-out responses using 5-fold cross-validation (80/20 split of responses). As a control, we fit the second model with the formulation labels shuffled within each model, which keeps the number of parameters but removes the formulation structure. Table~\ref{tab:interaction} shows that formulation-specific ability improves the held-out log-likelihood on every fold of every benchmark, while the shuffled control does not. The largest gains come from the models with the largest rank changes across formulations: on MME, InternVL3.5-38B, InternVL3.5-30B-A3B, Claude 4 Sonnet, and GPT-5.4-mini together account for $63\%$ of the gain.}

\begin{table}[h]
\centering
\small
\setlength{\tabcolsep}{4pt}
\caption{\rev{Held-out log-likelihood per response (5-fold cross-validation, all three formulations).}}
\label{tab:interaction}
\begin{tabular}{lccccc}
\toprule
Benchmark & Shared $\theta_m$ & $\theta_{m,f}$ & Gain & Rel.\ log-loss reduction & Shuffled control \\
\midrule
MME      & $-0.345$ & $-0.329$ & $+0.016$ & $4.6\%$ & $-0.0007$ \\
MMBench  & $-0.455$ & $-0.439$ & $+0.016$ & $3.6\%$ & $-0.0001$ \\
OCRBench & $-0.411$ & $-0.400$ & $+0.011$ & $2.7\%$ & $-0.0003$ \\
\bottomrule
\end{tabular}
\end{table}

\section{Item Response Theory for Subset Selection}\label{app:irt}

We use Item Response Theory (IRT)~\citep{baker_irt,lord1980applications} as a principled framework for selecting informative evaluation items.

In the standard 2PL IRT model, the probability that model $m$ correctly answers item $i$ is:
\[
P(c_{m,i}=1)=\sigma(a_i(\theta_m-b_i)),
\]
where $\theta_m$ is model ability, $b_i$ is item difficulty, and $a_i$ is the discrimination parameter.

\paragraph{Standard IRT selection.}
Standard IRT assumes a single evaluation regime and estimates one difficulty parameter per item. This captures dominant average structure but does not model formulation-dependent variation.

\paragraph{Formulation-aware IRT.}
To account for task formulation, we allow item difficulty to vary across formulations:
\[
P(c_{m,i}^{(f)}=1)=\sigma(a_i(\theta_m-b_{i,f})),
\]
where $f$ indexes formulation type. This allows the same underlying item to have different effective difficulty under Binary, MCQ, and Open-ended formulations.

This formulation captures the empirical observation in Section~\ref{sec:format}: the same image and semantic goal may be easy under one formulation and difficult under another.

\paragraph{Selection.} For each item and formulation, Fisher information is $I_{i,f}(\theta)=a_i^2\,P_{i,f}(\theta)\,(1-P_{i,f}(\theta))$. We score each item by $\bar{I}_i=\frac{1}{|\mathcal{F}|\,|\mathcal{M}|}\sum_{f}\sum_{m} I_{i,f}(\hat{\theta}_m)$ and select the top-$k$ items. Informative items therefore combine high discrimination with difficulty near the abilities of the evaluated models.

\paragraph{Comparison to standard IRT.}

\begin{figure}[h]
\centering
\includegraphics[width=0.85\linewidth]{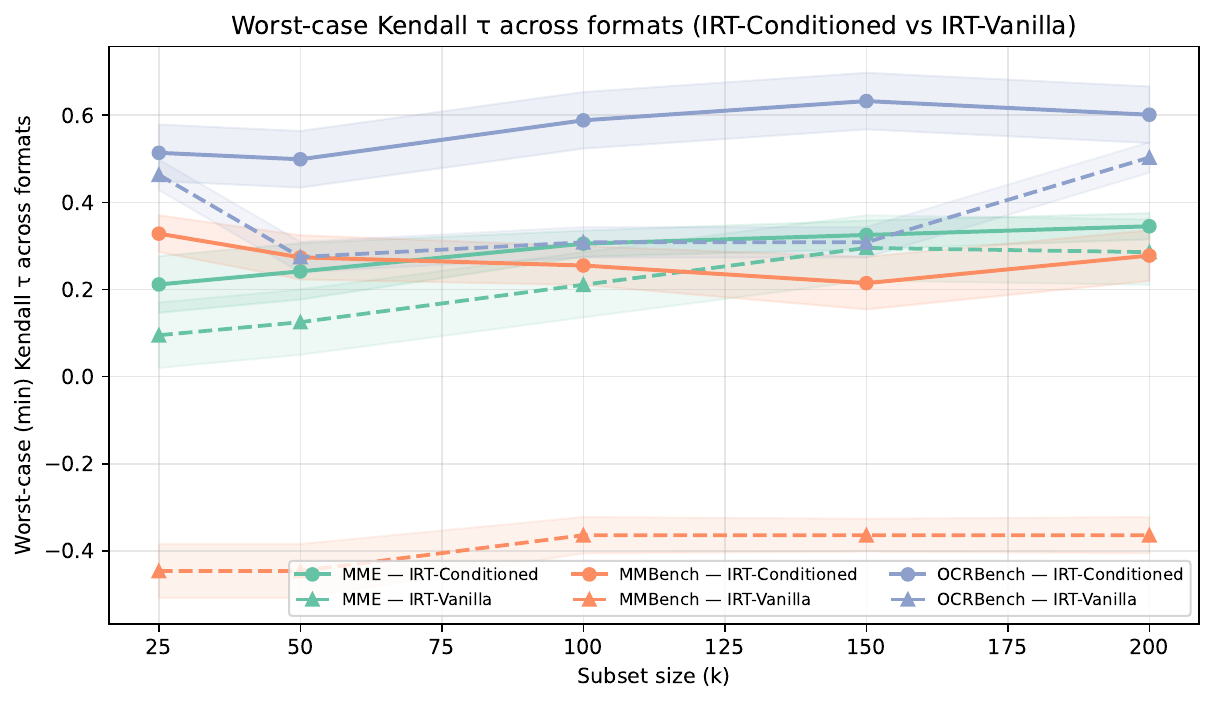}
\caption{
Worst-case Kendall $\tau_{\min}$ across formulations for standard IRT and formulation-aware IRT across MME, MMBench, and OCRBench.
}
\label{fig:standart_vs_conditioned_irt}
\end{figure}

Figure~\ref{fig:standart_vs_conditioned_irt} compares standard and formulation-aware IRT across the three benchmarks. Formulation-aware IRT consistently improves worst-case ranking fidelity. The improvement is especially pronounced in benchmarks where standard IRT selects subsets that preserve average rankings but reverse under a specific formulation.

\paragraph{Interpretation.}
Standard IRT captures average item informativeness but ignores evaluation variability induced by task formulation. Formulation-aware IRT explicitly models this variability, producing subsets that better preserve robustness under formulation shifts.

\paragraph{Generalization to held-out models.} 
To test whether selected subsets transfer to models not used for selection, we partition the models into five folds of three; the remaining model is always in the training set. 
In each fold, IRT parameters are estimated and the subset is selected using the 13 training models only. All 16 models are then ranked by their accuracy on the selected subset.

For each held-out model $m$, we compute the \emph{rank error} $|r_m^{\text{full}} - r_m^{\text{sub}}|$, where $r_m^{\text{full}}$ is its rank among all 16 models on the full data and $r_m^{\text{sub}}$ is its rank on the subset. For example, a model ranked 4th on the full data and 5th on the subset has rank error 1. We average over the 15 held-out cases (5 folds $\times$ 3 models).

We compare this against two references. First, the rank error of the \emph{training} models, which reflects how accurately the subset ranks models even when they were used for selection; since the subset is much smaller than the full data and some models have nearly identical scores, this error is not zero. Second, the expected error under random placement: a model assigned a uniformly random rank among $n$ models deviates from its true rank by $(n^2-1)/(3n)$ positions on average, which is $5.3$ for $n{=}16$. Held-out error close to training error indicates that the subset generalizes to unseen models.

\subsection{\rev{Comparison with Other Selection Strategies}}\label{app:baselines}

\rev{We compare formulation-aware selection with random selection, random selection grouped by category, standard IRT (one difficulty per item, as in the IRT-based selection of tinyBenchmarks), and anchor points obtained by $k$-means clustering of the IRT item parameters. Table~\ref{tab:pools} gives the pool sizes. Joint, standard, random, grouped, and anchor subsets of $k$ items cost $k$ calls per model. Union subsets cost up to $3k$, and we therefore compare them at matched or lower cost. Randomized methods are averaged over $100$ draws and IRT-based methods over $5$ cross-validation folds.}

\begin{table}[h]
\centering
\small
\caption{\rev{Item pools and the share of items selected at each budget.}}
\label{tab:pools}
\begin{tabular}{lcccccc}
\toprule
Benchmark & Native format & Items & $k=25$ & $k=50$ & $k=100$ & $k=200$ \\
\midrule
MME      & Binary     & 1{,}187 & 2.1\% & 4.2\% & 8.4\% & 16.8\% \\
MMBench  & MCQ        & 4{,}329 & 0.6\% & 1.2\% & 2.3\% & 4.6\% \\
OCRBench & Open-ended & 1{,}000 & 2.5\% & 5.0\% & 10.0\% & 20.0\% \\
\bottomrule
\end{tabular}
\end{table}

\begin{table}[h]
\centering
\scriptsize
\caption{\rev{Overall $\tau$ / worst-case $\tau_{\min}$ for each strategy, by number of model calls.}}
\label{tab:baselines}
\begin{tabular}{llccc}
\toprule
Calls & Method & MME & MMBench & OCRBench \\
\midrule
100 & Random            & $0.34$ / $0.04$ & $0.40$ / $0.15$ & $0.60$ / $0.07$ \\
100 & Grouped random & $0.34$ / $0.05$ & $0.39$ / $0.14$ & $0.61$ / $0.07$ \\
100 & Anchor points     & $0.45$ / $0.05$ & $0.49$ / $0.21$ & $0.55$ / $0.04$ \\
100 & Standard IRT      & $0.65$ / $0.21$ & $0.17$ / $-0.36$ & $0.57$ / $0.31$ \\
100 & Form.-aware joint & $0.77$ / $0.31$ & $0.80$ / $0.26$ & $0.80$ / $0.59$ \\
75  & Form.-aware union ($k=25$)  & $0.70$ / $0.59$ & $0.76$ / $0.56$ & $0.73$ / $0.59$ \\
150 & Form.-aware union ($k=50$)  & $0.75$ / $0.67$ & $0.81$ / $0.57$ & $0.77$ / $0.63$ \\
300 & Form.-aware union ($k=100$) & $0.77$ / $0.66$ & $0.80$ / $0.55$ & $0.80$ / $0.64$ \\
\bottomrule
\end{tabular}
\end{table}

\begin{figure}[h]
\centering
\includegraphics[width=\linewidth]{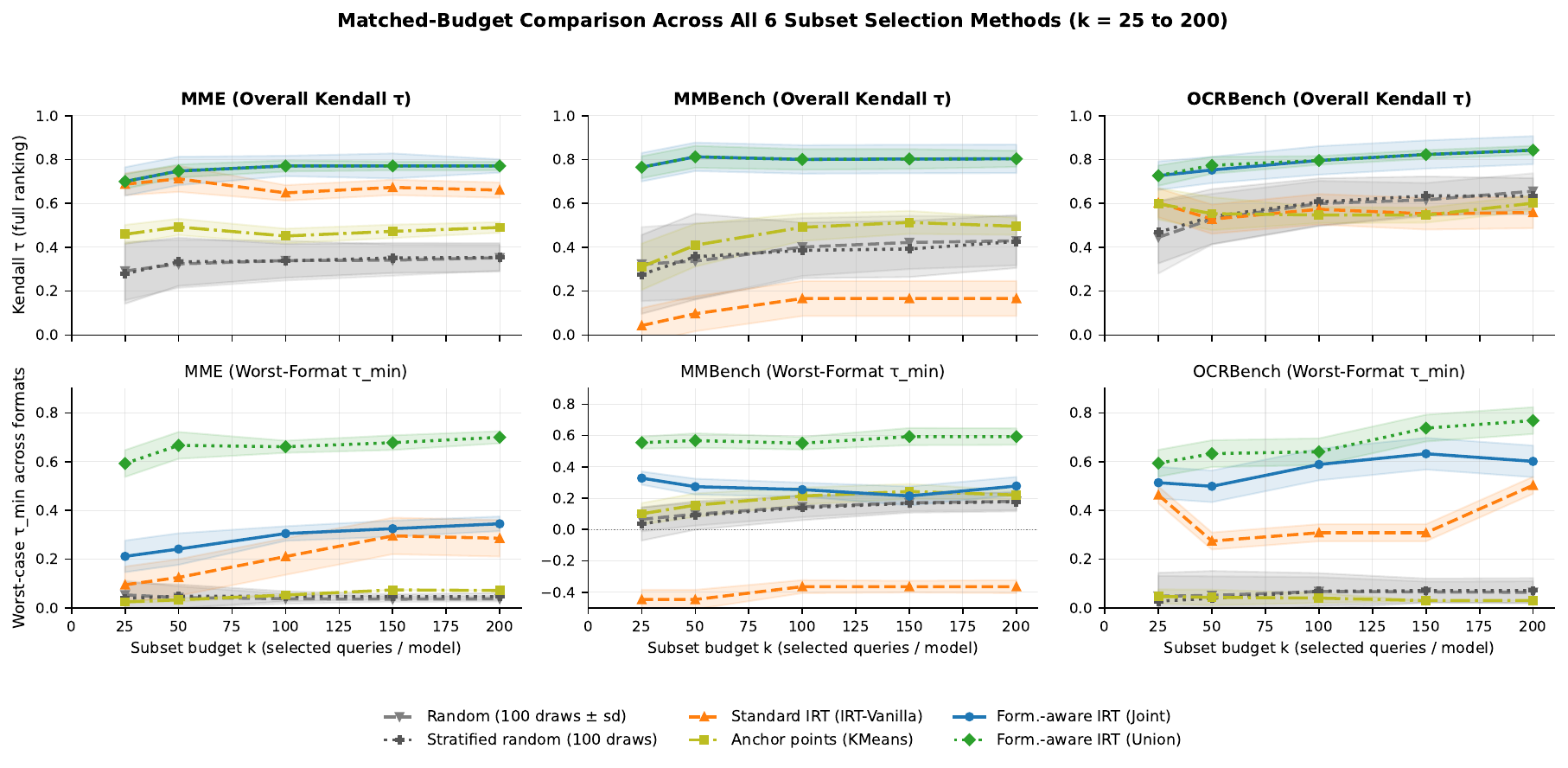}
\caption{\rev{Overall $\tau$ (top) and worst-case $\tau_{\min}$ (bottom) for all selection strategies across subset sizes.}}
\label{fig:baselines}
\end{figure}

\rev{Formulation-aware selection targets the ranking of models. Because it favors informative items, the raw accuracy on the subset is a biased estimate of the full-pool accuracy (mean absolute error $0.26$ at $k=100$, compared with $0.14$ for random subsets). Estimating absolute scores, as done by the IRT-based estimators of tinyBenchmarks \citep{polo2024tinybenchmarks}, is a different objective.}

\subsection{\rev{Calibration Cost and Held-out Models}}\label{app:calibration}

\begin{figure}[h]
\centering
\includegraphics[width=\linewidth]{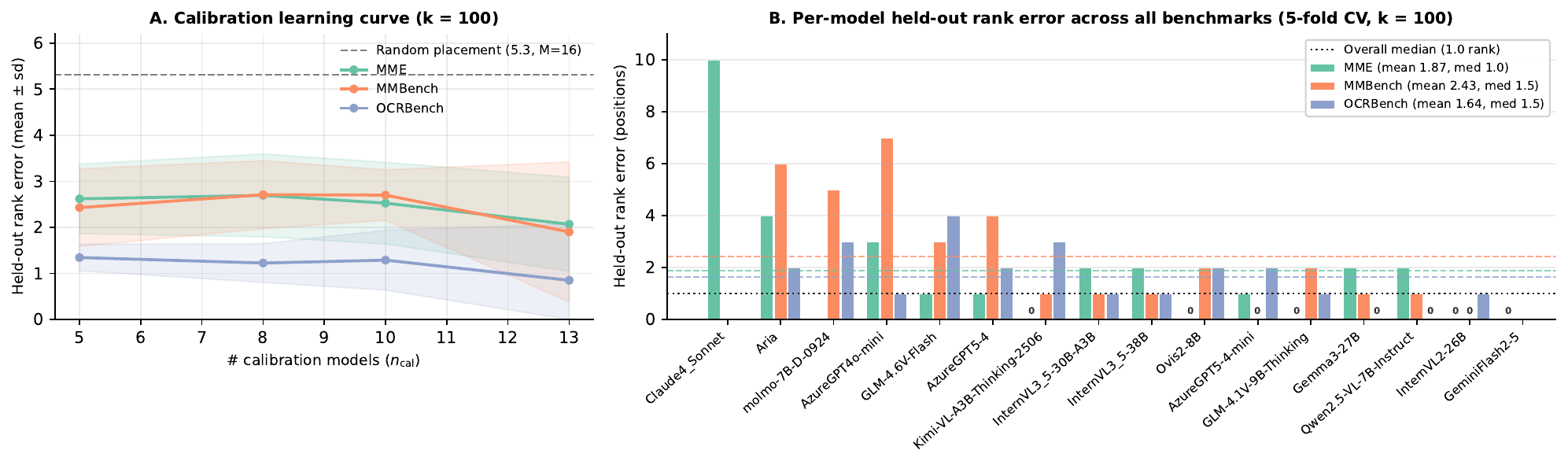}
\caption{\rev{Left: held-out rank error vs.\ number of calibration models. Right: rank error of each held-out model at $k=100$.}}
\label{fig:calibration}
\end{figure}

\rev{Fitting the IRT model ($3{,}000$ optimization steps) takes $1.5$, $4.6$, and $1.0$ seconds on MME, MMBench, and OCRBench on a laptop CPU (Apple M4 Pro), and selecting subsets for all budgets takes less than $5$ ms. The one-time cost is the full evaluation of the reference models. Figure~\ref{fig:calibration} shows the held-out rank error as a function of the number of calibration models, and for every held-out model (where the median is $1.0$ position and the largest error is for Claude 4 Sonnet on MME).}

\section{Subset Size vs.\ Evaluation Metrics} \label{app:subset_size_full}

This section provides additional analysis of how subset size affects ranking and score fidelity.

\begin{figure}[h]
\centering
\includegraphics[width=0.85\linewidth]{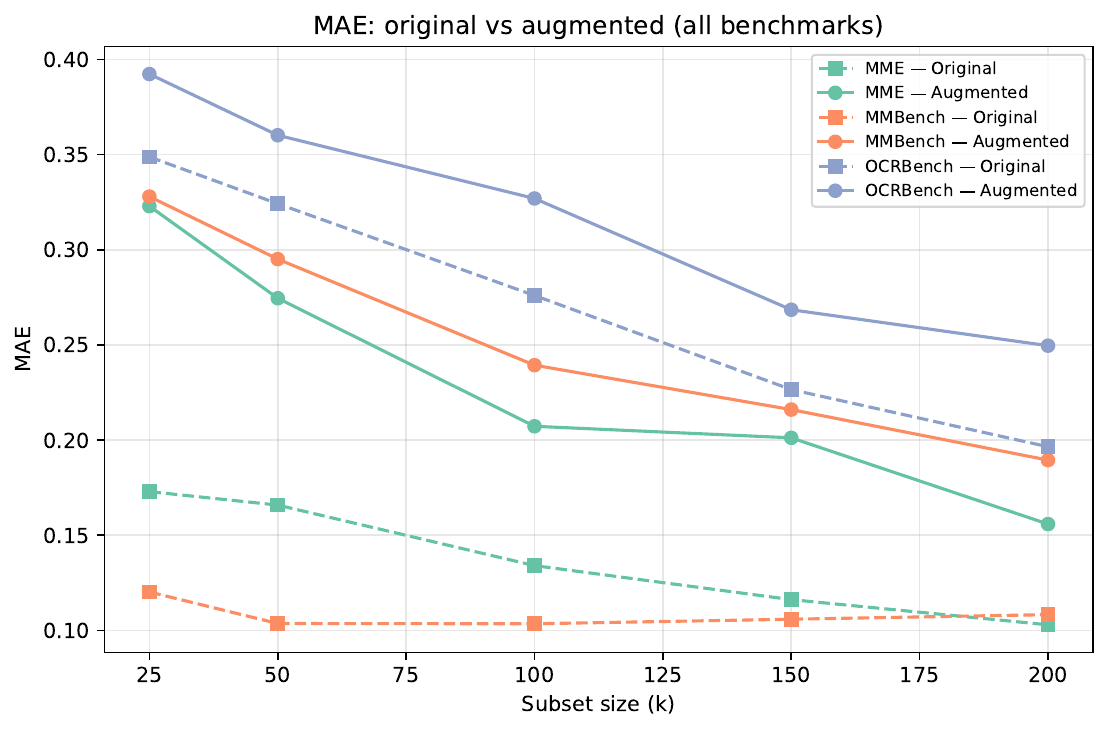}
\caption{
Score fidelity (MAE) as a function of subset size for original and formulation-augmented benchmarks across MME, MMBench, and OCRBench.
}
\label{fig:subset_mae}
\end{figure}

Figure~\ref{fig:subset_mae} shows that score fidelity improves gradually with subset size across all three benchmarks. In contrast to ranking fidelity, which saturates quickly, accurate estimation of absolute performance requires substantially more samples.

The formulation-augmented benchmarks generally exhibit higher MAE than the original benchmarks, reflecting the additional variability introduced by evaluating multiple task formulations.

\paragraph{Interpretation.}
Ranking structure is often determined by large relative differences between models and can therefore be recovered with relatively few informative items. Absolute score estimation depends on finer-grained variation across many examples and formulations, making it more sample-intensive.

\section{Category-Level Subset Diagnostics}\label{app:category_subset}

This section analyzes how subset selection interacts with semantic task categories.

\subsection{Category Bias Across Benchmarks}

\begin{figure}[h]
\centering
\includegraphics[width=0.85\linewidth]{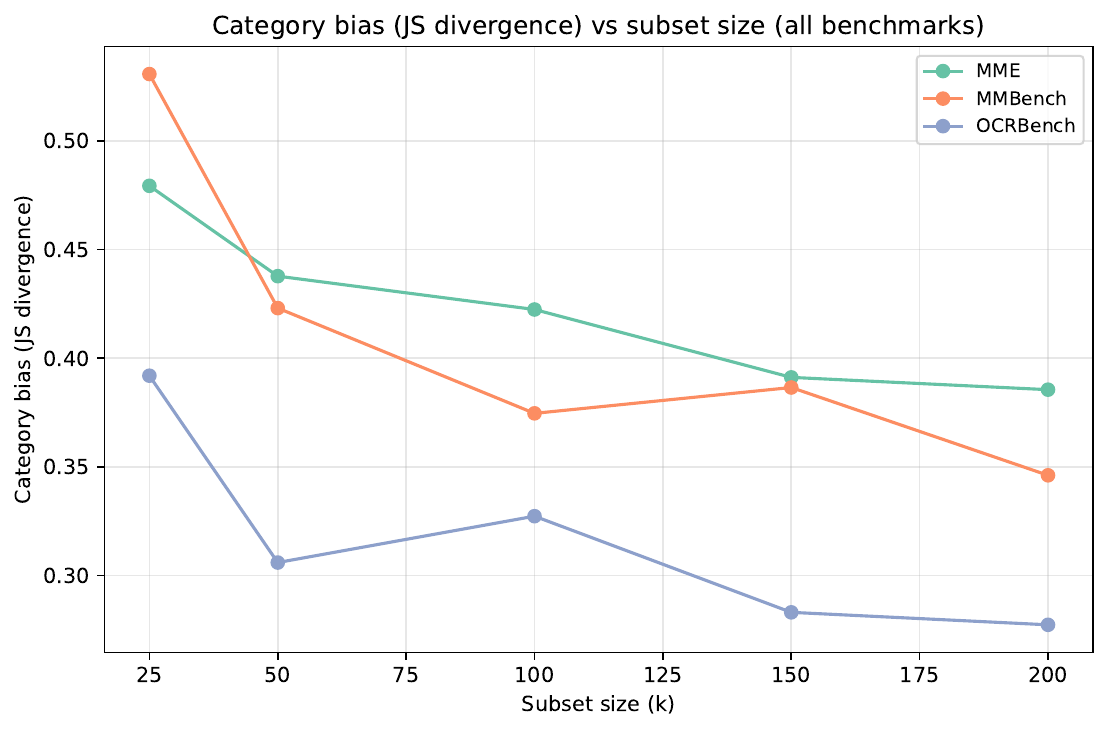}
\caption{
JS divergence between the category distribution of selected subsets and the full benchmark distribution as a function of subset size.
}
\label{fig:category_js}
\end{figure}

Figure~\ref{fig:category_js} shows that selected subsets do not necessarily preserve the category distribution of the full benchmark. Category bias decreases with subset size but remains nonzero across benchmarks.

This indicates that IRT-based selection prioritizes discriminative items rather than semantic representativeness.

\subsection{MME Category Diagnostics}

\begin{figure}[h]
\centering
\includegraphics[width=\linewidth]{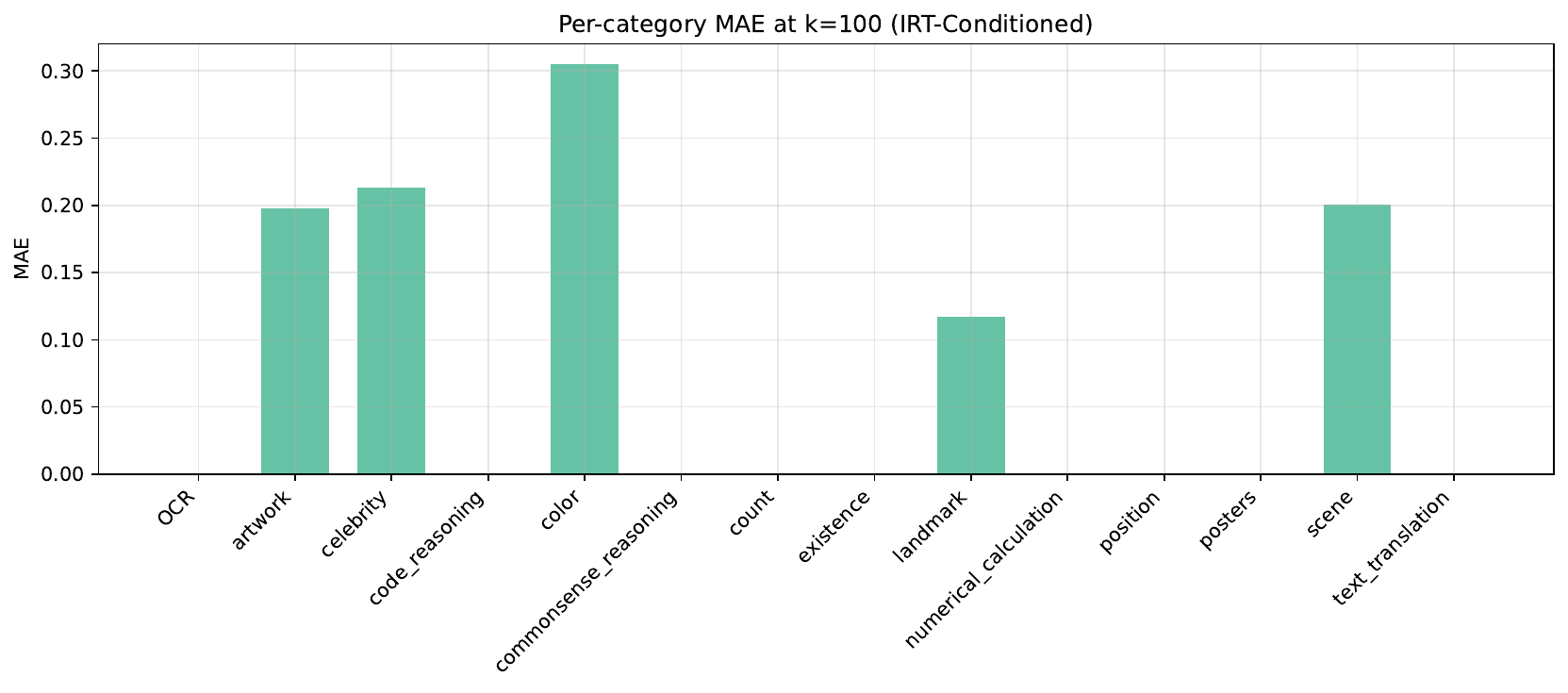}
\caption{
Per-category MAE at $k=100$ for MME using formulation-aware IRT.
}
\label{fig:per_category_mme}
\end{figure}

\begin{figure}[h]
\centering
\includegraphics[width=\linewidth]{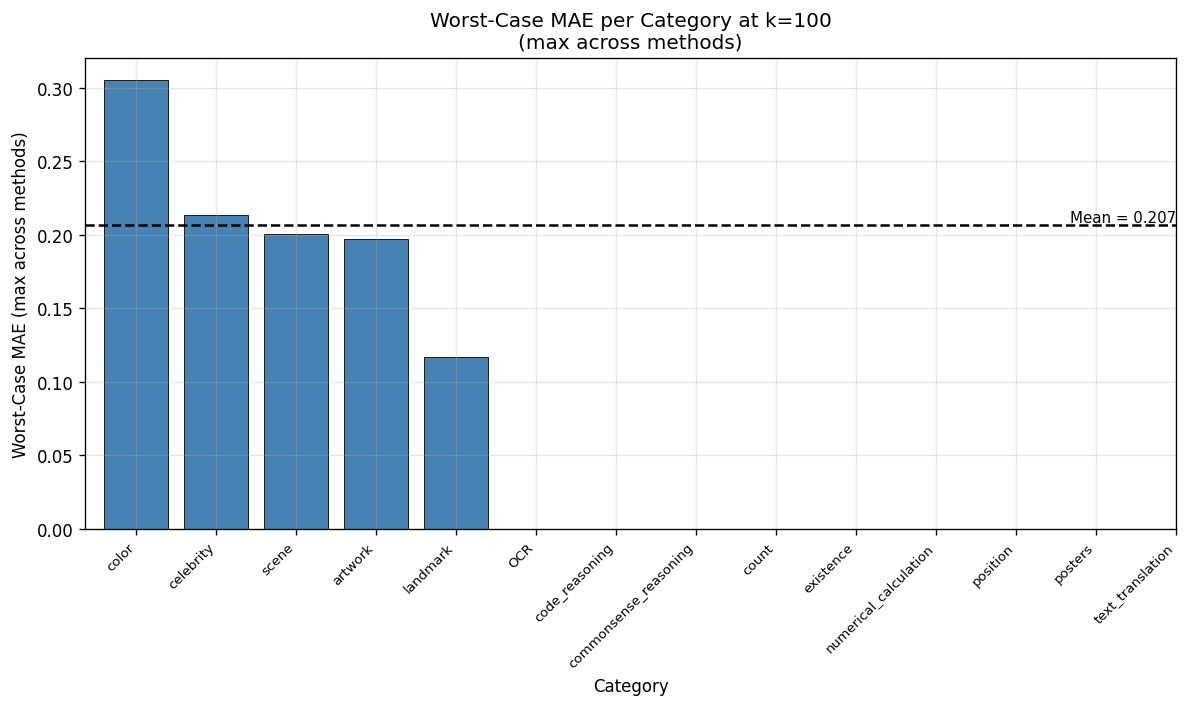}
\caption{
Worst-case category MAE at $k=100$ for MME.
}
\label{fig:mae_worst_mme}
\end{figure}

\begin{figure}[h]
\centering
\includegraphics[width=\linewidth]{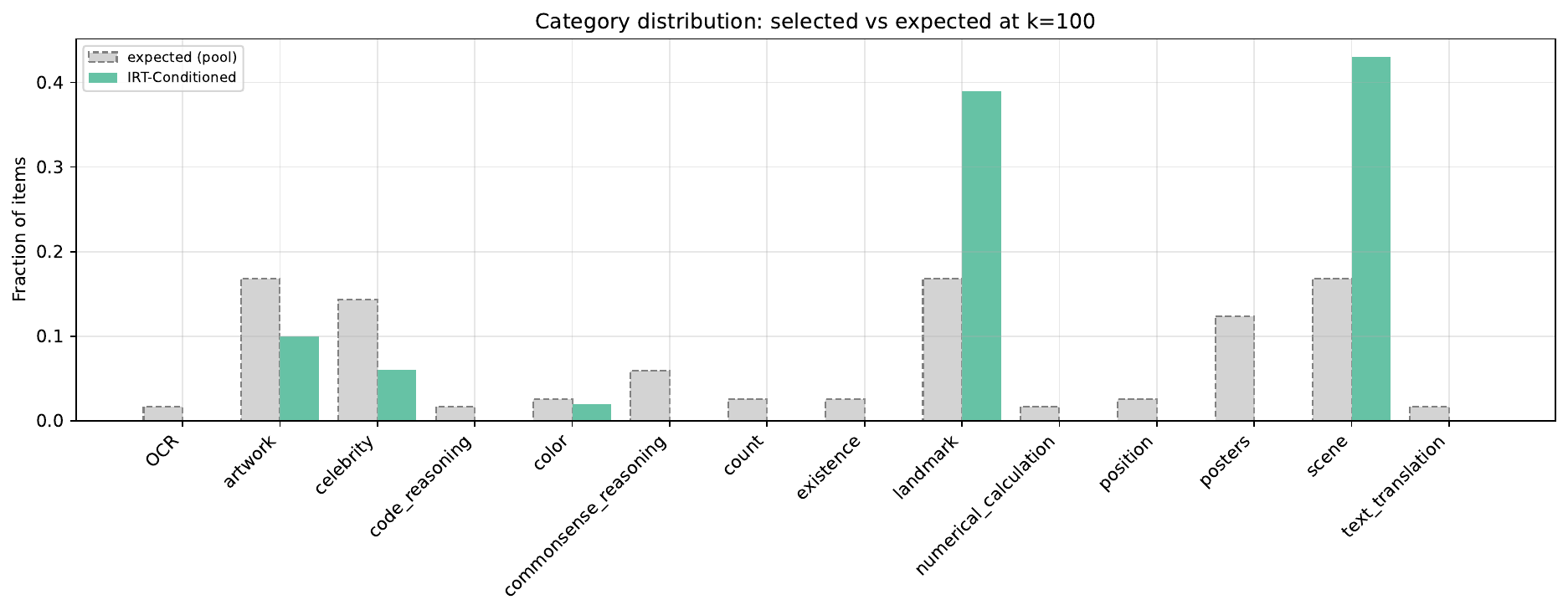}
\caption{
Category distribution of selected MME subset compared to the full benchmark distribution at $k=100$.
}
\label{fig:category_dist_mme}
\end{figure}

Figures~\ref{fig:per_category_mme}-\ref{fig:category_dist_mme} show that selected subsets may be highly concentrated in a small number of categories. However, high category representation does not necessarily imply lower error, and underrepresented categories do not always exhibit the largest MAE.

\subsection{MMBench Category Diagnostics}

\begin{figure}[h]
\centering
\includegraphics[width=\linewidth]{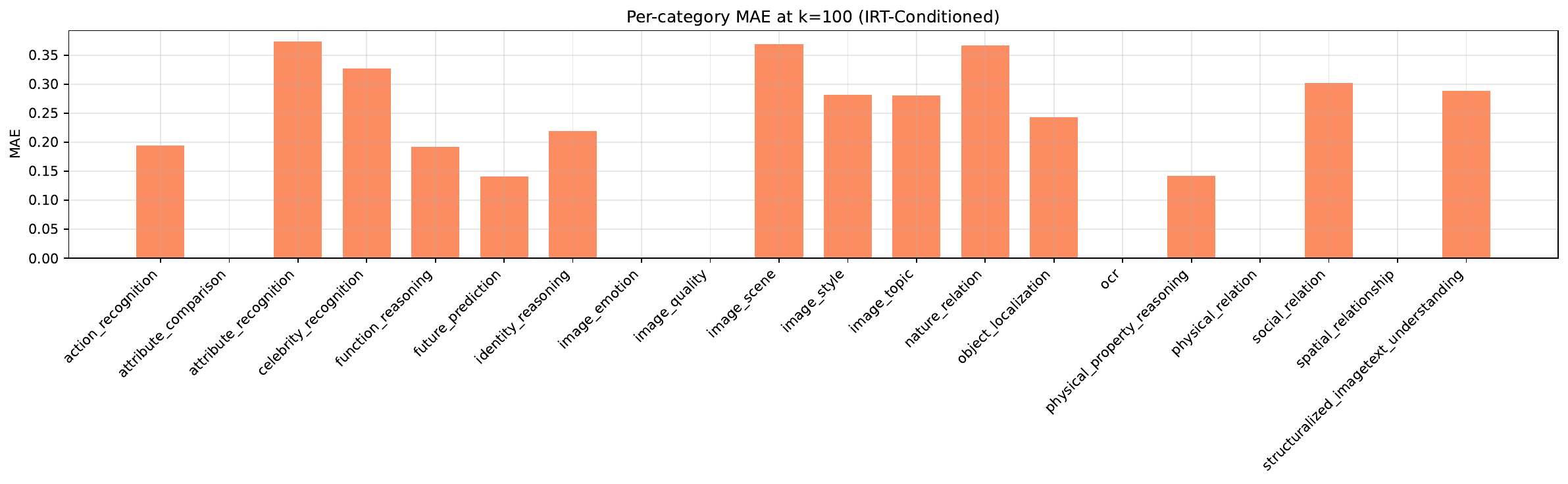}
\caption{
Per-category MAE at $k=100$ for MMBench using formulation-aware IRT.
}
\label{fig:per_category_mmbench}
\end{figure}

\begin{figure}[h]
\centering
\includegraphics[width=\linewidth]{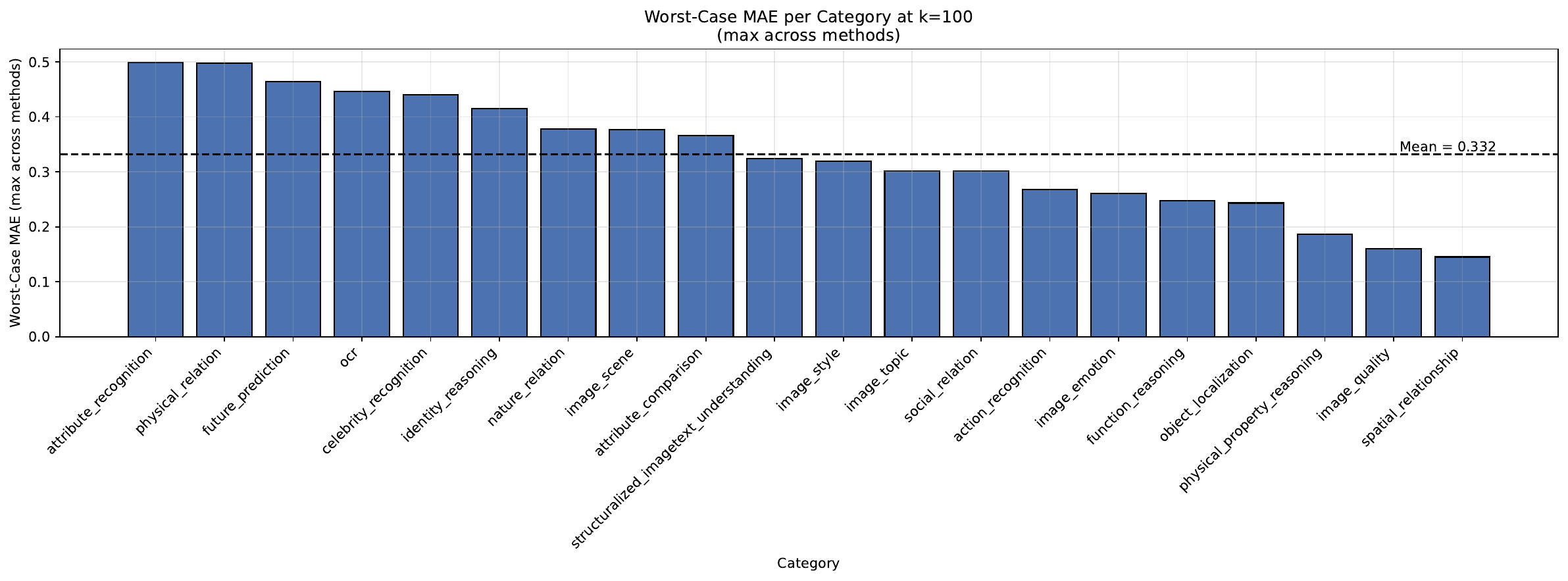}
\caption{
Worst-case category MAE at $k=100$ for MMBench.
}
\label{fig:mmbench_worst_mme}
\end{figure}

\begin{figure}[h]
\centering
\includegraphics[width=\linewidth]{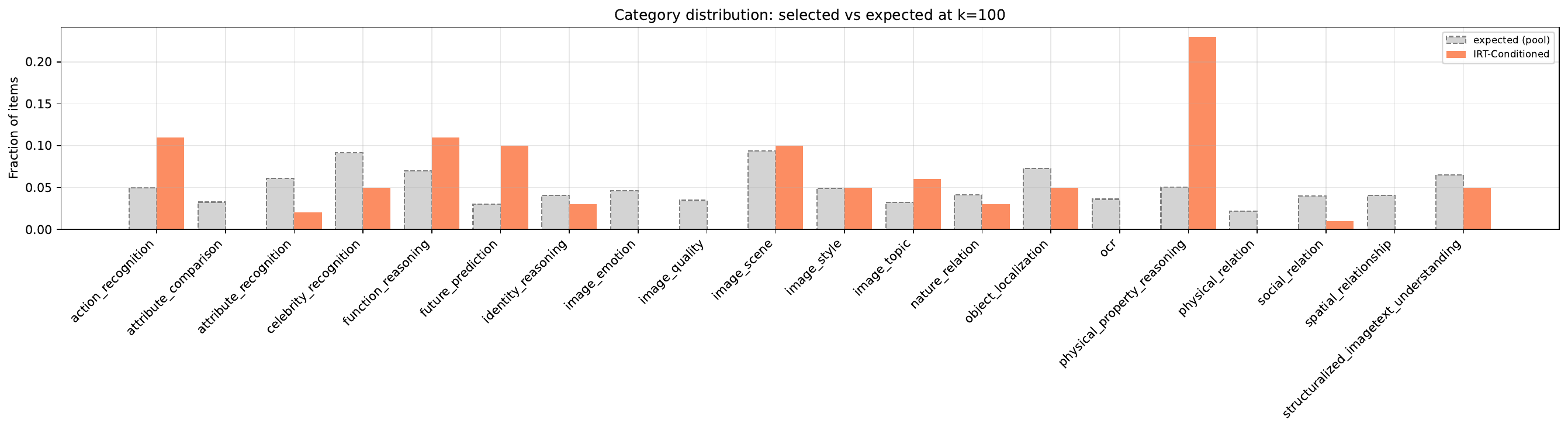}
\caption{
Category distribution of selected MMBench subset compared to the full benchmark distribution at $k=100$.
}
\label{fig:category_dist_mmbench}
\end{figure}

Figures~\ref{fig:per_category_mmbench}-\ref{fig:category_dist_mmbench} show that formulation-aware selection again produces category-skewed subsets. The selected distribution emphasizes categories that are informative for distinguishing models, rather than matching the full benchmark distribution.

\subsection{OCRBench Category Diagnostics}

\begin{figure}[h]
\centering
\includegraphics[width=\linewidth]{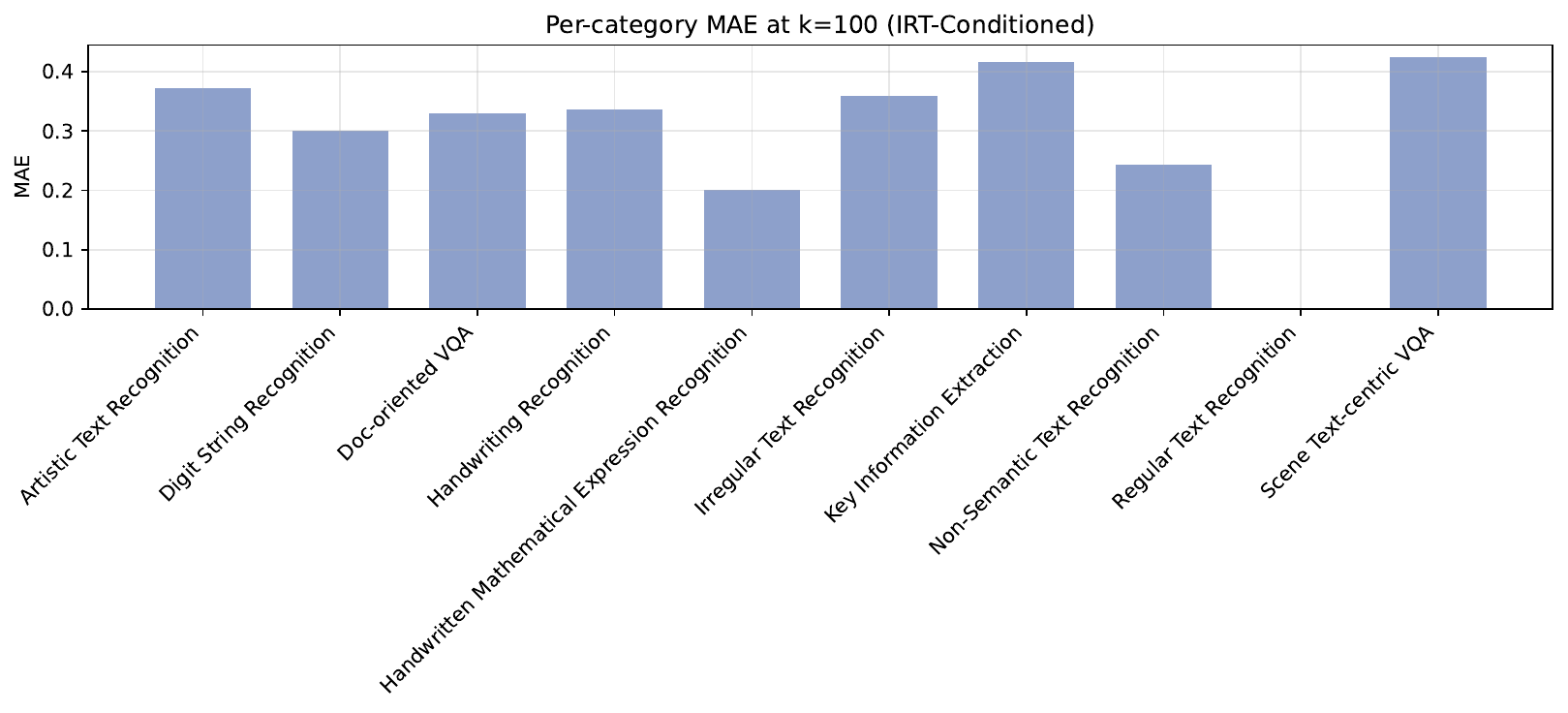}
\caption{
Per-category MAE at $k=100$ for OCRBench using formulation-aware IRT.
}
\label{fig:per_category_ocrbench}
\end{figure}

\begin{figure}[h]
\centering
\includegraphics[width=\linewidth]{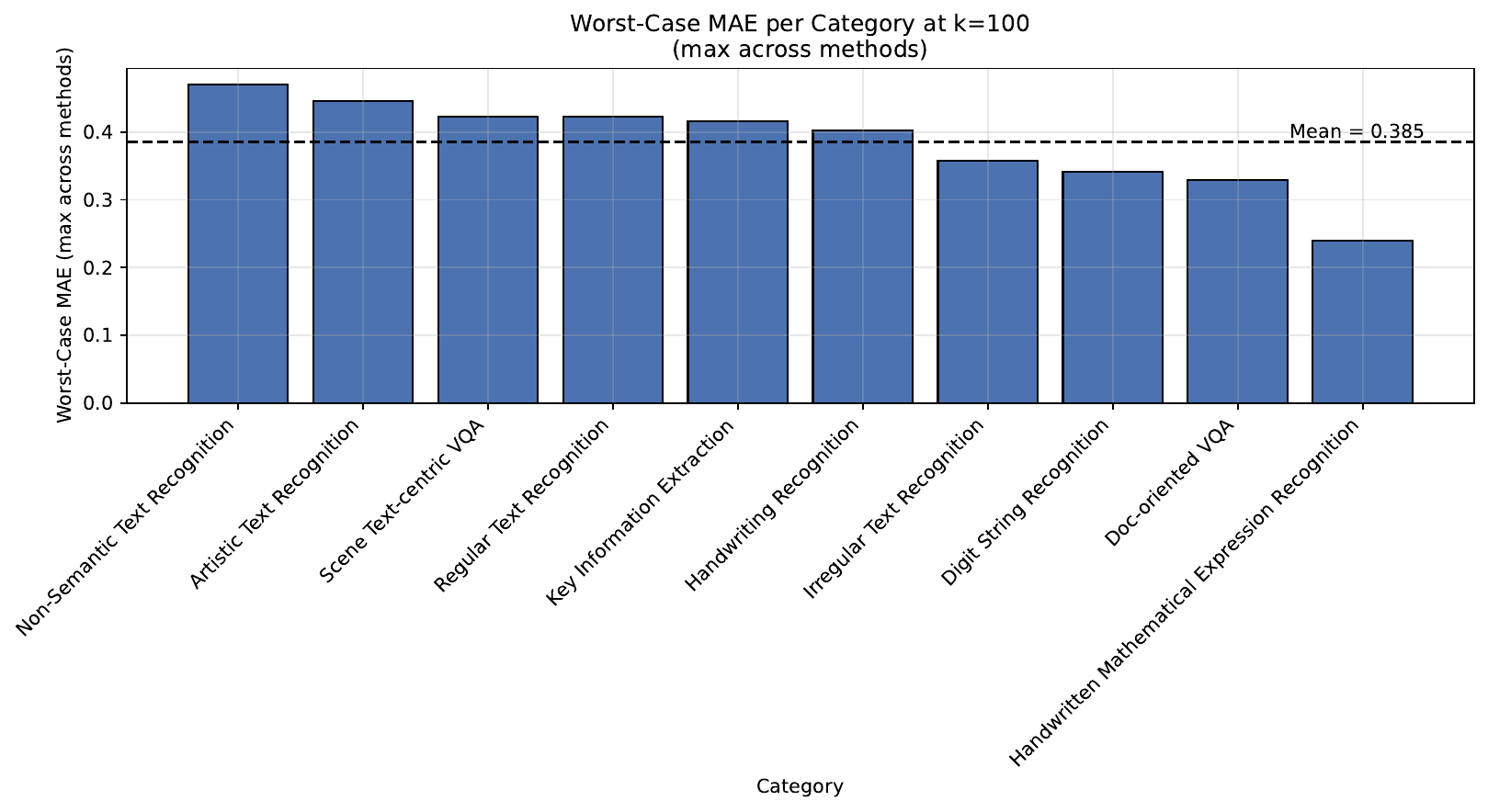}
\caption{
Worst-case category MAE at $k=100$ for OCRBench.
}
\label{fig:ocrbench_worst_mme}
\end{figure}

\begin{figure}[h]
\centering
\includegraphics[width=\linewidth]{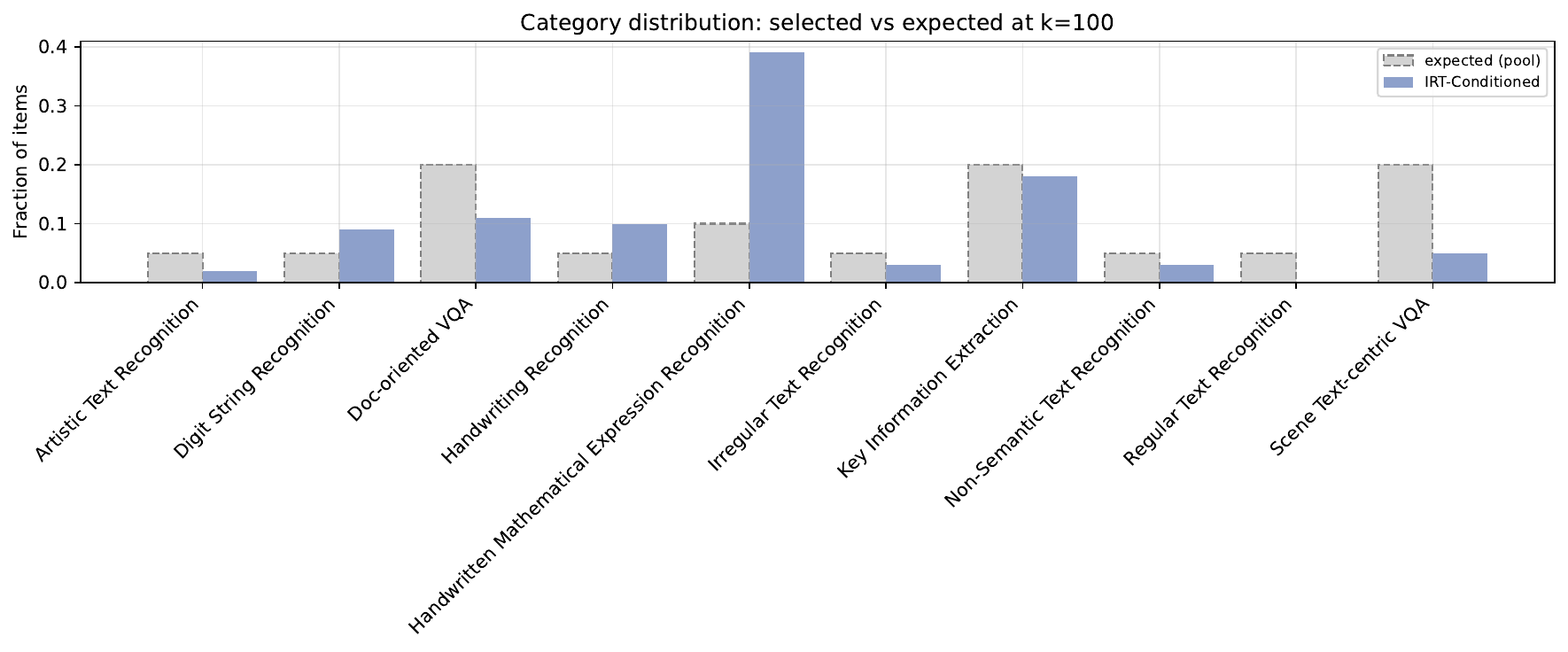}
\caption{
Category distribution of selected OCRBench subset compared to the full benchmark distribution at $k=100$.
}
\label{fig:category_dist_ocrbench}
\end{figure}

Figures~\ref{fig:per_category_ocrbench}-\ref{fig:category_dist_ocrbench} show that category-level error varies substantially across OCRBench categories. As in MME and MMBench, preserving the full category distribution is not the objective of IRT-based selection.

\paragraph{Interpretation.}
Across benchmarks, formulation-aware subset selection prioritizes latent discriminative structure rather than semantic category balance. This produces subsets that may be category-skewed but remain effective for preserving model rankings.

\paragraph{Summary.}
Category diagnostics show that subset selection is not equivalent to grouped sampling. Informative subsets can deviate substantially from the original category distribution while still preserving ranking fidelity. This supports the broader view that reliable compressed evaluation depends on capturing model-behavior structure, not merely preserving semantic coverage.

\end{document}